\pdfoutput=1
\documentclass[]{fairstyle}

\usepackage{amsmath}
\usepackage{amssymb}
\usepackage{mathtools}
\usepackage{amsthm}
\usepackage{tikz}
\usepackage{algorithm}
\usepackage{algorithmic}
\usetikzlibrary{arrows.meta,positioning,calc,shapes.geometric}

\theoremstyle{plain}

\newtheorem{proposition}{Proposition}
\newtheorem{lemma}{Lemma}

\theoremstyle{definition}

\theoremstyle{remark}
\newtheorem{remark}{Remark}

\definecolor{hlc}{HTML}{1F77B4}
\definecolor{llc}{HTML}{FF7F0E}
\definecolor{inkc}{HTML}{1A1A1A}
\definecolor{inkb}{HTML}{4A4A4A}
\definecolor{muted}{HTML}{8C8C8C}
\definecolor{hlbg}{HTML}{D2E5F4}
\definecolor{llbg}{HTML}{FDE2C8}

\newcommand{\zsub}{\hat z^{\mathrm{sub}}}
\newcommand{\zterm}{\hat z^{\mathrm{term}}}
\newcommand{\zreal}{z^{\mathrm{real}}}
\newcommand{\lapa}{LAPA}
\newcommand{\lapafull}{Landing-Aware Planning and Adaptation}

\title{Plan Where You Land: Closed-Loop Adaptation for Hierarchical World Models}

\author[1,2,*]{Jinhao Li}
\author[2,*]{Xinche Zhang}
\author[2,3,*]{Shanghong Xie}
\author[1]{Annan Wang}
\author[1]{Zirong Ma}
\author[2]{Zhiyuan Ma}
\author[2]{Yixuan Liu}
\author[2]{Zhongye Xia}
\author[2,\dagger]{Tianlin Huo}
\author[2,\dagger]{Sen Song}
\author[1,\dagger]{Xueqiao Han}

\affiliation[1]{Shenyuan Robotics}
\affiliation[2]{Tsinghua University}
\affiliation[3]{Peking University}

\contribution[*]{Equal contribution}
\contribution[\dagger]{Corresponding author}

\abstract{Hierarchical latent world models plan long-horizon behaviour by letting a high level propose subgoals that a low-level planner pursues. Because the high level is trained offline, it learns where the \emph{demonstrator} goes, not where the agent's own low-level planner lands. We call this mismatch the \emph{competence gap}, prove that offline data cannot identify it once the agent leaves the demonstrations' support, and find it in both HWM-style hierarchies and H-JEPA, where subgoals miss the agent's actual landing by 2--210$\times$ the high level's error on held-out demonstrations. We introduce \textbf{\lapafull{} (\lapa{})}, which closes the gap with the agent in the loop: a landing model of ``world plus my own controller'', learned from a few hundred practice episodes, lets the high level plan by where the agent will actually land, and failure attribution, computed from the low-level planner's own prediction, decides which level learns from the practice. A minimal model predicts, and the planners' logs agree, that correcting the high level's model of the agent beats penalising unreachable subgoals or relabelling the high level. Across two families of hierarchical world models with two or three levels, sampling- and gradient-based planners and seven domains, \lapa{} improves on the offline hierarchy in seventeen hierarchy--task combinations, by 6 to 52 points within two rounds and including released H-JEPA and HWM checkpoints; the same landing model trained on 100k demonstrator transitions does not help. On two domains held out until every setting was fixed, attribution chose opposite levels to update before any update was evaluated, in both the chosen update helped more than the other, and success on the held-out maze rose from 9\% to 61\%.}

\date{December 2, 2026}
\paperinfo[Contact]{\email{jh-li23@mails.tsinghua.edu.cn}, \email{songsen@tsinghua.edu.cn}}
\paperinfo[Code]{\url{https://github.com/SWF-hao/LAPA}}

\begin{document}

\maketitle

\section{Introduction}

\begin{figure}[t]
\centering
\includegraphics[width=\linewidth]{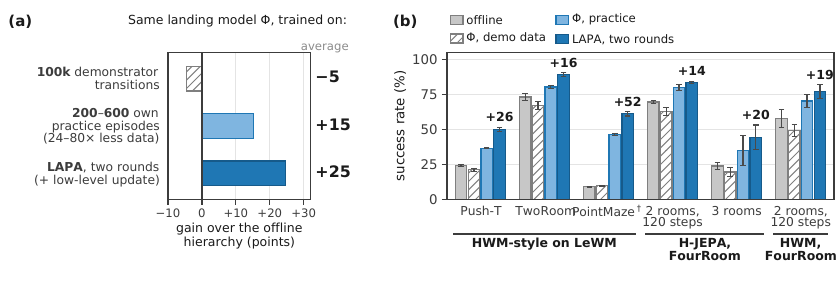}
\caption{\textbf{A few hundred practice episodes beat 100k demonstrator transitions.} (a)~The same landing model $\Phi$ lowers success by 5 points on average when trained on 100k demonstrator transitions, and raises it by 15 when trained on 200--600 of the agent's own practice episodes (24--80$\times$ fewer transitions), in all six settings of (b); two rounds of \lapa{} raise it by 25. (b)~Success per setting; numbers: gain of \lapa{} over the offline hierarchy (gray), in points. Mean $\pm$ s.e.\ over three seeds or released checkpoints; $^\dagger$held out until every setting was fixed.}
\label{fig:headline}
\end{figure}

Latent world models let agents plan from offline data alone: an encoder maps images to latents, an action-conditioned predictor rolls them forward, and model-predictive control (MPC) searches for actions whose predicted outcome matches a goal image~\citep{zhou2025dinowm,sobal2025pldm,assran2025vjepa2,maes2026lewm,nam2026cjepa,zholus2026robojepa}. Planning with a single model degrades quickly with the horizon, because prediction errors compound and the search space grows~\citep{yalovetzky2026lehami,psenka2026parallel}. Hierarchical world models~\citep{lecun2022path,zhang2026hwm,zhang2026hjepa,li2026warpjepa} address this with a high-level model over temporally abstract macro-actions: the high level proposes latent subgoals and a low-level planner pursues them.

Whether the levels share one latent space (HWM) or learn one each (H-JEPA), and whether they plan by sampling or by gradient descent, these hierarchies rest on an assumption that is rarely stated: the high level treats the subgoal it predicts as the state the agent will reach. But its transition model is learned from the offline trajectories of a different agent, the demonstrator. The agent's own low-level planner, which optimises an imperfect model with a finite sampling budget, reaches different states. We call this mismatch the \textbf{competence gap}. HWM itself observes that its subgoals ``are not always reachable by the low-level planner'' and leaves low-level feedback to future work~\citep{zhang2026hwm}.

The gap is large, the demonstrations do not reveal it, and it matters for planning. In HWM-style hierarchies on LeWM~\citep{maes2026lewm} and in the end-to-end H-JEPA alike, the subgoals miss where the agent actually lands by far more than the high level errs on held-out demonstrations, by more than two orders of magnitude on PointMaze, and a landing model fit on the demonstrator data does not reduce the miss (Sec.~\ref{sec:exp-gap}). Proposition~\ref{prop:nonid} explains why: beyond the demonstrations' support, offline data does not in general identify where the agent lands. Proposition~\ref{prop:bound} shows that the resulting planning error accumulates over the horizon.

\begin{figure*}[t]
\centering
\includegraphics[width=\textwidth]{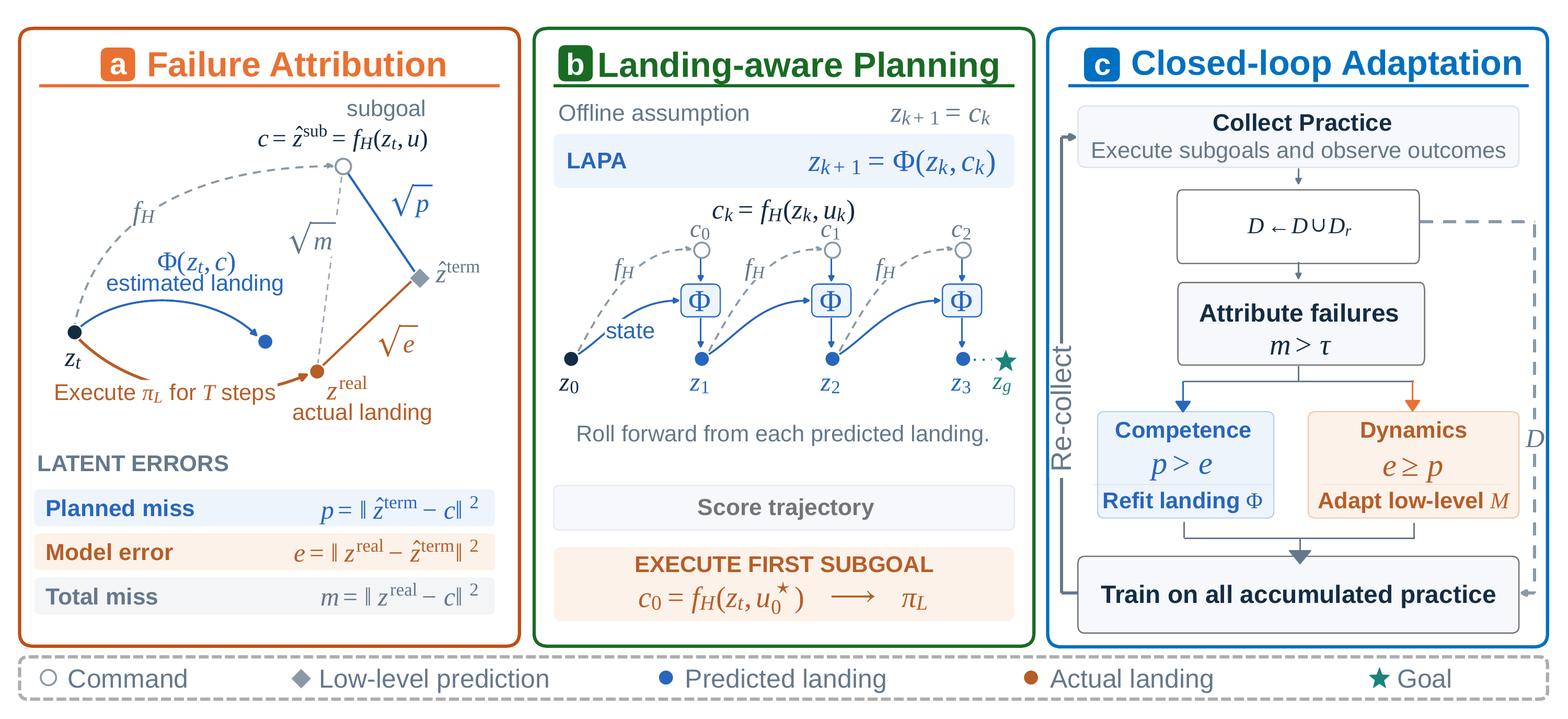}
\caption{\textbf{How \lapa{} learns from the agent's own practice.} (a)~\emph{Failure attribution.} The high level commands a subgoal $c$, the low level predicts that it will end at $\zterm$, and the agent lands at $\zreal$. The larger of the planned miss $p$ and the model error $e$ tells whether a failed segment is a competence or a dynamics failure; $\Phi$ estimates the landing. (b)~\emph{Landing-aware planning.} The high level still commands $c_k=f_H(z_k,u_k)$ but rolls forward from the landings that $\Phi$ predicts, scores the trajectory against the goal $z_g$, and sends the first subgoal (or the goal, if one segment suffices) to the low level. (c)~\emph{Closed-loop adaptation.} The practice $D_r$ of round $r$ joins the log $D$. Competence failures call for refitting $\Phi$ and dynamics failures for adapting the low-level model $M$, each when its share of the round's failures is large enough (Sec.~\ref{sec:method}); the selected models train on all practice so far, and the updated planner collects the next round.}
\label{fig:overview}
\end{figure*}

\textbf{Our key observation is that the agent's own practice reveals the gap, and that every hierarchical MPC already computes what is needed to use it.} Each executed segment records the subgoal it was given, what the low-level planner expected to achieve, and where the agent actually landed. From these records, \textbf{\lapafull{} (\lapa{})} (i)~learns a landing model $\Phi$ of ``world plus my own controller'' and lets the high level plan through it (Fig.~\ref{fig:overview}b); (ii)~uses \emph{failure attribution} to assign each missed subgoal to the high level when the shortfall that the low-level planner itself predicted dominates the miss (a \emph{competence failure}), or to the low level when its model's error on the executed actions dominates (a \emph{dynamics failure}; Fig.~\ref{fig:overview}a); and (iii)~routes the data to the corresponding level and re-collects it with the updated planner (Fig.~\ref{fig:overview}c). A minimal model (Proposition~\ref{prop:undershoot}) explains why correcting the high level's model of the agent beats both penalising unreachable subgoals and re-training the high level on agent data: commanding and predicting must be decoupled.

We test \lapa{} on two families of hierarchies that differ in latent structure, training and planner: HWM-style hierarchies on LeWM in five simulated domains, two of which we held out until every setting was fixed, and the released H-JEPA~\citep{zhang2026hjepa} and HWM checkpoints with two and three levels, to which the rule applies recursively. Across seven domains, \lapa{} improves on the offline hierarchy in seventeen combinations of hierarchy and task set, by 6 to 52 points within two rounds (Fig.~\ref{fig:headline}, Table~\ref{tab:main}): it doubles success on Push-T (24\%$\to$50\%), lifts the three-level H-JEPA from 51\% to 93\%, and raises a held-out maze from 9\% to 61\%. The gains come from the agent's own data: the same models trained on demonstrator data do not achieve them. On the two held-out domains, attribution selected opposite levels to update before any update was evaluated, and in both the selected update helped more than the other. Our contributions are:
\begin{itemize}
\setlength\itemsep{1pt}
\item \textbf{The competence gap}: a formalisation with a non-identifiability result for offline data, a planning-error bound and a minimal model of why correcting the high level beats penalising or relabelling subgoals (Sec.~\ref{sec:problem}), and measurements showing that the gap is large in two families of hierarchies (Sec.~\ref{sec:exp-gap}).
\item \textbf{\lapa{}}: landing-aware planning through a landing model $\Phi$, and adaptation guided by a free failure attribution of each missed subgoal that routes practice to the level that should learn, using only quantities that a hierarchical MPC already computes (Sec.~\ref{sec:method}).
\item \textbf{Evidence for the mechanism}: planning through $\Phi$ changes the commanded subgoals as the minimal model predicts (Sec.~\ref{sec:exp-phi}); attribution selects an update that helps, including on two held-out domains (Secs.~\ref{sec:exp-route}--\ref{sec:exp-heldout}); and practice should be re-collected by the current planner (Sec.~\ref{sec:exp-route}).
\end{itemize}

\section{Related Work}
\label{sec:related}

\lapa{} sits where three lines of work meet: latent world models and their adaptation, hierarchies with subgoals that may be unreachable, and models of an agent's own closed loop. App.~\ref{app:related} extends this section.

\paragraph{Latent world models and their adaptation.}
DINO-WM~\citep{zhou2025dinowm} plans on frozen DINOv2 features; PLDM~\citep{sobal2025pldm} and LeWM~\citep{maes2026lewm} train JEPA world models end-to-end from reward-free offline data~\citep{zhao2026subjepa,wang2026musicjepa,cui2026jepaanything}; V-JEPA~2-AC~\citep{assran2025vjepa2} plans manipulation with a video-pretrained encoder~\citep{kuhn2026levjepa}. Test-time and sim-to-real adaptation adapt a flat model's dynamics~\citep{wang2026adajepa,levy2026simdist}; \lapa{} adapts a \emph{hierarchy}, and failure attribution decides which level.

\paragraph{Unreachable subgoals: relabel, penalise or predict.}
HWM~\citep{zhang2026hwm} plans in a latent space shared by both levels; H-JEPA~\citep{zhang2026hjepa} learns a separate latent space per level end-to-end; both train the high level offline. Hierarchical RL handles unreachable subgoals by relabelling high-level actions with what the low level achieved~\citep{nachum2018hiro,levy2019hac}, adjacency constraints~\citep{zhang2020hrac}, value-based reachability~\citep{eysenbach2019sorb,nasiriany2019leap} or the worker's imagined returns~\citep{hafner2022director,vezhnevets2017feudal}; offline goal-conditioned RL uses latent subgoals as high-level actions~\citep{park2023hiql}. These methods learn reachability jointly with the low-level policy through RL. We keep a planning hierarchy with frozen pretrained models, learn the agent's closed loop from a few hundred practice episodes, and show that \emph{predicting} where the agent lands beats \emph{penalising} or \emph{relabelling} subgoals (Prop.~\ref{prop:undershoot}, Sec.~\ref{sec:exp-phi}).

\paragraph{Models of the closed loop and of the agent's own distribution.}
Option models predict the outcome of executing a temporally extended behaviour~\citep{sutton1999options,precup2000temporal}; $\Phi$ is an option model whose option is the agent's own MPC, learned from its executions. Planners exploit model errors away from the training data~\citep{lambert2020objective,chua2018pets,janner2019mbpo,talvitie2017selfcorrecting}, and DAgger-style aggregation counters this by training on the states the current policy visits~\citep{ross2011dagger,ross2012agnostic}. \lapa{} applies both ideas inside a hierarchy: $\Phi$ models the closed loop for the high level, and re-collected practice keeps the low-level model accurate where its planner goes (Sec.~\ref{sec:exp-route}).
\section{The Competence Gap}
\label{sec:problem}

\paragraph{Two-level latent MPC.}
An encoder $E$ maps an observation $o$ to a latent $z\in\mathcal Z\subset\mathbb R^d$, and a low-level world model $M$ predicts the latent after an action sequence. Given a target latent $\hat z$, the low-level controller $\pi_L$ runs a planner, e.g.\ the cross-entropy method (CEM) or gradient descent~\citep{psenka2026parallel}, over a segment of $T$ steps to minimise $\lVert M(z_t,a_{1:T})-\hat z\rVert^2$, executes the result and lands at $\zreal=E(o_{t+T})$. The high level has a macro-action encoder and a predictor $f_H(z,u)$ of the latent one segment after macro-action $u\in\mathbb R^m$; both are fit on offline trajectories. At each replanning step the high level searches $u_{0:K-1}$ to minimise $\min_k\lVert z_k-z_g\rVert^2$ under a high-level transition model, sends the first subgoal $c=\zsub=f_H(z_t,u_0)$ to the low level (or the goal itself if the best plan reaches it within one segment), executes one segment, and replans. HWM-style planners~\citep{zhang2026hwm} use the transition model $z_{k+1}=f_H(z_k,u_k)$. When the high level has its own latent space, as in H-JEPA~\citep{zhang2026hjepa}, subgoals, landings and every quantity below live in that latent, and the low level's predicted outcome is encoded into it.

\paragraph{The closed loop.}
Executing a command $\hat z$ from $z$ with $\pi_L$ induces a landing distribution
\begin{equation}
P_L(z'\mid z,\hat z)=\textstyle\int \mathcal T(z'\mid z,a_{1:T})\,\pi_L(\mathrm da_{1:T}\mid z,\hat z),
\label{eq:closedloop-kernel}
\end{equation}
an option model~\citep{sutton1999options} whose option is the agent's own MPC; $\mathcal T$ denotes the environment's segment dynamics in latent space. We write $\varphi(z,\hat z)=\mathbb E[z'\mid z,\hat z]$ for its mean and define the \emph{competence gap} of a command as $\Delta(z,u)=\varphi\big(z,f_H(z,u)\big)-f_H(z,u)$. HWM-style planning assumes $\Delta\equiv0$: the agent lands on every subgoal. Because $f_H$ is fit to demonstrator data, it describes where the \emph{demonstrator} goes under $u$; whether the agent's planner can follow is a property of $\pi_L$, not of the data. We measure the landing error $\ell=\mathbb E\lVert\zreal-\zsub\rVert^2$ on the agent's own segments, a mean squared gap plus the landing's dispersion (App.~\ref{app:gapvar}), and compare it with $f_H$'s error on held-out demonstrator transitions.

\paragraph{Offline data need not reveal the gap.}
The landing kernel depends on how the environment responds to the actions \emph{the agent's controller} chooses. Where these leave the support of the demonstrations, offline data is silent about it.

\begin{proposition}[Non-identifiability]
\label{prop:nonid}
Let the offline dataset $\mathcal D$ be drawn from a start distribution, a demonstrator policy and dynamics $\mathcal T$, unrestricted outside the support $S$ of the data's state-action distribution, and let the controller $\pi_L$ be any function of $\mathcal D$ (e.g.\ CEM on a model trained on $\mathcal D$). Suppose that from some $(z,\hat z)$, $\pi_L$ chooses with positive probability action segments whose state-action pairs lie outside $S$. Then there are dynamics $\mathcal T_1\neq\mathcal T_2$ that induce the same distribution of $\mathcal D$ but landing means $\varphi_1(z,\hat z)\neq\varphi_2(z,\hat z)$, and every estimator $\hat\varphi$ computed from $\mathcal D$ satisfies $\max_{i}\mathbb E_i\lVert\hat\varphi(z,\hat z)-\varphi_i(z,\hat z)\rVert\ge\tfrac12\lVert\varphi_1(z,\hat z)-\varphi_2(z,\hat z)\rVert$.
\end{proposition}

The proof (App.~\ref{app:proofs}) changes $\mathcal T$ only off the data support: the data, $\pi_L$ and $\hat\varphi$ stay the same, but the landing moves. The agent's own segments, in contrast, are samples from $P_L$, so for a fixed controller regressing $\zreal$ on $(z,\hat z)$ estimates $\varphi$ consistently. Section~\ref{sec:exp-gap} measures the gap and tests this prediction.

\paragraph{Planning through the closed loop.}
Let a landing model $\Phi\approx\varphi$ replace the HWM assumption inside the high-level rollout, $z_{k+1}=\Phi\big(z_k,f_H(z_k,u_k)\big)$. For a plan $U=u_{0:K-1}$ let $J(U)$ be the cost of the terminal latent of the mean recursion $\bar z_{k+1}=\varphi\big(\bar z_k,f_H(\bar z_k,u_k)\big)$, and $\hat J_\Phi(U)$, $\hat J_H(U)$ the costs predicted by the two rollouts.

\begin{proposition}[Planning error]
\label{prop:bound}
Assume the step $z\mapsto\varphi(z,f_H(z,u))$ is $L$-Lipschitz for every $u$, the cost is $\beta$-Lipschitz on the reachable set, and $\lVert\Phi-\varphi\rVert\le\varepsilon$ on the set $\mathcal Q$ of state-command pairs that rollouts of candidate plans query. Then for every plan, with $S_K=\sum_{k<K}L^k$,
\begin{align*}
\big|\hat J_\Phi(U)-J(U)\big|&\le\beta\,\varepsilon\,S_K,\\
\big|\hat J_H(U)-J(U)\big|&\le\beta\textstyle\sum_{k<K}L^{K-1-k}\lVert\Delta(\hat z^H_k,u_k)\rVert,
\end{align*}
where $\hat z^H_k$ is the HWM-predicted latent. Hence a plan that minimises $\hat J_\Phi$ up to $\delta$ is within $2\beta\varepsilon S_K+\delta$ of the best plan.
\end{proposition}

The bound asks $\Phi$ to be accurate only where rollouts query it, which is where practice collected by the current planner puts the data (App.~\ref{app:proofs} states its scope).

\paragraph{Correcting versus penalising.}
A tempting alternative keeps the HWM transition and penalises subgoals the agent is predicted to miss, as reachability-aware hierarchies do~\citep{eysenbach2019sorb,nasiriany2019leap,zhang2020hrac}; another re-trains $f_H$ on the agent's own transitions, as HIRO relabels high-level actions~\citep{nachum2018hiro}. A minimal model shows why neither substitutes for $\Phi$. Let the agent systematically undershoot, $\varphi(z,\hat z)=z+\alpha(\hat z-z)$ with $\alpha\in(0,1)$, let commands be feasible within radius $R$ of $z$, and let the goal lie at distance $D$ with $D\le\alpha R$.

\begin{proposition}[Correct, do not penalise]
\label{prop:undershoot}
With one segment per replanning step and each planner executing the command that minimises its own predicted cost, the distance to the goal after the segment is
(i)~$0$ when planning through $\Phi=\varphi$, which commands the point $z+(z_g-z)/\alpha$ \emph{beyond} the goal;
(ii)~$(1-\alpha)D$ for the HWM planner, which commands $z_g$;
(iii)~$\big(1-\tfrac{\alpha}{1+\lambda(1-\alpha)^2}\big)D>(1-\alpha)D$ for HWM with a miss penalty $\lambda\,\kappa(z,\hat z)$, $\kappa=\mathbb E\lVert z'-\hat z\rVert^2$, $\lambda>0$, which commands a point \emph{short} of the goal; and
(iv)~$(1-\alpha)D$ for a high level re-trained on the agent's transitions and used both to command and to predict, whose commands now undershoot again.
\end{proposition}

Part~(i) governs the subgoal segments; on the final segment our planner, like HWM's, hands over $z_g$ itself (Remark~\ref{rem:handoff}).
The model predicts the signatures tested in Sec.~\ref{sec:exp-phi}: $\Phi$ commands \emph{farther} subgoals, a miss penalty timid ones, and a relabelled $f_H$ commands what it predicts, so \emph{commanding} and \emph{predicting} must be decoupled. $\Phi$ only needs a shortfall to be systematic, whether it lies in the low level's plan or in its model's error; the attribution below separates the two.

\paragraph{Failure attribution.}
For each executed segment, the low-level planner already computes its predicted terminal latent $\zterm=M(z_t,a^\star_{1:T})$. Define the miss $m=\lVert\zreal-c\rVert^2$, the planned miss $p=\lVert\zterm-c\rVert^2$ and the model error $e=\lVert\zreal-\zterm\rVert^2$ (Fig.~\ref{fig:overview}a). By the triangle inequality,
\begin{equation}
\big|\sqrt p-\sqrt e\big|\;\le\;\sqrt m\;\le\;\sqrt p+\sqrt e ,
\label{eq:bound}
\end{equation}
so the larger deviation accounts for at least half of the miss distance. A missed segment ($m>\tau$) is a \emph{competence failure} if $p>e$, i.e.\ the shortfall was mostly in the plan the low level chose, and a \emph{dynamics failure} otherwise, i.e.\ the model's error on the executed actions dominates. We use the labels to predict which update will help and test this prediction in every domain (Secs.~\ref{sec:exp-route} and~\ref{sec:exp-heldout}; App.~\ref{app:attrsem} discusses what they do and do not establish). Both quantities are by-products of MPC, so attribution costs nothing at deployment.
\section{\lapafull{}}
\label{sec:method}

The analysis suggests \lapa{}: let the agent practise, learn its closed loop from its own segments, plan through it (landing-aware planning), and use failure attribution to decide which level to update (adaptation). We describe what the agent logs, what it learns, how the learned models are used at test time, and how attribution routes the data; Alg.~\ref{alg:ail} summarises one round.

\paragraph{Practice and logging.}
The agent practises on training tasks, disjoint from the evaluation tasks, with its current planner, and adds $(z_t,c,\zterm,\zreal,a^\star)$ of every segment to its log $\mathcal D$. No rewards, labels or additional demonstrations are needed.

\paragraph{Learning where the agent lands.}
The landing model $\Phi$ predicts where the agent lands when it commands a subgoal,
\begin{equation}
\Phi(z_t,c)=c+g_\theta\big([z_t,\;c,\;c-z_t]\big),
\label{eq:phi}
\end{equation}
where $g_\theta$ is a three-layer MLP (1024 units) whose last layer is zero-initialised, so that an untrained $\Phi$ is exactly the HWM assumption and only the correction is learned. We train five members on bootstrap resamples with squared error to $\zreal$, add hindsight pseudo-labels $(z_t,\zreal)\mapsto\zreal$ (had the agent aimed where it landed, it would have landed there; App.~\ref{app:hindsight}), and use the ensemble mean.

\paragraph{Landing-aware planning.}
At test time the high level plans in the closed-loop dynamics
\begin{equation}
z_{k+1}=\Phi(z_k,c_k),\qquad c_k=f_H(z_k,u_k),
\label{eq:closedloop}
\end{equation}
with the same cost (Fig.~\ref{fig:overview}b). It still \emph{commands} subgoals through $f_H$ but \emph{judges} them by where the agent will land, so it can command farther subgoals when the agent systematically falls short (Prop.~\ref{prop:undershoot}). $f_H$, $M$ and $E$ are unchanged.

\paragraph{Low-level adaptation.}
To reduce dynamics failures we fine-tune the predictor and action encoder of $M$ on practice segments with the $T$-step open-loop latent rollout loss that the planner relies on, mixing in demonstrator windows 1:1 to limit forgetting. The encoder $E$ stays frozen, so latents keep their meaning for $f_H$ and $\Phi$.

\paragraph{Failure attribution and routing.}
After each practice round, attribution selects the level(s) to update (Fig.~\ref{fig:overview}c): with $r_H$ and $r_L=1-r_H$ the shares of competence and dynamics failures among the round's failed segments, $\Phi$ is refit if $r_H\ge\rho_H$ and the low level is adapted if $r_L\ge\rho_L$; the two gates are independent, so both can fire. With more levels the rule recurses: dynamics failures at an interface pass the data to the hierarchy below. The updated planner collects the next round, and the selected models are refit on all data so far, so that the low-level model is trained on the states its own planner visits~\citep{ross2012agnostic}; $\Phi$ fit on pooled rounds then targets a mixture of the controllers' landing kernels (App.~\ref{app:drift}). We set $\rho_H=5\%$ and $\rho_L=50\%$ on the three development domains (Push-T, Cube, TwoRoom) and use them unchanged on the held-out domains (Scene, PointMaze) and on the released H-JEPA and HWM checkpoints, which were added afterwards. To test whether attribution predicts which update helps, we nevertheless evaluate every update in every domain.

\paragraph{What \lapa{} needs.}
No rewards are used, and $E$ and $f_H$ stay frozen. Beyond the offline data, each round needs a few hundred practice episodes on training tasks; attribution reuses $\zterm$, which the low-level planner computes anyway. At test time, $\Phi$ adds one small MLP evaluation per step of every high-level rollout, about 40\% more planning time per replanning step on Push-T with the five-member ensemble (App.~\ref{app:compute}).

\begin{algorithm}[t]
\caption{One Round of \lapa{}}
\label{alg:ail}
\begin{algorithmic}[1]
\REQUIRE offline $f_H$, $M$; $\Phi$ ($g_\theta\equiv0$ at round 0); log $\mathcal{D}$
\FOR{each practice episode on a training task}
  \WHILE{goal not reached and budget left}
    \STATE $u^\star\gets$ high-level planner (CEM or gradient) under \eqref{eq:closedloop}
    \STATE $c\gets f_H(z_t,u^\star_0)$ \COMMENT{or $z_g$ if one segment suffices}
    \STATE $a^\star\gets$ low-level planner with $M$; $\zterm\gets M(z_t,a^\star)$
    \STATE execute $a^\star$; add $(z_t,c,\zterm,\zreal,a^\star)$ to $\mathcal{D}$
  \ENDWHILE
\ENDFOR
\STATE shares $r_H$, $r_L$ of this round's failed segments ($m>\tau$) by \eqref{eq:bound}
\STATE \textbf{if} $r_H\ge\rho_H$ \textbf{then} refit $\Phi$ on $\mathcal{D}$
\STATE \textbf{if} $r_L\ge\rho_L$ \textbf{then} adapt $M$ on $\mathcal{D}$ + demos
\end{algorithmic}
\end{algorithm}
\section{Experiments}
\label{sec:experiments}

Neither the gap nor \lapa{} assumes a particular world model, latent structure or planner, so we test both on two families of hierarchies that differ in all three, with one protocol. We ask four questions. Is the gap real, and do the demonstrations reveal it (Sec.~\ref{sec:exp-gap})? Does planning through $\Phi$ close it, and do the alternatives that Proposition~\ref{prop:undershoot} rules out fail as predicted (Sec.~\ref{sec:exp-phi})? Does attribution tell which level to update, and must practice data come from the current planner (Sec.~\ref{sec:exp-route})? Does attribution predict which update helps on domains held out until the method was fixed (Sec.~\ref{sec:exp-heldout})?

\subsection{Setup}
\label{sec:exp-setup}
\paragraph{Two families of hierarchies.} \emph{HWM-style hierarchies on LeWM} share one latent space between the levels. The low level is a LeWM world model~\citep{maes2026lewm} with LeWM's CEM planner under its public protocol (300 samples, 30 iterations, 30 elites; a segment is $T=25$ steps); the high level follows HWM~\citep{zhang2026hwm}: a macro encoder maps a segment's actions to $u\in\mathbb R^8$, $f_H$ is a residual MLP trained offline on free three-segment rollouts, and it plans with CEM over $K=6$ macro-actions (App.~\ref{app:impl}). \emph{H-JEPA}~\citep{zhang2026hjepa} learns a separate latent space per level end-to-end (the level-2 latent encodes level-1 latents), acts at level 2 through 4-dimensional latent macro-actions, and plans by gradient descent at both levels; a segment is one level-2 step (10 environment steps). We use its three released two-level checkpoints per domain with their planners and evaluation configuration unchanged and add only $\Phi$, attribution and low-level adaptation, all in the level-2 latent in which subgoals are commanded (App.~\ref{app:hjepa}). We also use the released HWM checkpoints (one latent space for all levels) on FourRoom and Cube, and the three-level checkpoints of both on FourRoom.
\paragraph{Domains.} For the LeWM family, three \emph{development} domains, on which we designed the method and set every hyperparameter and both routing thresholds: Push-T~\citep{chi2023diffusion}, OGBench Cube~\citep{park2025ogbench} and TwoRoom~\citep{sobal2025pldm}, with the released LeWM models and data; and two \emph{held-out} domains, added afterwards: OGBench Scene (long multi-object tasks) and PointMaze (medium maze), with our own data and LeWM models (App.~\ref{app:domains}). For the released checkpoints, FourRoom (a point agent in four rooms whose doors may be closed), Push-T, AntMaze and Cube, with new tasks from the released generators: on FourRoom the official two-room distribution with its budget (210 steps) and with one planning horizon (120 steps), and three-room tasks behind a closed door (240 steps); on Push-T, AntMaze and Cube the official distributions and budgets (90, 350 and 30 steps). The experiments on released checkpoints started after every setting had been fixed.
\paragraph{Protocol and reporting.} For the LeWM family, a task starts from a state of a held-out episode and uses the state $G$ steps later as the goal, with a budget of $2G$ steps; each of three high-level models (seeds 0--2) runs \lapa{} on its own from 600 practice episodes per round (400 on TwoRoom), and every method is evaluated with each of them on the same 250 held-out tasks per goal offset with shared CEM random streams. For released models, the three checkpoints play the role of the seeds, a round has 200 practice episodes (400 on Push-T, 600 on Cube), and every method runs on the same 100 tasks per set. We report success averaged over the three seeds and test paired differences over tasks; tables mark the differences with $p<0.05$, error bars in figures are s.e.\ over the three seeds unless a caption says otherwise, and App.~\ref{app:stats} and App.~\ref{app:results} give confidence intervals and $p$-values for every comparison.

\begin{table}[t]
\centering
\caption{\textbf{The gap, and what offline data cannot fix.} Squared latent error on held-out tasks, mean over seeds; the agent rows of a block use the same segments (high level: segments that pursued a subgoal). A segment is 25 steps for the LeWM family and 10 steps (one level-2 step) for H-JEPA, whose high level is measured in its own level-2 latent and whose low level in the level-1 latent.}
\label{tab:gap}
\footnotesize
\setlength{\tabcolsep}{2.5pt}
\resizebox{0.8\linewidth}{!}{\begin{tabular}{@{}lcccccc@{}}
\toprule
 & \multicolumn{5}{c}{HWM-style on LeWM} & H-JEPA\\
\cmidrule(lr){2-6}\cmidrule(lr){7-7}
 & Push-T & Cube & TwoRoom & Scene & PointMaze & FourRoom\\
\midrule
\multicolumn{7}{@{}l}{\emph{High level: where does one segment land?}}\\
Demonstrator transitions, $f_H$ & 14.6 & 9.3 & 50.9 & 6.5 & 1.3 & 2.1\\
Agent segments, $f_H$ subgoal & 80.7 & 255 & 117 & 110 & 271 & 6.8\\
\quad ratio agent / demonstrator & $5.5\times$ & $27.5\times$ & $2.3\times$ & $16.8\times$ & $210.2\times$ & $3.2\times$\\
\quad no motion ($z_t$) & 122 & 101 & 302 & 68.7 & 222 & 44.3\\
\quad $\Phi$, 100k demonstrator pairs & 80.6 & 255 & 118 & 110 & 271 & 5.7\\
\quad $\Phi$, agent practice (ours) & 54.5 & 92.0 & 91.3 & 56.9 & 106 & 3.8\\
\multicolumn{7}{@{}l}{\emph{Low level: one-segment error of $M$}}\\
Demonstrator actions & 13.9 & 8.3 & 28.0 & 7.6 & 1.2 & 1.7\\
Agent actions & 48.4 & 242 & 124 & 106 & 80.5 & 7.4\\
\quad $M$ adapted, demonstrator data & 40.6 & 238 & 114 & 101 & 79.5 & 6.4\\
\quad $M$ adapted, agent data & 32.9 & 73.6 & 76.5 & 41.0 & 6.6 & 3.6\\
\bottomrule
\end{tabular}
}
\end{table}

\subsection{Is the gap real, and do the demonstrations reveal it?}
\label{sec:exp-gap}
\textbf{The subgoals miss where the agent lands by far more than the high level errs offline, and a landing model fit on the demonstrator data does not reveal the miss.} We compare the high level's error on held-out demonstrator transitions with how far its subgoals are from where the agent actually lands on held-out tasks (Table~\ref{tab:gap}). In every domain and in both families the second is far larger: from $2.3\times$ on TwoRoom to $210\times$ on PointMaze in the LeWM family, and $3$--$4\times$ for H-JEPA, whose high level has its own latent space and planner. On Cube, Scene and PointMaze, the subgoal predicts the landing worse than assuming that the agent does not move at all. Consistent with the distribution-shift argument of Proposition~\ref{prop:nonid} and Remark~\ref{rem:scope}, a landing model fit on the demonstrator data does not reveal the gap: $\Phi$ trained on 100k demonstrator transitions, which supervise it only on the demonstrator's own commands and not on those the agent's planner issues, leaves the LeWM family's landing error unchanged and removes only a small part of H-JEPA's, whereas $\Phi$ trained on a few hundred practice episodes reduces it in every domain. The low level shows the same pattern: its error on the agent's own actions is $3.5$--$69\times$ its error on demonstrator actions, and only adaptation on agent data reduces it; landings imagined by running the planner inside the offline model inherit this error where it dominates the misses (Remark~\ref{rem:scope}, App.~\ref{app:predland}).

\begin{table*}[t]
\centering
\caption{\textbf{Success (\%) across hierarchies and domains.} One row per hierarchy and task set: the LeWM family at its longest goal offset $G$ (budget $2G$; 250 held-out tasks; App.~\ref{app:full} gives every offset), the released H-JEPA and HWM checkpoints with the step budget in the $G$ column (100 new tasks); mean over three seeds or checkpoints. Offline: the hierarchy as trained offline (released checkpoints: the official planner); Flat: its low-level planner alone. $\Phi$, demo / agent: planning through $\Phi$ learned from 100k demonstrator transitions or from round-0 practice; Low level, agent: low-level adaptation on practice. Routed: the levels that attribution of round-0 practice selects (H: $\Phi$, L: low level; with three levels, M: the middle level's $\Phi$, and the $\Phi$ columns are the top level's; a slash separates seeds that differ), which \lapa{} updates in Round 1; Round 2 repeats Alg.~\ref{alg:ail} on practice re-collected by the round-1 planner. $^{+}$/$^{-}$: better/worse than Offline; $^{*}$: better than the same update from control data (demonstrator data; for Round 2, as much round-0 data); paired permutation tests over tasks, $p<0.05$. Bold: best per row; --: not run. $^\dagger$Held out until the method and the routing rule were fixed.}
\label{tab:main}
\footnotesize
\setlength{\tabcolsep}{4pt}
\begin{tabular}{@{}llccccccccc@{}}
\toprule
Hierarchy & Domain & $G$ & Flat & Offline & $\Phi$, demo & $\Phi$, agent & Low level, agent & Routed & Round 1 & Round 2\\
\midrule
\multirow{5}{*}{\shortstack[l]{HWM-style\\on LeWM}} & Push-T & 150 & 9.6 & 24.1 & 21.2 & 36.7$^{+*}$ & 28.1$^{+}$ & H+L & 42.8$^{+}$ & \textbf{50.0}$^{+}$\\
 & Cube & 150 & 15.6 & 18.9 & 20.8 & 19.5 & 23.6$^{+}$ & L & 23.6$^{+}$ & \textbf{25.5}$^{+}$\\
 & TwoRoom & 100 & 10.0 & 73.2 & 67.3$^{-}$ & 80.4$^{+*}$ & 78.9$^{+*}$ & H+L & 86.3$^{+}$ & \textbf{89.2}$^{+*}$\\
 & Scene$^\dagger$ & 150 & 18.0 & 27.7 & 26.8 & 30.8$^{*}$ & \textbf{38.0}$^{+*}$ & L & \textbf{38.0}$^{+}$ & 35.1$^{+}$\\
 & PointMaze$^\dagger$ & 150 & 5.6 & 9.2 & 9.7 & 46.5$^{+*}$ & 9.2 & H & 46.5$^{+}$ & \textbf{61.2}$^{+*}$\\
\midrule
\multirow{6}{*}{\shortstack[l]{H-JEPA,\\2 levels}} & FourRoom, 2 rooms & 210 & 35.0 & 82.0 & 83.7 & 86.3$^{+}$ & 84.7 & H+L & 84.7 & \textbf{88.0}$^{+*}$\\
 & FourRoom, 2 rooms & 120 & 12.0 & 69.7 & 62.7$^{-}$ & 80.0$^{+*}$ & 78.3$^{+}$ & H+L & 80.7$^{+}$ & \textbf{83.7}$^{+}$\\
 & FourRoom, 3 rooms & 240 & 0.0 & 24.0 & 19.7 & 35.0$^{+*}$ & 22.0 & H+L & 33.0$^{+}$ & \textbf{44.3}$^{+*}$\\
 & Push-T & 90 & 40.3 & 44.0 & 42.7 & 38.3 & 52.7$^{+*}$ & H+L/L & \textbf{53.7}$^{+}$ & 46.3\\
 & Cube & 30 & 32.3 & 38.0 & 35.7 & 38.3 & 41.0 & L & 41.0 & \textbf{47.0}$^{+}$\\
 & AntMaze & 350 & 25.0 & 35.3 & 36.7 & 29.3 & \textbf{43.0}$^{+*}$ & L & \textbf{43.0}$^{+}$ & 41.7$^{+}$\\
\midrule
\multirow{2}{*}{\shortstack[l]{HWM,\\2 levels}} & FourRoom, 2 rooms & 120 & 12.0 & 57.7 & 49.3$^{-}$ & 70.3$^{+*}$ & 69.0$^{+}$ & H+L/L & 70.3$^{+}$ & \textbf{77.0}$^{+*}$\\
 & Cube & 30 & 32.3 & 46.3 & 48.0 & 36.3$^{-}$ & \textbf{56.0}$^{+*}$ & L & \textbf{56.0}$^{+}$ & 54.0\\
\midrule
\multirow{3}{*}{\shortstack[l]{H-JEPA,\\3 levels}} & FourRoom, 2 rooms & 120 & 12.0 & 51.3 & -- & 74.0$^{+}$ & 89.7$^{+}$ & L/M+L & 87.0$^{+}$ & \textbf{92.7}$^{+}$\\
 & FourRoom, 3 rooms & 240 & 0.0 & 75.7 & -- & 66.0$^{-}$ & 86.0$^{+}$ & L/M+L & 84.7$^{+}$ & \textbf{88.7}$^{+}$\\
 & AntMaze & 350 & 25.0 & 67.3 & -- & 41.0$^{-}$ & 74.7$^{+}$ & L & 79.3$^{+}$ & \textbf{81.0}$^{+}$\\
\midrule
HWM, 3 levels & FourRoom, 2 rooms & 120 & 12.0 & 69.0 & -- & 85.0$^{+}$ & \textbf{93.3}$^{+}$ & L/M+L & 92.0$^{+}$ & 91.7$^{+}$\\
\bottomrule
\end{tabular}
\end{table*}

\subsection{Does planning through \texorpdfstring{$\Phi$}{Phi} close the gap?}
\label{sec:exp-phi}
\textbf{Planning through $\Phi$ learned from practice raises success; the same $\Phi$ learned from demonstrations does not.} We keep the hierarchy, the tasks and the planners' random streams fixed and change only the high level's transition model, from $f_H$ to $\Phi$ applied after $f_H$ (Eq.~\eqref{eq:closedloop}). Planning through $\Phi$ learned from practice improves success on Push-T, TwoRoom and PointMaze and for the released H-JEPA and HWM checkpoints on FourRoom (Fig.~\ref{fig:headline}, Table~\ref{tab:main}); on Push-T at the longest horizon it raises success from 24\% to 37\%. The gain comes from the agent's data, not from an extra model: $\Phi$ trained on 100k demonstrator transitions does not help in any setting of Table~\ref{tab:main}, and on TwoRoom and on the FourRoom tasks with a budget of one planning horizon it lowers success.

\begin{figure*}[t]
\centering
\includegraphics[width=\textwidth]{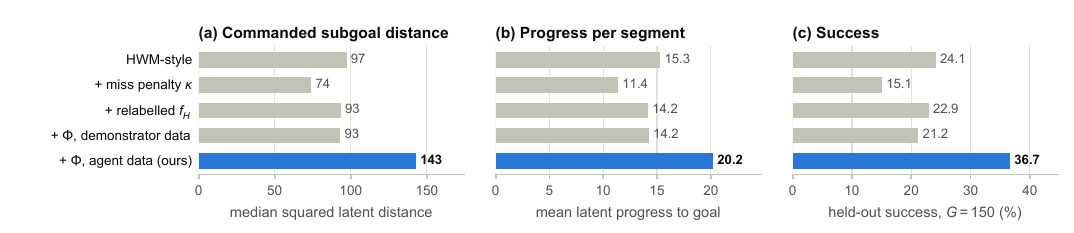}
\caption{\textbf{Planning through $\Phi$ aims farther and gets farther, as Proposition~\ref{prop:undershoot} predicts.} Push-T, $G{=}150$: (a)~how far the commanded subgoal lies from the current latent, (b)~progress toward the goal per segment, (c)~success. The miss penalty does the opposite, and relabelling $f_H$ or learning $\Phi$ from demonstrator data changes little.}
\label{fig:mechanism}
\end{figure*}

\paragraph{The alternatives fail as Proposition~\ref{prop:undershoot} predicts.} Penalising subgoals with a learned predictor $\kappa$ of the miss lowers success on Push-T and TwoRoom. Re-training $f_H$ on the agent's relabelled transitions does not help on Push-T or Cube; on TwoRoom it helps as much as $\Phi$ (80.4\% each; App.~\ref{app:mech}). The planners' own logs show why (Fig.~\ref{fig:mechanism}): planning through $\Phi$ commands subgoals 47\% farther from the current latent and makes 32\% more progress toward the goal per segment; the miss penalty commands shorter subgoals and makes less progress; the relabelled high level and $\Phi$ from demonstrator data behave like the offline hierarchy. This is the ordering of the undershoot model: $\Phi$ knows that the agent falls short and aims beyond, $\kappa$ knows only \emph{that} it falls short and retreats, and a relabelled $f_H$ predicts the landing but then commands it, so the agent falls short again.

\begin{figure*}[t]
\centering
\includegraphics[width=\textwidth]{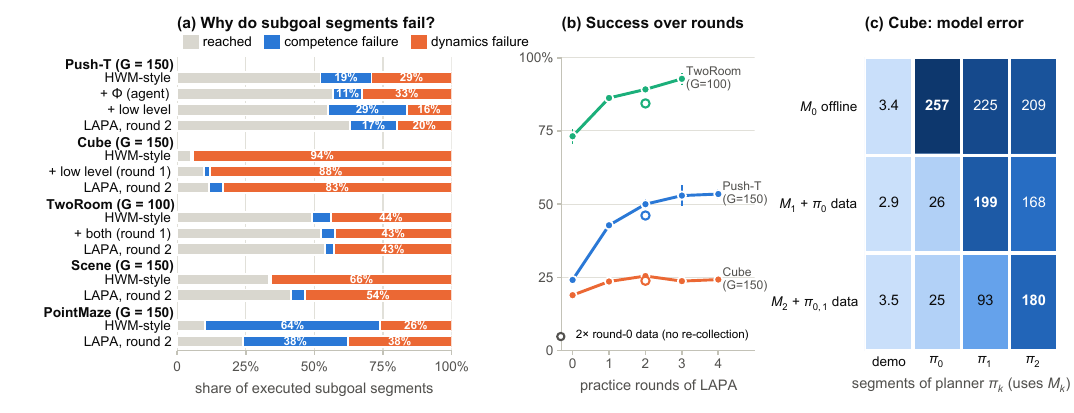}
\caption{\textbf{Attribution tells the two failure modes apart, and the planner must collect its own practice.} (a)~Fate of the executed subgoal segments: reached ($m\le\tau$), competence failure ($p>e$) or dynamics failure ($e\ge p$). $\Phi$ reduces competence failures on Push-T, while Cube fails almost only through dynamics. (b)~Success after each round of \lapa{} (mean $\pm$ s.e.\ over three seeds); hollow: the round-1 levels refit on as much round-0 data instead of re-collected practice. (c)~Cube: error of the low-level model $M_k$ on demonstrator segments and on the segments of planner $\pi_j$, which plans with $M_j$. Each model is accurate where it was trained, but its own planner finds states where it is wrong (bold).}
\label{fig:results}
\end{figure*}

\subsection{Which level should learn, and from which data?}
\label{sec:exp-route}
\begin{figure}[tb]
\centering
\includegraphics[width=\linewidth]{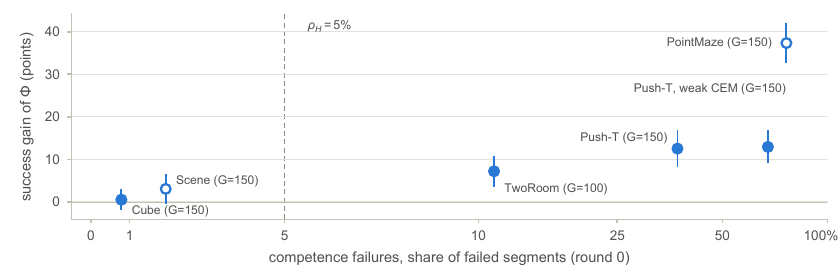}
\caption{\textbf{Attribution predicts when planning through $\Phi$ helps.} The more of the round-0 failures are competence failures, the more $\Phi$ gains over the offline hierarchy (longest goal offset; bootstrap 95\% CI over tasks). Filled: development domains (and Push-T with a weak low-level controller); hollow: held-out domains; dashed: $\rho_H$.}
\label{fig:routing}
\end{figure}

\paragraph{Attribution selects an update that helps.} Attribution of round-0 practice splits the failed segments very differently across domains (Fig.~\ref{fig:results}a): competence failures make up between a quarter and a half of them on Push-T, about a tenth on TwoRoom and at most 1\% on Cube, for every seed and threshold $\tau$ (App.~\ref{app:attr}). With $\rho_H=5\%$ and $\rho_L=50\%$, \lapa{} therefore updates both levels on Push-T and TwoRoom and only the low level on Cube. To test this choice, we evaluate every update in every domain. The gain of $\Phi$ grows with the share of competence failures (Fig.~\ref{fig:routing}); on Cube, $\Phi$ does not help, while the low-level update does. On Push-T the two updates are complementary: $\Phi$ reduces competence failures, low-level adaptation reduces dynamics failures but turns some of them into competence failures, and together they raise success at $G{=}150$ from 24\% to 43\% in one round.

The rule transfers to the released checkpoints unchanged. On FourRoom, 20--47\% of H-JEPA's failed round-0 segments are competence failures, so both levels are updated, and on three-room tasks $\Phi$ alone helps only the checkpoint with the largest competence share, as Fig.~\ref{fig:routing} predicts. On Push-T, AntMaze and Cube, competence failures are rare, so the rule updates only the low level (except for one Push-T checkpoint); the low-level updates help (H-JEPA on Cube only after the second round), whereas $\Phi$ alone does not (Table~\ref{tab:main}, App.~\ref{app:hjepa}).

\paragraph{Three levels.} In the released three-level checkpoints, competence failures make up at most 1.8\% of the failed top-level segments, so round 1 leaves the top level and adapts the low level. This raises one-horizon success on FourRoom from 51\% to 87\% (H-JEPA) and from 69\% to 92\% (HWM) and also helps on three-room tasks and AntMaze, whereas $\Phi$ at the top level, which the rule does not select, raises FourRoom success to 74\% (H-JEPA) and 85\% (HWM), less than the low-level update, and lowers it on three-room tasks and AntMaze (66\% and 41\%; Table~\ref{tab:main}); adapting only the low level does as well as round 1 (App.~\ref{app:hjepa}).

\paragraph{Practice should come from the current planner.} Every update changes where the planner goes, and the low-level model is wrong again there (Fig.~\ref{fig:results}c): on Cube, adaptation on round-0 data cuts the model's error on the round-0 planner's segments tenfold, but the planner that uses the adapted model reaches states where the error is large again. In success, refitting the round-1 levels on twice as much round-0 data adds nothing measurable on the three development domains, whereas as much data re-collected by the round-1 planner helps on all three (Fig.~\ref{fig:results}b). On H-JEPA's FourRoom tasks, round 1 shifts the failures to the high level, so round 2 refits only $\Phi$; it again beats the same amount of round-0 data on the official and the three-room tasks ($+4.7$ and $+15.0$ points), but not significantly with a budget of 120 steps ($+3.7$, $p=0.14$). On Push-T and TwoRoom, further rounds help: after four rounds Push-T reaches 54\% at $G{=}150$ and after three rounds TwoRoom reaches 93\% at $G{=}100$, with most of the gain in the first two rounds (App.~\ref{app:full}).

\subsection{Does attribution predict which update helps on held-out domains?}
\label{sec:exp-heldout}
\textbf{Attribution selected opposite levels on the two held-out domains, and in both the selected update helped more than the other.} Scene and PointMaze were added after every setting was fixed, so attribution of round-0 practice predicts, before any update is evaluated, which update will help. On Scene the gap is large (Table~\ref{tab:gap}), but competence failures make up only about 2\% of the failed segments: the agent misses its subgoals because its low-level model is wrong, not because it plans too short. \lapa{} therefore updates only the low level, predicting that this helps and $\Phi$ does not. Both predictions hold: the low-level update raises success at $G{=}150$ from 28\% to 38\%, whereas $\Phi$ changes it little and adds nothing to the low-level update in the first round. On PointMaze, three quarters of the failed segments are competence failures, so \lapa{} updates only $\Phi$. This prediction holds too: $\Phi$ raises success at $G{=}150$ from 9\% to 47\% (61\% after a second round), whereas $\Phi$ trained on 100k demonstrator transitions changes nothing, and adapting the low level cuts its error on the agent's actions twelvefold without raising success. An independent rebuild reproduces \lapa{}'s gains in all five LeWM domains ($+14.9$ points on average), including PointMaze (9\% to 59\%), and \lapa{} gains 9.8 points on average over adapting only the low level on the same practice budget (App.~\ref{app:rebuild}).
\section{Conclusion and Limitations}
\label{sec:conclusion}

Hierarchical world models trained offline model the demonstrator, not the agent that uses them, and offline data cannot reveal the difference once the agent leaves the demonstrations' support. With \lapa{}, a few hundred practice episodes suffice to model the agent's own closed loop. Planning through this model changes what the high level commands, as a minimal model predicts, and failure attribution, computed from the planner's own predictions, tells which level should learn from the practice, across two families of hierarchies, two or three levels and seven domains.

\paragraph{Limitations.} Our evidence comes from simulation, two families of hierarchical world models and planning-based low levels; a learned low-level policy is a natural next step, which attribution covers if the policy comes with a model of its outcome. $\Phi$ cannot help when the low level makes no progress (Cube before adaptation), practice cannot repair a world model that is far too weak (LIBERO-Goal, App.~\ref{app:libero}), and with three levels re-collection added nothing measurable over refitting on round-0 data (App.~\ref{app:hjepa}). On hardware, practice requires resets and supervision.\label{v2:endbody}

\section*{Impact Statement}
This work studies how robots and other embodied agents that plan with learned world models can learn from their own practice. Better long-horizon planning from offline data and a few hundred autonomous practice episodes could lower the cost of deploying such agents. The usual risks of autonomous practice apply: an agent that practises in the physical world can damage itself or its surroundings, so practice should be supervised or confined to safe workspaces. We are not aware of other specific societal consequences of this work.

\clearpage
\beginappendix
\numberwithin{equation}{section}

\noindent The appendix is organised as follows. App.~\ref{app:domains} shows one task of every task set and describes the five domains, how we generated the offline data for the two held-out domains, how we trained their world models, the task protocol, and a sixth domain (LIBERO-Goal) on which no planner works well enough to compare methods. App.~\ref{app:examples} shows typical episodes and visualizes the landing model and attribution. App.~\ref{app:related} extends the related work. App.~\ref{app:proofs} proves Propositions~\ref{prop:nonid}--\ref{prop:undershoot}, delimits their scope, and analyses hindsight pseudo-labels, a changing controller and what attribution certifies. App.~\ref{app:idem} checks the assumptions on logged and dedicated runs. App.~\ref{app:impl} lists every model, planner and training hyperparameter. App.~\ref{app:stats} details the statistical analysis. App.~\ref{app:results} reports the full results: success per goal offset and high-level seed, all paired comparisons, the failure attribution per domain and round, the planners' signatures in every domain, the low-level DAgger matrices, the controller-strength study, the baselines and the ablations. App.~\ref{app:maze} analyses the released HWM implementation. App.~\ref{app:hjepa} details the H-JEPA family: models, planners, tasks, attribution per round, the gap, and success per checkpoint. App.~\ref{app:rebuild} reports an independent rebuild of the LeWM-family pipeline. App.~\ref{app:compute} reports compute.

\section{Domains, Data and Task Protocol}
\label{app:domains}

\begin{figure}[h]
\centering
\includegraphics[width=\textwidth]{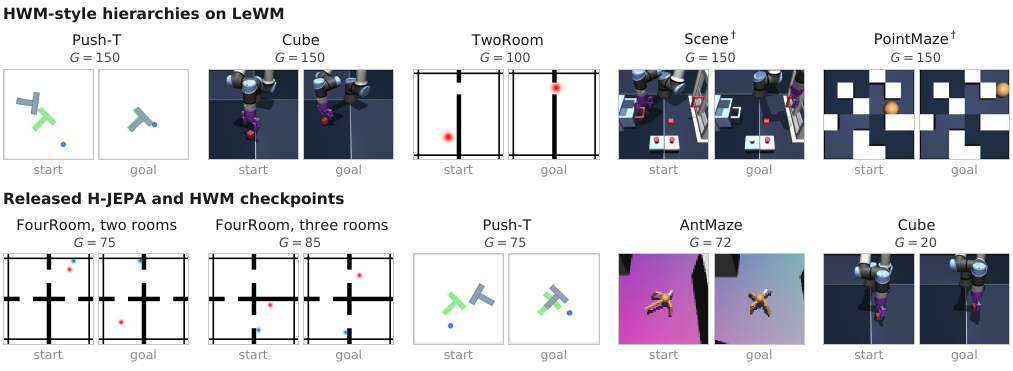}
\caption{\textbf{One task of every task set, as the planner receives it} (start and goal image). Top: the HWM-style hierarchies on LeWM, the first held-out task at the longest goal offset $G$, a task on which every method is evaluated; $^\dagger$held out until the method was fixed. Bottom: the released H-JEPA and HWM checkpoints, the first task of each task set, whose goal lies $G$ steps after the start in the demonstration the task was cut from. AntMaze observations are $64\times64$ pixels, all others $224\times224$. On Push-T, the goal is the pose of the grey block.}
\label{fig:tasks}
\end{figure}

Fig.~\ref{fig:tasks} shows one task of every task set as the planner receives it; App.~\ref{app:examples} shows typical episodes.

\subsection{Task protocol (all domains)}
A task starts from the recorded simulator state of a held-out episode and uses the state $G$ steps later in the same episode as the goal~\citep{zhu2026ade2ejepa}; the planner receives the archived start and goal images, never the state. The step budget is $2G$. Held-out tasks come from the 10\% of episodes reserved by a fixed seeded split (identical for every method and seed); practice tasks come from the remaining 90\%. For each goal offset we draw 50 tasks per evaluation seed for five seeds, i.e.\ 250 tasks, and every method is evaluated on exactly these tasks with shared CEM random streams (the planner reseeds its generators per task). In every domain except Push-T, many tasks with small $G$ need no motion of the objects that define success and would be free successes; we therefore keep only \emph{non-trivial} tasks, defined per domain below, in which the start does not already satisfy the goal with a margin.

\subsection{Development domains}
\paragraph{Push-T~\citep{chi2023diffusion}.} A point agent pushes a T-shaped block to a target pose; 2-D actions; LeWM's released expert dataset (18.7k episodes) and checkpoint. Success uses the official pose tolerance and is checked after every step. $G\in\{25,50,100,150\}$.
\paragraph{OGBench Cube (single)~\citep{park2025ogbench,zoabi2026hamiltonian}.} A 6-DoF arm with a gripper moves one cube; 5-D actions (end-effector displacement, yaw, gripper); LeWM's released dataset (10k noisy-expert episodes of 201 steps) and checkpoint. Success: the cube within 4\,cm of its goal position (the environment's own criterion). Non-trivial: the demonstrator moved the cube by more than 5\,cm between start and goal (26--46\% of the standard tasks are free successes otherwise). $G\in\{25,50,100,150\}$.
\paragraph{TwoRoom~\citep{sobal2025pldm,terver2026ebjepa}.} A point agent navigates between two rooms through a door; 2-D actions; LeWM's released dataset (10k episodes of at most 101 steps) and checkpoint. Success: within 16\,px of the goal. Non-trivial: the agent moved by more than 32\,px. $G\in\{25,50,100\}$.

\subsection{Held-out domains}
Both held-out domains were added after the method, all hyperparameters and the routing thresholds had been fixed on the development domains; every setting is reused unchanged. PointMaze was added last, after the Scene routing decisions were known. Its rendering was changed once, before any hierarchy or update was evaluated on it, because flat CEM solved none of the non-trivial tasks with the first world model (see below).

\paragraph{OGBench Scene~\citep{park2025ogbench}.} The arm of Cube in a scene with a cube, a drawer, a sliding window and two buttons that lock and unlock the drawer and the window. Long-horizon tasks require sequences of sub-tasks (e.g.\ unlock, open, place, close). \emph{Data.} No pixel dataset with simulator states exists at LeWM's resolution, so we generated one with the stack LeWM used for Cube: stable-worldmodel's OGBench environment with OGBench's Markov oracles in data-collection mode (a new random sub-task whenever the current one is done, episode-level Gaussian action noise with standard deviation drawn from $U(0,0.1)$), 5{,}000 episodes of 301 steps (1.5M frames) rendered natively at $224\times224$ with the camera and settings of the evaluation environment. \emph{Success:} the environment's task-mode criterion with the full goal configuration of the goal frame (cube within 4\,cm, both button states equal, drawer and window within 4\,cm). \emph{Non-trivial:} the cube, drawer or window moved by more than 5\,cm, or a button toggled. $G\in\{25,50,100,150\}$.

\paragraph{OGBench PointMaze (medium)~\citep{park2025ogbench,toso2026unstable}.} A point agent in OGBench's medium maze (an $8\times8$ grid of 4$\times$4-unit cells with walls on the border; 26 free cells), seen from OGBench's fixed top-down camera, with the agent drawn as a disc of radius 2.0 instead of 0.7 (rendering only; the physics is unchanged; see below); 2-D actions that displace the agent by $0.2\,a$ per step. \emph{Data.} As for Scene, no pixel dataset with simulator states exists at LeWM's resolution, so we generated one with OGBench's own shortest-path oracle (the next cell centre on a breadth-first path to the goal, as in OGBench's \emph{navigate} datasets): from a uniformly drawn free cell, the agent repeatedly walks to a uniformly drawn point in another free cell; the action is the unit vector to the next waypoint plus Gaussian noise whose standard deviation is drawn per episode from $U(0.1,0.5)$. 2{,}000 episodes of 501 steps (1.0M frames), rendered at $224\times224$ in OGBench's pixel mode (no goal marker); the agent's position is stored with every frame, and placing the agent there reproduces the frame exactly. \emph{Success:} OGBench's criterion for the point agent, within 1.0 of the goal position. \emph{Non-trivial:} start and goal more than 1.25 apart. \emph{Executed actions.} The environment does not clip actions, so every executed primitive action is clipped to the action space $[-1,1]$, and the low-level CEM rolls the world model out on the clipped actions. $G\in\{25,50,100,150\}$.

\subsection{World models for the held-out domains}
We train LeWM with the official recipe (le-wm's configuration files): ViT-tiny/14 at 224 pixels, frameskip 5, history 3, one prediction step, loss = next-embedding MSE $+\,0.09\cdot$SIGReg~\citep{balestriero2025lejepa} (17 knots, 1024 projections), AdamW with learning rate $5\cdot10^{-5}$ and weight decay $10^{-3}$, warm-up and cosine decay, bf16, gradient clipping at 1. We split by episode, with the same seeded split as the evaluation, so the world model never sees a held-out episode. Both train for 60k steps on one GPU (batch 128). PointMaze's frames differ only in the position of a small agent, and the exponential running statistics of the BatchNorm layers in LeWM's two projection heads lag the changing encoder during training: for the first PointMaze model (see below), the next-embedding error on validation windows at 5k steps was 0.75 in evaluation mode against 0.022 with batch statistics, and for the final model the evaluation-mode error caught up with the training error only as the learning rate decayed (0.74 at 10k steps, 0.0019 at 60k). After training we therefore recompute these statistics over 38{,}400 training windows with the weights fixed (as in SWA's BatchNorm update). For the final model the gap had already closed, and the recomputation changes the evaluation-mode error only slightly (from 0.0019 to 0.0018, against 0.0044 with batch statistics); the planner always runs the model in evaluation mode. Scene does not need this (its evaluation-mode and batch-statistics errors agree). The released LeWM checkpoints of the development domains were trained by their authors on random windows of all episodes, including the held-out episodes our evaluation tasks are drawn from; this holds for every planner we compare on them. The Scene and PointMaze models never see an evaluation episode.

\paragraph{Rendering of the PointMaze agent.} Our first PointMaze world model used OGBench's rendering unchanged, in which the agent covers about ten pixels of the $224\times224$ frame. Its one-step predictions were accurate, but latent CEM could not use it: flat CEM solved none of the non-trivial tasks at $G{=}25$ or $G{=}50$, on training tasks as on held-out ones. The squared latent distance between two frames was already close to its value for unrelated frames ($2\times192\approx384$ for SIGReg's isotropic embeddings~\citep{klindt2026lejepawm}) when the agent had moved by less than a quarter of a cell, so the CEM objective carried no information about the direction to a goal. Before evaluating any planner, we therefore changed only the rendering (every hierarchy relies on the same latent distance~\citep{wang2026straightening}), choosing among three render-only variants with a pilot on training data: 300 episodes per variant with identical trajectories, a LeWM trained for 15k steps with BatchNorm recalibration, and two world-model checks, the latent distance as a function of the distance between agent positions and flat CEM on 20 non-trivial \emph{training} tasks per goal offset (Table~\ref{tab:render-pilot}). Drawing the agent larger and following it with an agent-centred camera over OGBench's position-coded floor both make the latent distance grow smoothly over about half a cell and make short tasks solvable; we kept OGBench's fixed view with the larger agent, which solved slightly more tasks, keeps the observation of the standard benchmark, and compresses to a third of the size. The study then used a new dataset and world model with this rendering (above) and every setting unchanged.

\begin{table}[h]
\centering
\caption{PointMaze rendering pilot (training data only): next-embedding error on validation windows (evaluation mode, after BatchNorm recalibration), mean squared latent distance between frames whose agent positions are $d$ apart (unrelated frames: $\approx 384$), and flat CEM success on 20 non-trivial training tasks per goal offset.}
\label{tab:render-pilot}
\small
\setlength{\tabcolsep}{3pt}
\begin{tabular}{lccccc}
\toprule
& & \multicolumn{2}{c}{latent dist.} & \multicolumn{2}{c}{flat success} \\
\cmidrule(lr){3-4}\cmidrule(lr){5-6}
Rendering & error & $d<0.94$ & $1.7{\le}d{<}2.8$ & $G{=}25$ & $G{=}50$ \\
\midrule
OGBench (radius 0.7) & 0.0051 & 323 & 326 & 0\% & 0\% \\
Larger agent (radius 2.0) & 0.0038 & 142 & 376 & 40\% & 15\% \\
Agent-centred camera & 0.0023 & 105 & 402 & 35\% & 10\% \\
\bottomrule
\end{tabular}
\end{table}

\subsection{LIBERO-Goal: a negative result}
\label{app:libero}
We also built LIBERO-Goal~\citep{liu2023libero} (a Franka arm in one kitchen with ten tasks and 50 human demonstrations each): the demonstrations re-rendered at $224\times224$ from their recorded simulator states, plus two noisy closed-loop replays per demonstration (1{,}500 episodes, 191k frames), a split by demonstration, and LeWM trained with the same recipe for 30k steps. With this world model, latent CEM is too weak for LIBERO's contact-rich, 7-D control: flat CEM solves 10.0\% of the non-trivial tasks at $G{=}25$, 2.0\% at $G{=}50$ and 0.4\% at $G{=}100$, even with the low-level CEM rolling the model out on the executed (clipped, binary-gripper) actions, and the HWM-style hierarchy and every variant of it solve 0--0.4\% at $G{=}100$. In round-0 practice, 93--94\% of the hierarchy's subgoal segments reach their subgoal, every miss is a model error (competence share 0\% for all three high-level seeds), and \lapa{} updates only the low level; but adapting the low level on 400 practice episodes does not raise success (practice tasks at $G{=}50$: 33.9\% before, 33.0\% after). A substantially better low-level model is a prerequisite for evaluating hierarchies on LIBERO, so we do not report method comparisons there.
\section{Typical Episodes and Mechanisms}
\label{app:examples}

\begin{figure}[h]
\centering
\includegraphics[width=\textwidth]{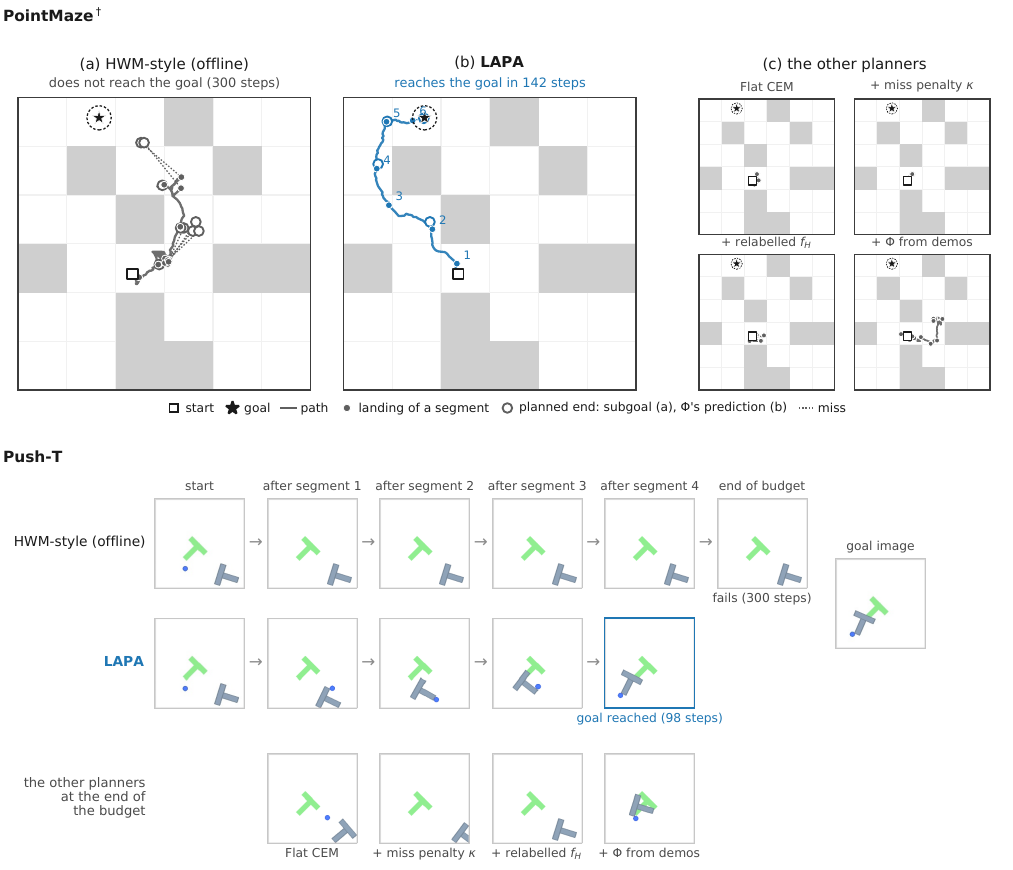}
\caption{\textbf{Typical held-out tasks} ($G=150$). Top, PointMaze: (a) the offline hierarchy's subgoals (open circles) often lie about a cell from where its agent lands (filled dots), and it does not reach the goal; (b) \lapa{} plans with $\Phi$'s prediction of each landing (open circles), lands within a unit of where it planned and reaches the goal in six segments; (c) the other planners stay near the start. Bottom, Push-T: \lapa{} pushes the block into its goal pose in four segments, whereas the offline hierarchy never moves it and the other planners fail too.}
\label{fig:showcase}
\end{figure}

\begin{figure}[h]
\centering
\includegraphics[width=\textwidth]{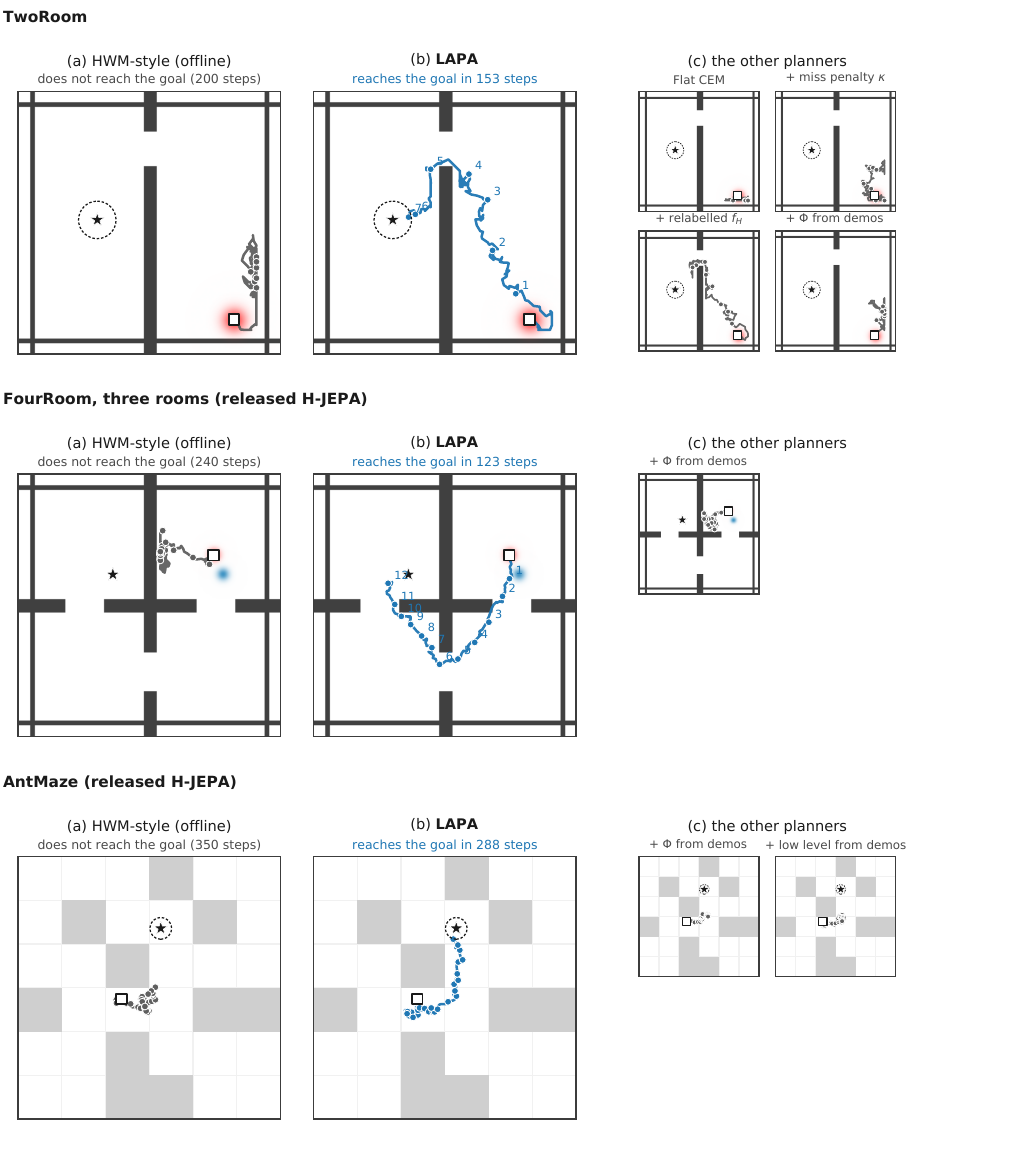}
\caption{\textbf{Typical held-out navigation tasks.} Top, TwoRoom ($G=100$): \lapa{} leaves the start room through the door and reaches the goal; the other planners stay in the start room. Middle, FourRoom with three rooms and a closed door (released H-JEPA): \lapa{} takes the detour through three doors and reaches the goal; the offline planner and $\Phi$ from demonstrations stay in the start room. Bottom, AntMaze (released H-JEPA): with its low level adapted on its own practice, \lapa{} walks the ant along the corridor and up to the goal; the offline planner and the planners trained on demonstrations stay near the start.}
\label{fig:showcase_nav}
\end{figure}

\begin{figure}[h]
\centering
\includegraphics[width=\textwidth]{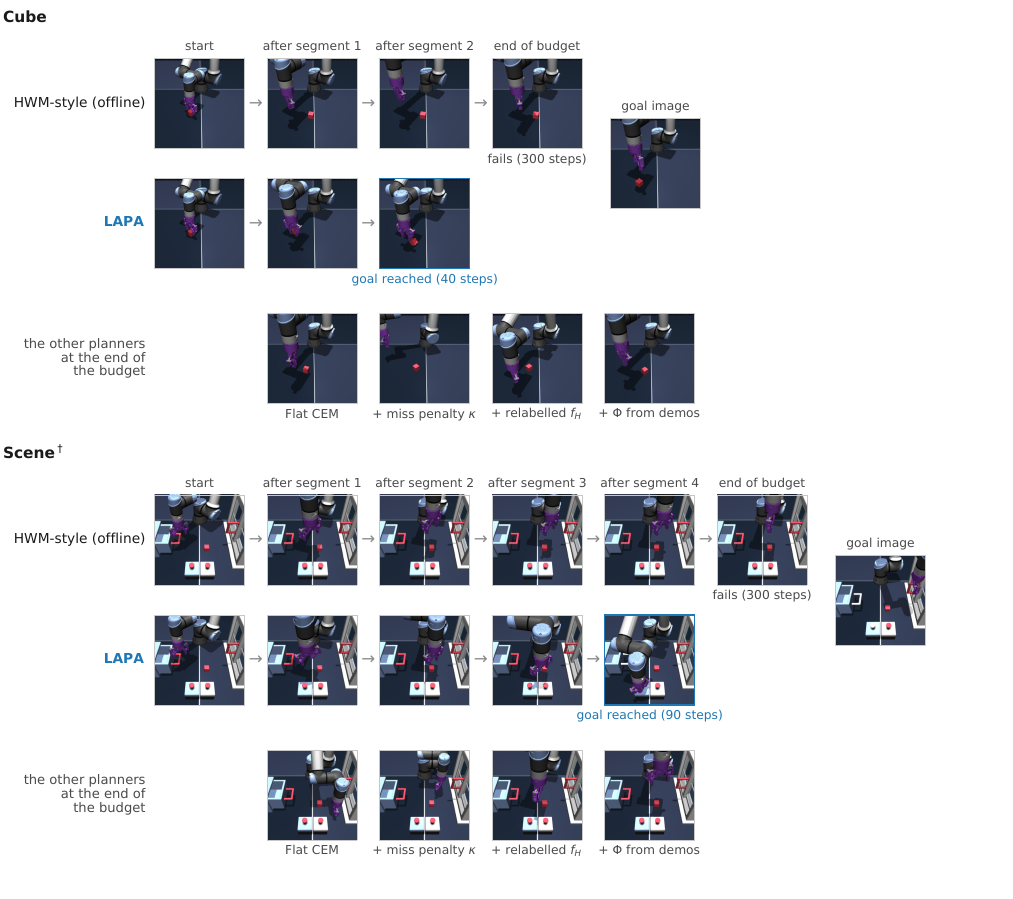}
\caption{\textbf{Typical held-out manipulation tasks} ($G=150$). Cube: \lapa{} moves the cube to its goal position in two segments. Scene: the goal differs from the start only in the state of one button, and \lapa{} presses it in four segments. The offline hierarchy and the other planners fail on both tasks.}
\label{fig:showcase_manip}
\end{figure}

\begin{figure}[h]
\centering
\includegraphics[width=\textwidth]{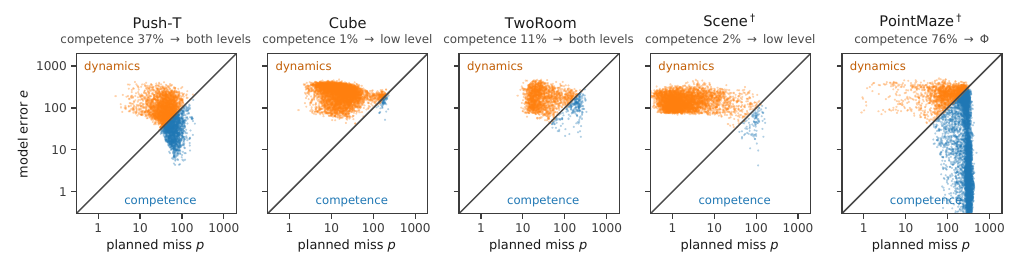}
\caption{\textbf{Attribution at a glance.} Every failed segment of round-0 practice (three high-level seeds) as a point: planned miss $p$ against model error $e$. Below the diagonal the plan already misses the subgoal (competence, blue); above it the model mispredicts the landing (dynamics, orange). The shares decide which level \lapa{} updates (above each panel).}
\label{fig:attrscatter}
\end{figure}

\begin{figure}[h]
\centering
\includegraphics[width=\textwidth]{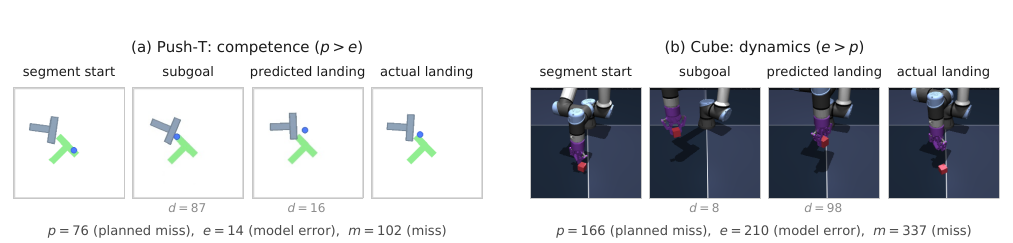}
\caption{\textbf{One failed segment of each class} (offline hierarchy, the tasks of Fig.~\ref{fig:tasks}): segment start; subgoal and the low-level model's predicted landing (nearest training frames, at squared latent distance $d$); actual landing. (a) Push-T, competence: by its own model the plan misses the subgoal ($p=76>e=14$). (b) Cube, dynamics: the predicted landing holds the cube in the gripper, but the cube stays on the table ($e=210>p=166$).}
\label{fig:attrseg}
\end{figure}

Figs.~\ref{fig:showcase}--\ref{fig:showcase_manip} show typical held-out tasks on which \lapa{}, after one round of practice, succeeds and every other planner fails, in every LeWM domain and on FourRoom and AntMaze with the released H-JEPA. Figs.~\ref{fig:attrscatter} and~\ref{fig:attrseg} visualize attribution. The PointMaze, Push-T and TwoRoom episodes are logged evaluation episodes, replayed from their logged actions; the Cube, Scene, FourRoom and AntMaze episodes are re-runs of the same tasks with the same models, seeds and settings, recorded for these figures. Subgoals and predicted landings are latent vectors and are drawn at their nearest frame: on PointMaze, the agent position whose rendered frame has the nearest latent; on Push-T and Cube, the nearest offline training frame.

\FloatBarrier   %

\section{Extended Related Work}
\label{app:related}

\paragraph{Where the competence gap comes from.} A hierarchical planner composes two learned objects: a model of where macro-actions lead and a controller that pursues the resulting subgoals. Whenever the first is learned from someone else's behaviour, the composition inherits a mismatch. In hierarchical RL this is the non-stationarity of the worker as seen by the manager~\citep{nachum2018hiro,levy2019hac}, handled by relabelling transitions with what the worker achieved; in offline goal-conditioned RL, subgoal selection is regularised toward states the data reaches within $k$ steps~\citep{park2023hiql}; in hierarchical policies with generative subgoal models, the subgoal generator is trained on demonstrations while the low-level policy is trained separately~\citep{black2024susie,du2023unipi}, and our attribution applies to them whenever the low level exposes a prediction of its own outcome. Our setting isolates the mismatch cleanly: both levels are frozen pretrained models, so the gap is measurable segment by segment, and the low level is an optimiser whose own prediction of its outcome is available for free.

\paragraph{Reachability estimates versus landing models.} SoRB and LEAP~\citep{eysenbach2019sorb,nasiriany2019leap} plan over subgoals whose reachability is scored by the agent's goal-conditioned value function, HRAC~\citep{zhang2020hrac} restricts subgoals to a learned $k$-step adjacency region, and SURVEYOR~\citep{ahmad2026surveyor} calibrates a tolerance for reusing latent plans. All of these keep the assumption that a subgoal, if chosen, is reached, and only restrict \emph{which} subgoals may be chosen. Proposition~\ref{prop:undershoot} shows why this is weaker than predicting \emph{where} the agent lands when the shortfall is systematic: a restriction can only shrink the set of commands, while a landing model can exploit the shortfall by commanding beyond the goal. Our miss-penalty baseline $\kappa$ is the planning analogue of these restrictions.

\paragraph{Model learning on the agent's own distribution.} The value of training models on the states the current policy visits is classical in model-based RL~\citep{ross2012agnostic,talvitie2017selfcorrecting,janner2019mbpo} and in imitation~\citep{ross2011dagger}; objective mismatch~\citep{lambert2020objective} and model exploitation by planners~\citep{chua2018pets} explain why offline models fail under optimisation. Our low-level adaptation and its DAgger matrices reproduce these effects for a JEPA~\citep{chen2025vljepa,balestriero2026platonic} world model under latent MPC; the new element is that the same logic applies one level up, where the ``model'' is the high level's belief about the agent's own controller, and that attribution tells which of the two models a given failure implicates.

\paragraph{Test-time and real-world adaptation of latent world models.} AdaJEPA~\citep{wang2026adajepa} adapts a flat JEPA~\citep{huang2026stp,feng2026tsjepa} world model at test time from observed transitions; SimDist~\citep{levy2026simdist} pretrains latent dynamics in simulation and fine-tunes them on real data. Both adapt the dynamics; in our terms they address dynamics failures only. Reward-based world models such as Dreamer and TD-MPC~\citep{hafner2023dreamerv3,hansen2022tdmpc} learn on-policy from rewards, which is not our setting. On Push-T and TwoRoom, adapting the dynamics alone leaves most of the long-horizon gain on the table (Table~\ref{tab:main}), because competence failures remain and even increase as the model improves (Fig.~\ref{fig:results}a).

\paragraph{Robustness evaluations of offline robot learning.} LIBERO-PRO and LIBERO-Plus~\citep{zhou2025liberopro,fei2025liberoplus} perturb objects, initial states, instructions, camera viewpoints, lighting and backgrounds, and report that policies scoring above 90\% on LIBERO~\citep{liu2023libero} collapse under modest perturbations. These results and ours share a lesson: what is learned from demonstrations describes the demonstrations. Agent-in-the-loop practice is one way to learn what the deployed system will actually do.
\section{Proofs}
\label{app:proofs}

Throughout, latents evolve under a segment-level transition kernel $\mathcal T(z'\mid z,a_{1:T})$ on $\mathcal Z$. Treating the latent process as Markov at segment boundaries is an idealisation (the encoder sees a single frame), which the planners themselves make. The low-level controller is a (possibly randomised) map $\pi_L(\mathrm d a_{1:T}\mid z,\hat z)$ that may depend on the offline dataset $\mathcal D$ (e.g.\ through a world model trained on $\mathcal D$) and on its own random seed, but not on $\mathcal T$ directly.

\subsection{Proposition~\ref{prop:nonid} (non-identifiability)}

\begin{proof}
\emph{Construction.} Let $d_{\mathcal D}$ be the distribution of segment-level state-action pairs $(z,a_{1:T})$ in the offline data, generated by a start distribution $\rho_0$, a demonstrator $\pi_D$ and dynamics $\mathcal T_1$, and let $S=\operatorname{supp}d_{\mathcal D}$. By assumption there is a command $(z_0,\hat z_0)$ from which the controller leaves $S$ with positive probability: the set $A=\{a:(z_0,a)\notin S\}$ of action segments that leave the support (open, since $S$ is closed) has
\begin{equation}
q:=\pi_L(A\mid z_0,\hat z_0)>0 .
\end{equation}
Pick any $v\in\mathbb R^d$, $v\ne0$, such that the shifted kernel stays in $\mathcal Z$ (e.g.\ $\mathcal Z=\mathbb R^d$), and define $\mathcal T_2$ by moving every landing by $v$ off the support:
\begin{equation}
\mathcal T_2(\cdot\mid z,a)=
\begin{cases}
\mathcal T_1(\cdot-v\mid z,a), & (z,a)\notin S,\\[2pt]
\mathcal T_1(\cdot\mid z,a), & (z,a)\in S.
\end{cases}
\end{equation}

(i)~\emph{The data distribution is unchanged.} A trajectory of the demonstrator visits $S$ almost surely, and on $S$ the two kernels coincide. By induction over segments, the joint law of every trajectory, and therefore of $\mathcal D$, is the same under $\mathcal T_1$ and $\mathcal T_2$. In particular $\pi_L$, which is a function of $\mathcal D$ and of an independent seed, has the same law in both environments, and so has any estimator $\hat\varphi=\hat\varphi(\mathcal D)$.

(ii)~\emph{The landing differs.} Let $\varphi_i$ be the mean of the landing kernel~\eqref{eq:closedloop-kernel} under $\mathcal T_i$. The two kernels coincide for $a\notin A$, and for $a\in A$ the kernel $\mathcal T_2$ is $\mathcal T_1$ moved by $v$. Hence
\begin{align}
\varphi_2(z_0,\hat z_0)-\varphi_1(z_0,\hat z_0)
&=\int\Big(\int z'\,\mathcal T_2(\mathrm dz'\mid z_0,a)-\int z'\,\mathcal T_1(\mathrm dz'\mid z_0,a)\Big)\,\pi_L(\mathrm da\mid z_0,\hat z_0) \notag\\
&=\int_{A}\Big(\int (y+v)\,\mathcal T_1(\mathrm dy\mid z_0,a)-\int y\,\mathcal T_1(\mathrm dy\mid z_0,a)\Big)\,\pi_L(\mathrm da\mid z_0,\hat z_0) \notag\\
&=v\;\pi_L(A\mid z_0,\hat z_0) \notag\\
&=q\,v\;\neq\;0 .
\end{align}

(iii)~\emph{Two-point bound.} Fix a dataset, and with it $\pi_L$, the command and the two landing means. Because $\hat\varphi$ has the same law under both environments, both expectations can be taken under one law $\mathbb E$, and the triangle inequality gives
\begin{align}
\mathbb E_1\lVert\hat\varphi-\varphi_1\rVert+\mathbb E_2\lVert\hat\varphi-\varphi_2\rVert
&=\mathbb E\big[\lVert\hat\varphi-\varphi_1\rVert+\lVert\hat\varphi-\varphi_2\rVert\big] \notag\\
&\ge\lVert\varphi_1-\varphi_2\rVert .
\end{align}
The larger of the two terms on the left is therefore at least $\tfrac12\lVert\varphi_1-\varphi_2\rVert$~\citep{tsybakov2009}. The inequality holds for every dataset for which the support condition holds, and therefore also in expectation over $\mathcal D$, whose law is the same in both environments.
\end{proof}

\begin{remark}[Scope]
\label{rem:scope}
The support condition is an assumption on distributions. That the action segments a planner returns differ from every \emph{recorded} demonstration does not establish it: a demonstrator with full-support noise covers them in principle, and the obstacle is then the finite sample and the shift between the data and the controller's distribution, not identifiability. Our low-level DAgger matrices (Fig.~\ref{fig:results}c, App.~\ref{app:dagger}) quantify that shift: on Cube the model's 25-step error on the agent's segments is $29\times$ its error on demonstrator segments, which shows that the demonstrations carry little mass where the agent acts, not that they carry none. The proposition also leaves $\mathcal T$ unrestricted outside $S$; under structural assumptions on the dynamics (a parametric or smooth class, say), offline data may identify $\varphi$. In short, the result rules out a general offline guarantee, not offline estimation in every case. Running the controller inside the offline low-level model gives an imagined landing $\zterm$ without interaction. Its distance to the command is the planned miss $p$, a function of $\mathcal D$ that the proposition does not concern; its distance to the real landing is the model error $e$ on the controller's own segments, which is the part the proposition concerns and which only execution measures. A landing model fit on imagined landings therefore captures the planned part of the gap and inherits the low level's error, which dominates on Cube and Scene (Table~\ref{tab:v2-attr}); App.~\ref{app:predland} tests this on landings predicted from practice states and commands.

Agent practice needs neither condition: for a fixed controller it samples $(z,\hat z,\zreal)$ from $P_L$ itself, so the least-squares regression of $\zreal$ on the executed pairs $(z,\hat z)$ is a consistent estimator of $\varphi$ on the distribution of commands the planner issues. Pseudo-labels and a controller that changes between rounds alter the regression target; App.~\ref{app:hindsight} and~\ref{app:drift} quantify by how much.
\end{remark}

\subsection{Proposition~\ref{prop:bound} (planning error)}

\begin{proof}
\emph{Notation.} Fix a plan $U=u_{0:K-1}$. For each step $k$ write
\begin{alignat}{2}
F_k(z)&=\varphi\big(z,f_H(z,u_k)\big) &\qquad&\text{(the mean closed-loop step)}, \notag\\
\hat F_k(z)&=\Phi\big(z,f_H(z,u_k)\big) &&\text{(its model)}, \notag\\
G_k(z)&=f_H(z,u_k) &&\text{(the HWM step)}.
\end{alignat}
From a common start $z_0=\hat z^\Phi_0=\hat z^H_0$, the mean recursion and the two rollouts are
\begin{equation}
z_{k+1}=F_k(z_k),\qquad
\hat z^\Phi_{k+1}=\hat F_k(\hat z^\Phi_k),\qquad
\hat z^H_{k+1}=G_k(\hat z^H_k).
\end{equation}
The pairs $\big(\hat z^\Phi_k,f_H(\hat z^\Phi_k,u_k)\big)$ belong to $\mathcal Q$ by definition, so $\lVert\hat F_k(\hat z^\Phi_k)-F_k(\hat z^\Phi_k)\rVert\le\varepsilon$.

\emph{Rollout through $\Phi$.} Adding and subtracting $F_k(\hat z^\Phi_k)$, and using that $F_k$ is $L$-Lipschitz,
\begin{align}
\lVert\hat z^\Phi_{k+1}-z_{k+1}\rVert
&\le\lVert\hat F_k(\hat z^\Phi_k)-F_k(\hat z^\Phi_k)\rVert+\lVert F_k(\hat z^\Phi_k)-F_k(z_k)\rVert \notag\\
&\le\varepsilon+L\,\lVert\hat z^\Phi_k-z_k\rVert .
\end{align}
Unrolling this recursion from $\hat z^\Phi_0=z_0$ gives
\begin{equation}
\lVert\hat z^\Phi_K-z_K\rVert\;\le\;\varepsilon\sum_{k<K}L^k\;=\;\varepsilon S_K .
\end{equation}

\emph{HWM rollout.} By the definition of the gap, $G_k(z)=F_k(z)-\Delta(z,u_k)$. Hence
\begin{align}
\lVert\hat z^H_{k+1}-z_{k+1}\rVert
&=\lVert F_k(\hat z^H_k)-F_k(z_k)-\Delta(\hat z^H_k,u_k)\rVert \notag\\
&\le L\,\lVert\hat z^H_k-z_k\rVert+\lVert\Delta(\hat z^H_k,u_k)\rVert ,
\end{align}
and unrolling from $\hat z^H_0=z_0$,
\begin{equation}
\lVert\hat z^H_K-z_K\rVert\;\le\;\sum_{k<K}L^{K-1-k}\,\lVert\Delta(\hat z^H_k,u_k)\rVert .
\end{equation}

\emph{From latents to costs.} Because the cost is $\beta$-Lipschitz,
\begin{equation}
\big|\hat J_\Phi(U)-J(U)\big|\;\le\;\beta\,\lVert\hat z^\Phi_K-z_K\rVert\;\le\;\beta\,\varepsilon\,S_K ,
\end{equation}
and the same step turns the HWM bound into the second inequality. For the planner's cost $\min_k\lVert z_k-z_g\rVert^2$, the same argument applies to every prefix: the first bound is unchanged because $S_k\le S_K$, and the second holds with the largest of its prefix sums, $\max_{k\le K}\sum_{j<k}L^{k-1-j}\lVert\Delta(\hat z^H_j,u_j)\rVert$.

\emph{Near-optimal plans.} Let $U_\Phi$ minimise $\hat J_\Phi$ up to $\delta$, i.e.\ $\hat J_\Phi(U_\Phi)\le\inf_U\hat J_\Phi(U)+\delta$. For every plan $U^\star$,
\begin{alignat}{2}
J(U_\Phi)
&\le\hat J_\Phi(U_\Phi)+\beta\varepsilon S_K &\qquad&\text{(first bound)} \notag\\
&\le\hat J_\Phi(U^\star)+\delta+\beta\varepsilon S_K &&\text{($U_\Phi$ is $\delta$-optimal for $\hat J_\Phi$)} \notag\\
&\le J(U^\star)+2\beta\varepsilon S_K+\delta &&\text{(first bound).}
\end{alignat}
Taking the infimum over $U^\star$ gives the claim.
\end{proof}

\begin{remark}[Scope]
(a)~\emph{Uniform versus average error.} The assumption is a bound on $\mathcal Q$, the inputs that the planner's rollouts query, not on the training distribution. Regression controls the average error where practice put data; an optimiser can steer rollouts to inputs where $\Phi$ is wrong in its favour, so the proposition is conditional: \emph{if} the landing model is accurate where the planner looks, the planning error is controlled. Re-collecting practice with the current planner (Alg.~\ref{alg:ail}) moves data to those inputs, and the ensemble spread we log is a diagnostic of where it is missing.

(b)~\emph{A surrogate objective.} $J$ is the cost of the deterministic mean recursion~\citep{gogl2026varjepa}. With stochastic landings $Z_k$ and a cost $c$,
\begin{alignat}{2}
\mathbb E[Z_{k+1}]=\mathbb E[F_k(Z_k)]&\ne F_k(\mathbb E[Z_k]) &\qquad&\text{unless $F_k$ is affine}, \notag\\
\mathbb E[c(Z_K)]&\ne c(\mathbb E[Z_K]) &&\text{for a nonlinear cost},
\end{alignat}
so $J$ is neither the expected cost of the closed loop nor the cost of its mean trajectory; the three coincide when landings are deterministic. The proposition therefore bounds a planning error in latent cost, as both planners use point predictions~\citep{huang2026vjepa,giakoumoglou2026sjepa}; it does not bound the success rate.

(c)~\emph{Upper bounds.} The second inequality says that the HWM rollout \emph{can} be wrong by the accumulated gap, not that it is: a gap that shifts the cost of every plan equally leaves the chosen plan unchanged. That the loss can be real is shown by Proposition~\ref{prop:undershoot}(ii) and, empirically, by Sec.~\ref{sec:experiments}.
\end{remark}

\subsection{Proposition~\ref{prop:undershoot} (correct, do not penalise)}

\begin{proof}
\emph{Setup.} Write $z_g=z+De$ with $\lVert e\rVert=1$. By symmetry all optimal commands lie on the ray $z+se$, $s\ge0$. Commanding $z+se$ lands the agent at
\begin{equation}
\varphi(z,z+se)=z+\alpha s\,e,
\qquad\text{at distance}\qquad
\lVert\varphi(z,z+se)-z_g\rVert=|D-\alpha s|
\end{equation}
from the goal. Each planner chooses $s\in[0,R]$ to minimise its own predicted cost.

(i)~\emph{Planning through $\Phi=\varphi$.} The planner predicts the landing correctly and solves
\begin{equation}
\min_{0\le s\le R}\,(D-\alpha s)^2 .
\end{equation}
Since $D\le\alpha R$, the minimiser $s=D/\alpha\le R$ is feasible, and the agent lands on the goal: the distance is $0$.

(ii)~\emph{HWM.} The planner predicts that the agent lands on its command $z+se$ and minimises $(D-s)^2$. It commands $s=D$, i.e.\ $z_g$ itself, and the agent lands at distance
\begin{equation}
|D-\alpha D|=(1-\alpha)D .
\end{equation}

(iii)~\emph{HWM with a miss penalty.} The penalty of commanding $z+se$ is its squared miss,
\begin{equation}
\kappa(z,z+se)=\lVert(z+\alpha s\,e)-(z+se)\rVert^2=(1-\alpha)^2s^2 ,
\end{equation}
so the planner minimises $(D-s)^2+\lambda(1-\alpha)^2s^2$, a convex quadratic in $s$. Setting its derivative to zero,
\begin{equation}
-2(D-s)+2\lambda(1-\alpha)^2s=0
\qquad\Longrightarrow\qquad
s=\frac{D}{1+\lambda(1-\alpha)^2}<D
\quad(\lambda>0,\ \alpha<1).
\end{equation}
The agent lands at distance
\begin{equation}
D-\alpha s=\Big(1-\frac{\alpha}{1+\lambda(1-\alpha)^2}\Big)D>(1-\alpha)D .
\end{equation}

(iv)~\emph{Re-trained high level.} A high level re-trained on the agent's transitions predicts
\begin{equation}
f'_H(z,u)=\varphi\big(z,f_H(z,u)\big)=z+\alpha\big(f_H(z,u)-z\big).
\end{equation}
Its feasible commands therefore form the ball of radius $\alpha R\ge D$ around $z$, and, like HWM, it assumes that the agent lands on its command. It commands $z_g$, and the agent lands at distance $(1-\alpha)D$. If instead $\alpha R<D\le R$, it commands $z+\alpha R\,e$, and the agent lands at distance $D-\alpha^2R>(1-\alpha)D$, i.e.\ strictly worse than with HWM.

\emph{Receding horizon.} Under replanning with one segment per step, the same analysis applies at every step from the new state. With $D_0=D$ and $D_n$ the distance after $n$ segments,
\begin{alignat}{2}
D_{n+1}&=(1-\alpha)\,D_n &\qquad&\text{(HWM)}, \notag\\
D_{n+1}&=\Big(1-\frac{\alpha}{1+\lambda(1-\alpha)^2}\Big)D_n &&\text{(miss penalty)}, \notag\\
D_1&=0 &&\text{(planning through $\Phi$)}.
\end{alignat}
The corrected planner therefore reaches the goal in one segment, while the other two only shrink the distance by a constant factor per segment.
\end{proof}

\begin{remark}[Goal substitution]
\label{rem:handoff}
Part~(i) is a statement about the command that is executed. A planner that plans through $\Phi$ but replaces its command by $z_g$ whenever the plan arrives within one segment executes the HWM command of part~(ii) and lands at distance $(1-\alpha)D$: the substitution undoes the compensation exactly where the model says it matters. Our LeWM-family planner keeps HWM's substitution (it sends $z_g$ when the best plan's closest predicted landing is the first one), and the released H-JEPA and HWM planners hand the goal to the low level in the final replanning interval. Part~(i) therefore describes their subgoal segments, in which $\Phi$ does command farther points (Fig.~\ref{fig:mechanism}), and not the final approach, which contracts by $(1-\alpha)$ per segment as in~(ii). Treating $z_g$ as one more candidate command, scored by $\Phi$ like any other, restores~(i) in the final approach; on PointMaze this changes the executed command in 8--32\% of the segments and raises success by 2.3 points ($p<0.001$; App.~\ref{app:idem}).
\end{remark}

\begin{remark}
The model is deliberately minimal, but its signatures are measurable in the real planners: on Push-T at $G{=}150$ (three high-level seeds and all evaluation seeds pooled), planning through $\Phi$ commands subgoals that are farther from the current latent (median squared latent step 143 vs.\ 97 for the HWM-style hierarchy) and makes 32\% more progress per segment (mean reduction of the squared latent distance to the goal, 20.2 vs.\ 15.3; Fig.~\ref{fig:mechanism}, Table~\ref{tab:mech}), while the miss penalty shortens subgoals and lowers success below the HWM baseline (Sec.~\ref{sec:experiments}).
\end{remark}

\subsection{Landing error, gap and dispersion}
\label{app:gapvar}

\begin{lemma}
\label{lem:gapvar}
Let $(z,u)$ follow any distribution, $c=f_H(z,u)$ and $z'\sim P_L(\cdot\mid z,c)$. Then
\begin{equation}
\ell=\mathbb E\lVert z'-c\rVert^2=\mathbb E\lVert\Delta(z,u)\rVert^2+\mathbb E\operatorname{tr}\operatorname{Cov}(z'\mid z,c),
\end{equation}
and for every measurable $g$,
\begin{equation}
\mathbb E\lVert\Delta(z,u)\rVert^2\;\ge\;\ell-\mathbb E\lVert z'-g(z,c)\rVert^2 .
\end{equation}
\end{lemma}
\begin{proof}
Conditionally on $(z,c)$, the mean of $z'$ is $\varphi(z,c)$, and $\varphi(z,c)-c=\Delta(z,u)$. The bias--variance decomposition therefore gives
\begin{equation}
\mathbb E\big[\lVert z'-c\rVert^2\,\big|\,z,c\big]=\lVert\Delta(z,u)\rVert^2+\operatorname{tr}\operatorname{Cov}(z'\mid z,c),
\end{equation}
and taking expectations proves the identity. The conditional mean minimises the squared error, so for every $g$
\begin{equation}
\mathbb E\lVert z'-g(z,c)\rVert^2\;\ge\;\mathbb E\operatorname{tr}\operatorname{Cov}(z'\mid z,c)\;=\;\ell-\mathbb E\lVert\Delta(z,u)\rVert^2 ,
\end{equation}
which rearranges to the inequality.
\end{proof}
The landing error is thus a total error. It can be large with $\Delta\equiv0$, and a ratio of landing errors under two input distributions (the agent's segments and the demonstrator's transitions in Table~\ref{tab:gap}) is a ratio of total errors, not of mean gaps. The lemma turns any landing model into a certificate for the systematic part: with $g=\Phi$ evaluated on held-out practice episodes, $\ell-\mathbb E\lVert\zreal-\Phi\rVert^2$ is a lower bound on $\mathbb E\lVert\Delta\rVert^2$ on the practice distribution, conservative because $\Phi$'s own estimation error is charged to the dispersion. Table~\ref{tab:v2-gap} reports it.

\subsection{Hindsight pseudo-labels}
\label{app:hindsight}

Fix the controller. Let $p(z,c)$ be the density of executed state-command pairs and
\begin{equation}
q(z,x)=\int p(z,c)\,P_L(x\mid z,c)\,\mathrm dc
\end{equation}
the density of state-landing pairs. Training $\Phi$ with hindsight pseudo-labels of weight $w\ge0$ minimises
\begin{equation}
R_w(\Phi)=\mathbb E_{p}\lVert z'-\Phi(z,c)\rVert^2+w\,\mathbb E_{q}\lVert x-\Phi(z,x)\rVert^2 .
\end{equation}

\begin{lemma}
\label{lem:hindsight}
Wherever $p+wq>0$, the minimiser of $R_w$ is
\begin{equation}
\Phi_w(z,x)=(1-\lambda)\,\varphi(z,x)+\lambda\,x,
\qquad
\lambda(z,x)=\frac{w\,q(z,x)}{p(z,x)+w\,q(z,x)}\in[0,1].
\end{equation}
Hence the pseudo-labels bias $\Phi$ by the fraction $\lambda$ of the \emph{self-landing gap} $x-\varphi(z,x)$, the miss of the controller when it is commanded to a point it has landed on:
\begin{equation}
\Phi_w(z,x)-\varphi(z,x)=\lambda\,\big(x-\varphi(z,x)\big).
\end{equation}
\end{lemma}
\begin{proof}
At the input $(z,x)$ the risk is a weighted sum of two quadratics in $\Phi(z,x)$,
\begin{equation}
p(z,x)\,\mathbb E\big[\lVert z'-\Phi(z,x)\rVert^2\,\big|\,z,c=x\big]+w\,q(z,x)\,\lVert x-\Phi(z,x)\rVert^2 ,
\end{equation}
whose minimiser is the weighted mean of $\varphi(z,x)$ and $x$:
\begin{equation}
\Phi_w(z,x)=\frac{p(z,x)\,\varphi(z,x)+w\,q(z,x)\,x}{p(z,x)+w\,q(z,x)}=(1-\lambda)\,\varphi(z,x)+\lambda\,x .
\end{equation}
Subtracting $\varphi(z,x)$ from both sides gives the bias $\lambda\,\big(x-\varphi(z,x)\big)$.
\end{proof}
The bias vanishes if $w=0$, at commands that are not landings ($q=0$), and for a controller that is idempotent on its landings, $\varphi(z,\varphi(z,c))=\varphi(z,c)$. It is never larger than the HWM error at that command, since $\Phi_w$ lies between the true landing mean and the command.

The undershoot model of Proposition~\ref{prop:undershoot} is \emph{not} idempotent. With $\varphi(z,x)=z+\alpha(x-z)$,
\begin{equation}
\Phi_w(z,x)=(1-\lambda)\big(z+\alpha(x-z)\big)+\lambda\,x=z+\alpha_w\,(x-z),
\qquad
\alpha_w=\alpha+\lambda(1-\alpha)\in[\alpha,1],
\end{equation}
so planning through $\Phi_w$ commands $s=D/\alpha_w$ and lands at distance
\begin{equation}
D-\alpha\,\frac{D}{\alpha_w}=\Big(1-\frac{\alpha}{\alpha_w}\Big)D ,
\end{equation}
between the $0$ of part~(i) and the $(1-\alpha)D$ of HWM. Pseudo-labels therefore trade a bias towards the HWM assumption for a regulariser that keeps $\Phi$ near the identity on nearby commands, where practice issues few.

The consistency statement of the remark after Proposition~\ref{prop:nonid} is for $w=0$; with $w>0$, Proposition~\ref{prop:bound} applies with $\varepsilon+\sup_{\mathcal Q}\lambda\lVert x-\varphi(z,x)\rVert$ in place of $\varepsilon$. We use $w=1$ (one pseudo-label per executed pair). On PointMaze, re-commanding a landing lands within the controller's own run-to-run spread, so the self-landing gap, and with it the bias, is at the noise floor; without pseudo-labels the planner's success is unchanged (App.~\ref{app:idem}).

\subsection{A controller that changes between rounds}
\label{app:drift}

Let rounds $r=1,\dots,n$ be collected with controllers $\pi_L^{(r)}$, with landing means $\varphi_r$, densities $p_r(z,c)$ of executed pairs and shares $\omega_r$ of the pooled data.

\begin{lemma}
\label{lem:drift}
The minimiser of the pooled risk $\sum_r\omega_r\,\mathbb E_{p_r}\lVert z'-\Phi(z,c)\rVert^2$ is
\begin{equation}
\bar\Phi(z,c)=\sum_r w_r(z,c)\,\varphi_r(z,c),
\qquad
w_r=\frac{\omega_r\,p_r}{\sum_s\omega_s\,p_s}.
\end{equation}
For the controller in use, with landing mean $\varphi_\star$,
\begin{equation}
\lVert\bar\Phi(z,c)-\varphi_\star(z,c)\rVert\;\le\;\max_{r:\,p_r(z,c)>0}\lVert\varphi_r(z,c)-\varphi_\star(z,c)\rVert\;=:\;d(z,c).
\end{equation}
\end{lemma}
\begin{proof}
Pointwise weighted least squares, as in Lemma~\ref{lem:hindsight}, gives $\bar\Phi$. Hence
\begin{equation}
\lVert\bar\Phi-\varphi_\star\rVert=\Big\lVert\sum_r w_r\,(\varphi_r-\varphi_\star)\Big\rVert\le\sum_r w_r\,\lVert\varphi_r-\varphi_\star\rVert\le d ,
\end{equation}
where the equality uses $\sum_r w_r=1$, the first inequality is the triangle inequality for the non-negative weights $w_r$, and the last holds because $w_r=0$ whenever $p_r(z,c)=0$.
\end{proof}
If only the high level changes between rounds (PointMaze, and every round that updates $\Phi$ alone), the controller and its kernel are the same, $d\equiv0$, and pooling is exact: the new planner only changes which commands are issued. When the low-level model is adapted, the kernel changes, the pooled fit targets a mixture of old and new controllers, and \lapa{} deploys $\Phi$ together with a low level that has not yet executed a segment; Proposition~\ref{prop:bound} then holds with $\varepsilon+\sup_{\mathcal Q}d$ in place of $\varepsilon$. We do not prove that the drift $d$ vanishes over rounds. We measure it instead (App.~\ref{app:idem}): the error of the round-0 landing model on segments executed with the adapted low level, against its error on segments of the low level it was fit on. Staging the updates (adapt the low level, re-collect, then fit $\Phi$), weighting recent rounds or conditioning $\Phi$ on the controller version would remove the drift at the price of an extra practice round or of data.

\subsection{What attribution does and does not certify}
\label{app:attrsem}

\paragraph{Dominant deviation.} Write the planned shortfall and the model's error on the executed plan as $a=\zterm-\zsub$ and $b=\zreal-\zterm$, so that $\zreal-\zsub=a+b$ and
\begin{equation}
m=\lVert a+b\rVert^2=p+e+2\langle a,b\rangle .
\end{equation}
Eq.~\eqref{eq:bound} gives
\begin{equation}
\sqrt m\;\le\;\sqrt p+\sqrt e\;\le\;2\max\big(\sqrt p,\sqrt e\big).
\end{equation}
Hence a competence failure ($p>e$) has $p\ge m/4$, and a dynamics failure has $e\ge m/4$: the label names the deviation that accounts for at least half of the miss distance. It does not say that the other deviation is small, nor does it remove the cross term.

\paragraph{The planner's own verdict.} Whether the planner expected to reach the subgoal is a different question, answered by $p\le\tau$. The two can disagree in two ways:
\begin{itemize}
\setlength\itemsep{1pt}
\item $p\le\tau$ and $e<p$: the segment misses although the plan was predicted to arrive and its prediction error is below the planned miss (the two deviations add up);
\item $p>\tau$ and $e\ge p$: the segment was predicted to miss, but its prediction was off by even more.
\end{itemize}
Table~\ref{tab:v2-attr} cross-tabulates the failed segments of round-0 practice. We route by dominance and not by the verdict because the verdict alone would add $\Phi$ on Cube after round~1 (15--20\% of failures have $p>\tau$, against 2--3.5\% with $p>e$), an update that we evaluated and that does not help there (Sec.~\ref{sec:exp-route}); requiring both would leave every round-0 decision at $\tau=75$ unchanged.

\paragraph{When a planned shortfall certifies an unreachable subgoal.} The quantity that decides which level \emph{can} remove a failure is not observed: whether the subgoal is within reach of any action segment. Let the segment dynamics be deterministic, $z'=\mathcal T(z,a)$, let $\mathcal R(z)=\{\mathcal T(z,a)\}$ be the set of latents reachable in one segment, and consider a segment from $z$ commanded to $c=\zsub$, so that $\sqrt p=\lVert M(z,a^\star)-c\rVert$ for the executed plan $a^\star$.
\begin{proposition}
\label{prop:certificate}
Suppose the low-level search is exact up to $\delta$ in distance, and its model is accurate up to $\eta$ on every action segment from $z$:
\begin{equation}
\lVert M(z,a^\star)-c\rVert\le\inf_a\lVert M(z,a)-c\rVert+\delta,
\qquad
\sup_a\lVert M(z,a)-\mathcal T(z,a)\rVert\le\eta .
\end{equation}
Then
\begin{equation}
\operatorname{dist}\big(c,\mathcal R(z)\big)\;\ge\;\sqrt p-\eta-\delta .
\end{equation}
In particular, if $\sqrt p>\sqrt\tau+\eta+\delta$, no action segment brings the agent within the reach threshold of $c$: no change of the low level, to its model or to its search, can make the segment succeed, only a different command can. Conversely, if $\operatorname{dist}(c,\mathcal R(z))\le\sqrt\tau-2\eta-\delta$, the executed plan reaches $c$.
\end{proposition}
\begin{proof}
For every $a$, the model error bounds the difference between the predicted and the true distance to $c$:
\begin{equation}
\big|\lVert M(z,a)-c\rVert-\lVert\mathcal T(z,a)-c\rVert\big|\le\eta .
\end{equation}
Taking the infimum over $a$, and using $\operatorname{dist}(c,\mathcal R(z))=\inf_a\lVert\mathcal T(z,a)-c\rVert$,
\begin{equation}
\Big|\inf_a\lVert M(z,a)-c\rVert-\operatorname{dist}\big(c,\mathcal R(z)\big)\Big|\le\eta .
\end{equation}
With the search bound,
\begin{align}
\sqrt p
&\le\inf_a\lVert M(z,a)-c\rVert+\delta \notag\\
&\le\operatorname{dist}\big(c,\mathcal R(z)\big)+\eta+\delta ,
\end{align}
which is the first claim. For the converse, the executed segment lands at $\mathcal T(z,a^\star)$, and
\begin{align}
\lVert\mathcal T(z,a^\star)-c\rVert
&\le\lVert M(z,a^\star)-c\rVert+\eta\;=\;\sqrt p+\eta \notag\\
&\le\operatorname{dist}\big(c,\mathcal R(z)\big)+2\eta+\delta \notag\\
&\le\sqrt\tau ,
\end{align}
so the squared miss $m$ is at most $\tau$ and the segment counts as reached.
\end{proof}
With an accurate model and search, then, reachable subgoals are reached and every failure is a certified planned miss, which only the high level can remove. The observable model error $e=\lVert\mathcal T(z,a^\star)-M(z,a^\star)\rVert^2\le\eta^2$ is the error on the executed plan only and bounds $\eta$ from below; it does not identify the outcome of other action segments.

The rule $p>e$ uses $\sqrt e$ as the available proxy for $\eta$: when $e\ge p$ the model errs by at least the shortfall it predicts, the certificate is void, and the segment is routed to the low level. This is the precise sense in which attribution is a heuristic for an unobserved distinction, and why its routing is validated by intervention: every update is evaluated in every domain (Sec.~\ref{sec:exp-route}, Fig.~\ref{fig:routing}), and the update it selects is the one that helps.
\section{Checks of the Assumptions}
\label{app:idem}

The analysis of Sec.~\ref{sec:problem} rests on quantities that practice data can test. This appendix reports them for the LeWM family, from the logged segments of the main study and from dedicated runs.

\subsection{Systematic part of the landing error}
Table~\ref{tab:v2-gap} applies Lemma~\ref{lem:gapvar} to the held-out practice episodes of the round-0 landing models. At least a fifth (TwoRoom) and up to two thirds (Cube, PointMaze) of the landing error is a systematic gap that a landing model can learn, so the ratios of Table~\ref{tab:gap}, which compare total errors, are not explained by a noisy low level alone.
\begin{table}[h]
\centering
\caption{\textbf{How much of the landing error is systematic.} $\ell$: landing error of the HWM assumption on held-out round-0 practice episodes; the held-out error of $\Phi$ bounds the dispersion of the landing from above, so their difference is a lower bound on the mean squared gap $\mathbb E\lVert\Delta\rVert^2$. Means over three high-level seeds; the share is the range over seeds.}
\label{tab:v2-gap}
\small
\begin{tabular}{@{}lrrrr@{}}
\toprule
 & $\ell$ & held-out error of $\Phi$ & lower bound on $\mathbb E\lVert\Delta\rVert^2$ & share of $\ell$ (\%)\\
\midrule
Push-T & 70 & 47 & 23 & 27--36 \\
Cube & 256 & 99 & 157 & 57--69 \\
TwoRoom & 147 & 108 & 39 & 22--29 \\
Scene$^\dagger$ & 114 & 47 & 68 & 51--68 \\
PointMaze$^\dagger$ & 301 & 108 & 193 & 61--66 \\
\bottomrule
\end{tabular}
\end{table}

\subsection{The planner's verdict and the dominant deviation}
Table~\ref{tab:v2-attr} splits the failed segments of round-0 practice by the two criteria compared in App.~\ref{app:attrsem}: the planner's verdict ($p>\tau$) and the dominant deviation ($p>e$). Figs.~\ref{fig:attrscatter} and~\ref{fig:attrseg} (App.~\ref{app:examples}) show these segments.
\begin{table}[h]
\centering
\caption{\textbf{Failed segments of round-0 practice by the planner's verdict and the dominant deviation} (\% of failed segments, mean over three high-level seeds, $\tau=75$). \lapa{} routes by the dominant deviation ($p>e$); the last column is the share a rule based on the verdict alone would use.}
\label{tab:v2-attr}
\small
\begin{tabular}{@{}lrrrrrr@{}}
\toprule
 & \multicolumn{2}{c}{predicted to miss ($p>\tau$)} & \multicolumn{2}{c}{predicted to reach ($p\le\tau$)} & \multicolumn{2}{c}{share over seeds}\\
\cmidrule(lr){2-3}\cmidrule(lr){4-5}\cmidrule(l){6-7}
 & $p>e$ & $e\ge p$ & $p>e$ & $e\ge p$ & $p>e$ (\lapa{}) & $p>\tau$\\
\midrule
Push-T & 10.2 & 2.4 & 26.9 & 60.4 & 36.6--37.7 & 11.2--13.4 \\
Cube & 0.8 & 3.4 & 0.0 & 95.8 & 0.6--1.0 & 4.0--4.6 \\
TwoRoom & 10.0 & 10.6 & 1.0 & 78.3 & 10.2--11.6 & 20.0--21.9 \\
Scene$^\dagger$ & 1.5 & 0.5 & 0.5 & 97.6 & 1.8--2.1 & 1.8--2.0 \\
PointMaze$^\dagger$ & 75.3 & 16.2 & 1.0 & 7.5 & 74.7--77.8 & 91.1--92.4 \\
\bottomrule
\end{tabular}
\end{table}

\subsection{Drift of the landing kernel under low-level adaptation}
Table~\ref{tab:v2-drift} tests the concern of App.~\ref{app:drift} on held-out evaluation tasks with the HWM-style planner, so that the commands differ only through the visited states: $\Phi_{r0}$, fit on segments executed with the offline low level $M_0$, is evaluated on segments executed with $M_0$ and with the adapted $M_1$.
\begin{table}[h]
\centering
\caption{\textbf{The round-0 landing model on segments of the adapted low level.} Mean squared landing error; $\ell$ is the error of the HWM assumption. Last two columns: on a held-out half of the $M_1$ tasks, a landing model fit on the other half of the $M_1$ segments (one member, 3k steps, no pseudo-labels) against $\Phi_{r0}$.}
\label{tab:v2-drift}
\small
\begin{tabular}{@{}lrrrrrr@{}}
\toprule
 & \multicolumn{2}{c}{segments of $M_0$} & \multicolumn{2}{c}{segments of $M_1$} & \multicolumn{2}{c}{$M_1$, held-out half}\\
\cmidrule(lr){2-3}\cmidrule(lr){4-5}\cmidrule(l){6-7}
 & $\ell$ & $\Phi_{r0}$ & $\ell$ & $\Phi_{r0}$ & $\Phi$ fit on $M_1$ & $\Phi_{r0}$\\
\midrule
Push-T & 79 & 54 & 75 & 54 & 62 & 55 \\
TwoRoom & 119 & 93 & 102 & 91 & 101 & 90 \\
Cube & 252 & 96 & 232 & 146 & 161 & 146 \\
Scene$^\dagger$ & 106 & 54 & 102 & 60 & 64 & 60 \\
\bottomrule
\end{tabular}
\end{table}
On Push-T, TwoRoom and Scene, $\Phi_{r0}$ is about as accurate on segments of the adapted low level as on those it was fit on (54 and 54, 93 and 91, 54 and 60), and more accurate than a model fit on half of the new segments: there the drift $d$ of Lemma~\ref{lem:drift} is small against the gap. On Cube, its error rises from 96 to 146 while $\ell$ barely changes (252 and 232). Low-level adaptation, which cuts Cube's low-level model error tenfold (Table~\ref{tab:dagger}), changes the landing kernel there, which is the case Lemma~\ref{lem:drift} warns about.

\subsection{Re-commanding landings}
Hindsight pseudo-labels are unbiased if the controller lands where it is re-commanded (Lemma~\ref{lem:hindsight}). We test this directly on PointMaze, where the simulator state can be reset. At each segment of 30 practice episodes (high-level model 0, $G\in\{50,100\}$, round-0 planner or planner with $\Phi$) the agent executes its command $c$ and lands at $y$; from the same state it then executes the command $y$ and lands at $y'$, and executes $c$ once more and lands at $y''$, a second draw of the CEM planner's random stream; the episode continues from $y$.
\begin{table}[h]
\centering
\caption{\textbf{Re-commanding a landing on PointMaze} (subgoal segments; squared latent distance, $\tau=75$). The HWM assumption $\lVert y-c\rVert^2$ against the self-landing gap $\lVert y'-y\rVert^2$, which hindsight pseudo-labels assume to be zero, and the controller's run-to-run spread for one command, $\lVert y''-y\rVert^2$.}
\label{tab:v2-idem}
\footnotesize
\setlength{\tabcolsep}{4pt}
\begin{tabular}{@{}lrrrrrrrrrr@{}}
\toprule
 & & \multicolumn{3}{c}{subgoal $c$: $\lVert y-c\rVert^2$} & \multicolumn{3}{c}{re-commanded landing: $\lVert y'-y\rVert^2$} & \multicolumn{3}{c}{same command again: $\lVert y''-y\rVert^2$}\\
\cmidrule(lr){3-5}\cmidrule(lr){6-8}\cmidrule(l){9-11}
planner & segments & median & mean & $\le\tau$ (\%) & median & mean & $\le\tau$ (\%) & median & mean & $\le\tau$ (\%)\\
\midrule
round 0, $G{=}50$ & 65 & 236 & 223 & 12 & 1.73 & 40 & 92 & 1.95 & 50 & 83 \\
round 0, $G{=}100$ & 164 & 232 & 221 & 12 & 1.97 & 28 & 92 & 1.89 & 33 & 89 \\
with $\Phi$, $G{=}50$ & 66 & 169 & 176 & 17 & 1.32 & 32 & 92 & 1.13 & 31 & 91 \\
with $\Phi$, $G{=}100$ & 169 & 216 & 209 & 15 & 1.63 & 29 & 92 & 1.35 & 40 & 87 \\
\bottomrule
\end{tabular}
\end{table}
Re-commanding a landing lands within the controller's own run-to-run spread of that landing (Table~\ref{tab:v2-idem}; medians 1.3--2.0 against 1.1--2.0, 92\% within $\tau$ against 83--91\%), whereas the subgoal misses the landing by a median of 169--236 (12--17\% within $\tau$). On PointMaze the controller is thus idempotent on its landings up to its own noise, the condition under which the pseudo-labels are unbiased. The undershoot model of Proposition~\ref{prop:undershoot} violates this condition by construction, because it undershoots every command, including reachable ones; the measured controller undershoots the subgoals it cannot reach and reaches the points it has reached before.

\subsection{Goal hand-off and pseudo-labels in the planner}
Table~\ref{tab:v2-handoff} evaluates two variants of the round-0 planner with $\Phi$ on the 1{,}000 held-out PointMaze tasks, each against the direct hand-off of the body (when the best plan arrives within one segment, the low level receives $z_g$ itself), run on the same server with the same CEM random streams (verified hand-off: high-level models 0--2; no pseudo-labels: model 0). \emph{$\Phi$-verified hand-off}: when the best plan's first landing is its closest ($k^\star=0$), $z_g$ is sent only if $\Phi$ predicts that it lands at least as close to the goal as the optimised subgoal (Remark~\ref{rem:handoff}). \emph{No pseudo-labels}: $\Phi$ refit on the same round-0 practice without hindsight pseudo-labels ($w=0$; held-out error on executed pairs 101 instead of 113).
\begin{table}[h]
\centering
\caption{\textbf{Planner variants on PointMaze} (success in \%, 250 tasks per goal offset and high-level model; $\Delta$: paired difference to the direct hand-off on the same models, tasks, server and CEM random streams, in points, bootstrap 95\% CI over tasks and sign test on discordant tasks). Direct hand-off: success over models 0--2. Changed: share of all segments in which the verified hand-off sent the optimised subgoal instead of $z_g$.}
\label{tab:v2-handoff}
\scriptsize
\setlength{\tabcolsep}{2.5pt}
\begin{tabular}{@{}lrrrrrrrr@{}}
\toprule
 & direct & \multicolumn{4}{c}{$\Phi$-verified hand-off (models 0--2)} & \multicolumn{3}{c}{no pseudo-labels (model 0)}\\
\cmidrule(lr){3-6}\cmidrule(l){7-9}
 & success & success & changed & $\Delta$ [95\% CI] & $p$ & success & $\Delta$ [95\% CI] & $p$\\
\midrule
$G{=}25$ & 46.8 & 49.7 & 31.5 & +2.9 [+1.3, +4.7] & $<$0.001 & 47.6 & +4.0 [-2.4, +10.4] & 0.275 \\
$G{=}50$ & 38.7 & 41.5 & 12.9 & +2.8 [+0.5, +5.1] & 0.022 & 33.6 & -7.2 [-14.0, -0.4] & 0.044 \\
$G{=}100$ & 34.9 & 34.7 & 7.8 & -0.3 [-3.2, +2.7] & 0.929 & 38.0 & +4.8 [-1.2, +11.2] & 0.169 \\
$G{=}150$ & 42.4 & 46.1 & 8.9 & +3.7 [+0.8, +6.7] & 0.018 & 41.6 & +0.0 [-6.0, +6.0] & 1.000 \\
pooled & 40.7 & 43.0 & -- & +2.3 [+1.1, +3.6] & $<$0.001 & 40.2 & +0.4 [-2.7, +3.5] & 0.854 \\
\bottomrule
\end{tabular}
\end{table}
The verified hand-off changes the executed command in 48--68\% of the $k^\star=0$ segments (8--32\% of all segments) and raises success by $+2.3$ points pooled ([1.1, 3.6], $p<0.001$), with gains at $G=25$, 50 and 150 ($+2.9$, $+2.8$ and $+3.7$; $p\le0.022$). Restoring Proposition~\ref{prop:undershoot}(i) in the final approach thus pays off as the proposition predicts. The results in the body use the direct hand-off, which was fixed before the held-out domains were added, so they do not include this gain; changing the rule afterwards would void the held-out protocol. Proposition~\ref{prop:undershoot}(i) is stated for their subgoal segments (Remark~\ref{rem:handoff}). Dropping the pseudo-labels changes pooled success by $+0.4$ points (n.s.); the only significant difference per goal offset favours them ($-7.2$ at $G{=}50$, $p=0.044$). The body uses $w=1$, the setting fixed before this test.
\section{Implementation Details}
\label{app:impl}

\subsection{World models and low-level planner}
All domains use LeWM~\citep{maes2026lewm}: a ViT-tiny/14 encoder at $224\times224$ pixels whose CLS token is projected to a 192-dimensional latent, an autoregressive transformer predictor (6 layers, 16 heads, MLP width 2048) over a three-frame history, and an action encoder that embeds one \emph{action token} of five primitive actions. For Push-T, Cube and TwoRoom we use the released checkpoints and datasets; for Scene and PointMaze we train LeWM ourselves with the official recipe (App.~\ref{app:domains}). The world model stays frozen except in low-level adaptation.

The low level is LeWM's CEM planner under its public evaluation protocol: a plan is five action tokens (25 primitive steps), CEM uses 300 samples, 30 iterations and 30 elites with an initial standard deviation of 1 in the standardised action space, the cost is the squared distance between the predicted terminal latent and the target, and the elite mean of the last iteration is executed open loop for the whole segment. Primitive actions are de-standardised with the population mean and standard deviation of the offline actions. The \emph{weak} controller of the controller-strength study uses 50 samples, 10 iterations and 5 elites.

\begin{table}[h]
\centering
\caption{Hyperparameters (identical in all domains unless stated).}
\label{tab:hparams}
\footnotesize
\setlength{\tabcolsep}{4pt}
\begin{tabular}{@{}ll>{\raggedright\arraybackslash}p{0.54\linewidth}@{}}
\toprule
Component & Setting & Value\\
\midrule
World model (LeWM) & encoder / latent & ViT-tiny/14 at $224^2$ / 192-d CLS projection\\
 & predictor & 6 layers, 16 heads, MLP 2048, history 3 frames\\
 & action token & 5 primitive actions (frameskip 5)\\
Low-level planner & CEM & 300 samples, 30 iterations, 30 elites, init.\ std 1\\
 & horizon / execution & 5 tokens = 25 steps, executed open loop\\
 & weak controller (App.~\ref{app:ablations}) & 50 samples, 10 iterations, 5 elites\\
High level $f_H$ & macro encoder & MLP $25|a|\to512\to512\to8$, non-affine BatchNorm\\
 & predictor & residual MLP, 4 blocks of width 1024, FiLM by $u$\\
 & training & AdamW $3\cdot10^{-4}$, wd $10^{-4}$, batch 2048, 3-segment free rollouts\\
 & steps & Push-T 8k (of 30k schedule), others 10k\\
High-level planner & CEM & 1000 samples, 20 iterations, 50 elites, $K=6$, $u\in[-3,3]^8$\\
Landing model $\Phi$ & network & 3-layer MLP, width 1024, LayerNorm, GELU, zero-init residual\\
 & ensemble / data & 5 bootstrap members, hindsight pseudo-labels ($w=1$)\\
 & training & AdamW $5\cdot10^{-4}$, wd $10^{-4}$, batch 512 per member, 6k steps\\
Low-level adaptation & trained parts & predictor, action encoder, prediction projector\\
 & training & AdamW $3\cdot10^{-5}$, batch 256 (half agent, half demonstrator), 3k steps\\
Miss penalty $\kappa$ & network / training & as $\Phi$ (5 members), 4k steps, learning rate $10^{-3}$, $\lambda=0.3$\\
Relabelled $f_H$ & training & predictor only, AdamW $10^{-4}$, 1:1 agent/demonstrator, best held-out landing\\
Attribution & reach threshold / routing & $\tau=75$, $\rho_H=5\%$, $\rho_L=50\%$\\
Practice & per round & 600 episodes ($G\in\{50,100,150\}$); TwoRoom 400 ($G\in\{50,100\}$)\\
Evaluation & tasks & 250 per goal offset (5 seeds $\times$ 50), budget $2G$, 3 high-level seeds\\
\bottomrule
\end{tabular}
\end{table}

\subsection{High level}
The HWM-style high level shares the low level's latent space. A macro encoder (MLP $25\cdot|a|\to512\to512\to8$ with GELU, followed by a non-affine batch normalisation) maps the five action tokens of a segment to a macro-action $u\in\mathbb R^8$; normalising $u$ lets the planner search $u\sim\mathcal N(0,I)$. The predictor $f_H(z,u)=z+W\,\mathrm{LN}(h_4)$ is a residual MLP with four blocks of width 1024 in which $u$ modulates every block (FiLM-style scale and shift), and whose output layer is zero-initialised. Both are trained jointly on free three-segment rollouts of the training split with the mean squared latent error (AdamW, learning rate $3\cdot10^{-4}$, weight decay $10^{-4}$, batch 2048, 1k warm-up steps and cosine decay, Gaussian input noise of standard deviation 0.05 on the start latent); Push-T trains for 8k of a 30k-step schedule, all other domains for 10k steps. The checkpoint with the lowest held-out loss is kept. The high-level planner runs CEM over $K=6$ macro-actions (1000 samples, 20 iterations, 50 elites, $u$ clipped to $[-3,3]$) with cost $\min_k\lVert z_k-z_g\rVert^2$; when the best plan's closest predicted landing is the first one ($k^\star=0$), it sends the goal itself to the low level, with or without $\Phi$ (Remark~\ref{rem:handoff}).

\subsection{Landing model, low-level adaptation and baselines}
\paragraph{$\Phi$.} Three-layer MLP (width 1024, LayerNorm, GELU) on $[z_t,\zsub,\zsub-z_t]$ with a zero-initialised residual output (Eq.~\ref{eq:phi}); five members trained on bootstrap resamples of the practice segments for 6k steps (AdamW, learning rate $5\cdot10^{-4}$, weight decay $10^{-4}$, batch 512 per member, gradient clipping at 1), with one hindsight pseudo-label $(z_t,\zreal)\mapsto\zreal$ per executed pair and loss weight $w=1$ (App.~\ref{app:hindsight}). One-tenth of the practice episodes is held out to report the landing error on executed pairs.
\paragraph{Low-level adaptation.} The predictor, action encoder and prediction projector of $M$ are fine-tuned for 3k steps (AdamW, learning rate $3\cdot10^{-5}$, batch 256 with half agent segments and half demonstrator windows) on the squared error of the five-token open-loop rollout from the segment's first latent to its last, in evaluation mode (batch-norm statistics fixed), so the loss is exactly the planner-time model error. The \emph{demonstrator-data control} uses only demonstrator windows.
\paragraph{Demonstrator-data $\Phi$.} The same regression on 100k pairs $(z_t,\,f_H(z_t,\mathrm{enc}(a_{t:t+5})))\mapsto z_{t+5}$ from the training split: the high level's prediction for the demonstrator's own macro-action, and where the demonstrator actually went.
\paragraph{Miss penalty $\kappa$.} An ensemble (5 members, 4k steps, hindsight pairs) regresses the miss $m$ on $(z_t,\zsub)$; the planner adds $\lambda\sum_{j\le k}\kappa(z_j,\hat z_{j+1})$ to the cost of reaching step $k$, with $\lambda=0.3$ chosen on Push-T training tasks for seed 0 and reused unchanged.
\paragraph{Relabelled high level.} $f_H$'s predictor is fine-tuned on the practice segments relabelled as $(z_t,\mathrm{enc}(a^\star))\mapsto\zreal$, i.e.\ the macro-action the agent actually executed and the latent it actually reached, mixed 1:1 with demonstrator windows (3k steps, learning rate $10^{-4}$); the macro encoder is frozen so that the search space stays $\mathcal N(0,I)$, and the checkpoint with the lowest held-out landing error is kept. The planner commands and predicts with the relabelled model.

\subsection{Practice, attribution and routing}
Practice tasks are drawn from the training split only (start state of a training episode, goal $G$ steps later), with $G\in\{50,100,150\}$ (TwoRoom: $\{50,100\}$), four seeds and 50 episodes per $G$, i.e.\ 600 episodes per round (400 on TwoRoom). A segment counts as reached if $m\le\tau=75$; failed segments are split by $p>e$ (Eq.~\ref{eq:bound}; App.~\ref{app:attrsem}). Only fully executed segments that pursued a subgoal (not the final goal) enter attribution. The thresholds are $\rho_H=5\%$ and $\rho_L=50\%$; App.~\ref{app:attr} shows that the decisions are identical for $\tau\in\{50,75,100\}$.
\section{Statistical Analysis}
\label{app:stats}

\paragraph{Unit of analysis.} The unit is the \emph{task} $(G,\text{evaluation seed},\text{start row})$: 250 tasks per goal offset, identical for every method. Each method that depends on the high level is run with each of the three high-level models; a method's outcome on a task is its success averaged over the high-level seeds it was run with (flat CEM has no high level). For a comparison between methods $a$ and $b$, the per-task difference is averaged over the high-level seeds both have. Counting each task once keeps the test valid when the same tasks recur across high-level seeds and when a seed-independent baseline is compared with seed-dependent methods; pooling the three seeds' episodes as if they were independent (e.g.\ in a pooled McNemar test) double-counts tasks and overstates significance.

\paragraph{Tests.} We report the mean paired difference in success (percentage points), a bootstrap 95\% confidence interval over tasks (20k resamples), and a two-sided sign-flip permutation test over tasks (200k random sign patterns). Comparisons pooled over goal offsets use the union of the tasks. The random stream of each test is seeded by the comparison's name, so adding or removing other comparisons leaves every reported $p$ and interval unchanged. Within a domain we Holm-correct over all comparisons and goal offsets; Table~\ref{tab:perseed} gives the corrected $p$-values of the main comparisons. Table markers use uncorrected $p<0.05$.

\paragraph{Seed variability.} We additionally report, per cell, the standard deviation of the success rate across high-level seeds (App.~\ref{app:full}) and per-seed differences for the main comparisons. The standard deviation across high-level seeds is at most 6.0 points on Push-T, 3.8 on Cube and 4.8 on TwoRoom for any cell.
\section{Full Results}
\label{app:results}

\subsection{Success per goal offset}
\label{app:full}
Tables~\ref{tab:full-pusht}--\ref{tab:full-scene} and~\ref{tab:full-pointmaze} report every method at every goal offset, as the mean over three high-level seeds of the success on the same 250 held-out tasks, with the largest standard deviation across seeds in the row. Markers: $^{+}$/$^{-}$ better/worse than the method the row modifies (for an indented row, the unindented row above it; for round $k\ge2$ of \lapa{}, round $k-1$; for the $2\times$ control, round 1), $^{*}$ better than the same model trained on control data (demonstrator data; for round 2, the $2\times$ control); task-level paired permutation tests, $p<0.05$, uncorrected.

\begin{table}[h]
\centering
\caption{Push-T (all tasks).}
\label{tab:full-pusht}
\small
\begin{tabular}{@{}lccccc@{}}
\toprule
Goal offset $G$ & 25 & 50 & 100 & 150 & max s.d.\\
\midrule
Flat CEM (LeWM) & 84.4 & 43.2 & 15.2 & 9.6 & --\\
HWM-style hierarchy & 79.1 & 69.2 & 37.2 & 24.1 & 2.6\\
\quad + $\Phi$, demonstrator data & 80.8 & 68.5 & 32.4$^{-}$ & 21.2 & 2.4\\
\quad + $\Phi$, agent data & 78.1 & 70.0 & 45.5$^{+*}$ & 36.7$^{+*}$ & 2.7\\
\quad + miss penalty $\kappa$ & 82.9$^{+}$ & 68.0 & 25.9$^{-}$ & 15.1$^{-}$ & 1.1\\
\quad + relabelled $f_H$ & 79.5 & 70.4 & 36.4 & 22.9 & 4.8\\
\quad + low-level adapt., demonstrator data & 87.1$^{+}$ & 74.8$^{+}$ & 41.7$^{+}$ & 26.8 & 4.2\\
\quad + low-level adapt., agent data & 86.0$^{+}$ & 76.9$^{+}$ & 42.1$^{+}$ & 28.1$^{+}$ & 5.4\\
\quad + both levels, agent data & 84.4$^{+}$ & 74.0$^{+}$ & 52.9$^{+}$ & 42.8$^{+}$ & 2.6\\
\quad \lapa{}, round 1 & 84.4$^{+}$ & 74.0$^{+}$ & 52.9$^{+}$ & 42.8$^{+}$ & 2.6\\
\quad levels refit on $2\times$ round-0 data & 83.2 & 72.7 & 53.5 & 46.1 & 4.0\\
\quad \lapa{}, round 2 & 84.4 & 76.7$^{*}$ & 54.0 & 50.0$^{+}$ & 3.7\\
\quad \lapa{}, round 3 & 83.5 & 77.2 & 54.1 & 52.9 & 6.0\\
\quad \lapa{}, round 4 & 83.2 & 74.9 & 58.4$^{+}$ & 53.5 & 4.2\\
\bottomrule
\end{tabular}
\end{table}

\begin{table}[h]
\centering
\caption{OGBench Cube (non-trivial tasks). Rounds 1--2 update the low level only. Once low-level adaptation has removed enough dynamics failures, competence failures exceed $\rho_H$ for some high-level seeds, and \lapa{} also refits $\Phi$ for them: for two of the three seeds in round 3 and for the third in round 4 (Table~\ref{tab:attr}).}
\label{tab:full-cube}
\small
\begin{tabular}{@{}lccccc@{}}
\toprule
Goal offset $G$ & 25 & 50 & 100 & 150 & max s.d.\\
\midrule
Flat CEM (LeWM) & 45.2 & 39.6 & 36.4 & 15.6 & --\\
\quad + low-level adapt., agent data & 54.8$^{+*}$ & 42.0 & 38.3 & 15.3 & 1.7\\
HWM-style hierarchy & 46.8 & 42.4 & 31.3 & 18.9 & 1.6\\
\quad + $\Phi$, demonstrator data & 46.4 & 42.8 & 31.5 & 20.8 & 1.8\\
\quad + $\Phi$, agent data & 45.5 & 40.5 & 30.0 & 19.5 & 1.5\\
\quad + miss penalty $\kappa$ & 46.9 & 39.7$^{-}$ & 33.1 & 17.7 & 0.8\\
\quad + relabelled $f_H$ & 46.8 & 39.7$^{-}$ & 32.5 & 19.7 & 1.8\\
\quad + low-level adapt., agent data & 51.5 & 43.5 & 35.7$^{+}$ & 23.6$^{+}$ & 3.0\\
\quad + both levels, agent data & 50.7 & 41.3 & 33.6 & 22.3 & 3.6\\
\quad \lapa{}, round 1 & 51.5 & 43.5 & 35.7$^{+}$ & 23.6$^{+}$ & 3.0\\
\quad levels refit on $2\times$ round-0 data & 53.5 & 44.5 & 35.7 & 23.9 & 1.4\\
\quad \lapa{}, round 2 & 57.2$^{+*}$ & 44.5 & 37.9 & 25.5 & 3.8\\
\quad \lapa{}, round 3 & 51.9$^{-}$ & 44.4 & 37.1 & 23.7 & 3.1\\
\quad \lapa{}, round 4 & 53.3 & 43.6 & 37.3 & 24.3 & 3.4\\
\bottomrule
\end{tabular}
\end{table}

\begin{table}[h]
\centering
\caption{TwoRoom (non-trivial tasks; episodes last at most 101 steps, so $G\le100$).}
\label{tab:full-tworoom}
\small
\begin{tabular}{@{}lcccc@{}}
\toprule
Goal offset $G$ & 25 & 50 & 100 & max s.d.\\
\midrule
Flat CEM (LeWM) & 82.4 & 46.0 & 10.0 & --\\
HWM-style hierarchy & 78.7 & 79.6 & 73.2 & 4.3\\
\quad + $\Phi$, demonstrator data & 80.5 & 77.7 & 67.3$^{-}$ & 4.8\\
\quad + $\Phi$, agent data & 77.1 & 77.6 & 80.4$^{+*}$ & 2.4\\
\quad + miss penalty $\kappa$ & 78.9 & 60.3$^{-}$ & 23.7$^{-}$ & 2.7\\
\quad + relabelled $f_H$ & 80.4 & 79.9 & 80.4$^{+}$ & 1.4\\
\quad + low-level adapt., demonstrator data & 82.1$^{+}$ & 77.9 & 75.1 & 3.2\\
\quad + low-level adapt., agent data & 83.5$^{+}$ & 82.4$^{*}$ & 78.9$^{+*}$ & 4.2\\
\quad + both levels, agent data & 81.2 & 83.2$^{+}$ & 86.3$^{+}$ & 2.3\\
\quad \lapa{}, round 1 & 81.2 & 83.2$^{+}$ & 86.3$^{+}$ & 2.3\\
\quad levels refit on $2\times$ round-0 data & 81.5 & 84.8 & 84.4 & 1.6\\
\quad \lapa{}, round 2 & 82.8 & 86.1 & 89.2$^{*}$ & 2.2\\
\quad \lapa{}, round 3 & 82.9 & 88.5 & 92.8$^{+}$ & 3.5\\
\bottomrule
\end{tabular}
\end{table}

\begin{table}[h]
\centering
\caption{OGBench Scene (held out; non-trivial tasks).}
\label{tab:full-scene}
\small
\begin{tabular}{@{}lccccc@{}}
\toprule
Goal offset $G$ & 25 & 50 & 100 & 150 & max s.d.\\
\midrule
Flat CEM (LeWM) & 39.2 & 33.2 & 22.0 & 18.0 & --\\
\quad + low-level adapt., agent data & 44.0 & 36.3 & 24.3 & 19.7 & 2.2\\
HWM-style hierarchy & 32.4 & 28.0 & 28.4 & 27.7 & 1.8\\
\quad + $\Phi$, demonstrator data & 31.2 & 27.5 & 29.2 & 26.8 & 2.4\\
\quad + $\Phi$, agent data & 30.8 & 28.9 & 28.1 & 30.8$^{*}$ & 1.7\\
\quad + miss penalty $\kappa$ & 34.0 & 29.2 & 25.2 & 20.9$^{-}$ & 2.0\\
\quad + relabelled $f_H$ & 29.9 & 29.1 & 28.4 & 27.5 & 1.6\\
\quad + low-level adapt., demonstrator data & 28.3 & 27.9 & 29.6 & 25.6 & 2.8\\
\quad + low-level adapt., agent data & 42.8$^{+*}$ & 39.2$^{+*}$ & 36.8$^{+*}$ & 38.0$^{+*}$ & 2.6\\
\quad + both levels, agent data & 40.0$^{+}$ & 36.7$^{+}$ & 37.2$^{+}$ & 37.5$^{+}$ & 3.5\\
\quad \lapa{}, round 1 & 42.8$^{+}$ & 39.2$^{+}$ & 36.8$^{+}$ & 38.0$^{+}$ & 2.6\\
\quad levels refit on $2\times$ round-0 data & 46.1 & 37.1 & 40.3 & 38.7 & 4.6\\
\quad \lapa{}, round 2 & 48.0$^{+}$ & 42.4$^{*}$ & 37.9 & 35.1 & 2.1\\
\bottomrule
\end{tabular}
\end{table}

\begin{table}[h]
\centering
\caption{OGBench PointMaze, medium maze (held out; non-trivial tasks).}
\label{tab:full-pointmaze}
\small
\begin{tabular}{@{}lccccc@{}}
\toprule
Goal offset $G$ & 25 & 50 & 100 & 150 & max s.d.\\
\midrule
Flat CEM (LeWM) & 29.6 & 11.2 & 4.8 & 5.6 & --\\
\quad + low-level adapt., agent data & 26.3$^{-}$ & 9.7 & 3.3 & 5.7 & 0.5\\
HWM-style hierarchy & 31.3 & 15.5 & 7.5 & 9.2 & 0.8\\
\quad + $\Phi$, demonstrator data & 31.3 & 16.0 & 7.1 & 9.7 & 0.7\\
\quad + $\Phi$, agent data & 46.7$^{+*}$ & 39.3$^{+*}$ & 35.3$^{+*}$ & 46.5$^{+*}$ & 4.4\\
\quad + miss penalty $\kappa$ & 31.6 & 18.4$^{+}$ & 8.4 & 10.4 & 1.6\\
\quad + relabelled $f_H$ & 31.6 & 15.7 & 8.3 & 11.2$^{+}$ & 1.1\\
\quad + low-level adapt., demonstrator data & 30.5 & 14.5 & 7.2 & 11.2 & 0.8\\
\quad + low-level adapt., agent data & 26.1$^{-}$ & 13.7 & 6.0 & 9.2 & 0.8\\
\quad + both levels, agent data & 45.7$^{+}$ & 39.7$^{+}$ & 32.1$^{+}$ & 40.3$^{+}$ & 4.8\\
\quad \lapa{}, round 1 & 46.7$^{+}$ & 39.3$^{+}$ & 35.3$^{+}$ & 46.5$^{+}$ & 4.4\\
\quad levels refit on $2\times$ round-0 data & 55.2$^{+}$ & 49.3$^{+}$ & 46.5$^{+}$ & 56.1$^{+}$ & 2.5\\
\quad \lapa{}, round 2 & 57.5$^{+}$ & 53.5$^{+}$ & 55.5$^{+*}$ & 61.2$^{+*}$ & 2.8\\
\bottomrule
\end{tabular}
\end{table}

\subsection{Main comparisons per high-level seed}
\label{app:perseed}
Table~\ref{tab:perseed} gives, for the longest goal offset of every domain, the task-level paired difference with its bootstrap 95\% CI, the permutation $p$-value, the Holm-corrected $p$-value over all comparisons and goal offsets of the domain, and the difference for each high-level seed separately.

\begin{table}[h]
\centering
\caption{Main paired comparisons at the longest goal offset, pooled over high-level seeds and per seed (success points).}
\label{tab:perseed}
\scriptsize
\resizebox{\textwidth}{!}{\begin{tabular}{@{}llcccccc@{}}
\toprule
Domain ($G$) & comparison & diff.\ [95\% CI] & $p$ & $p_{\mathrm{Holm}}$ & seed 0 & seed 1 & seed 2\\
\midrule
Push-T (150) & $\Phi$ (agent) vs.\ HWM-style & $+12.5$ [+8.1, +16.9] & $<10^{-4}$ & $<0.001$ & +13.6 & +12.4 & +11.6\\
 & $\Phi$ (agent) vs.\ $\Phi$ (demonstrator) & $+15.5$ [+11.1, +19.9] & $<10^{-4}$ & $<0.001$ & +13.6 & +14.8 & +18.0\\
 & low level (agent) vs.\ HWM-style & $+4.0$ [+0.1, +7.9] & 0.045 & 1.000 & +8.0 & +4.4 & -0.4\\
 & both levels vs.\ HWM-style & $+18.7$ [+14.1, +23.3] & $<10^{-4}$ & $<0.001$ & +20.4 & +21.2 & +14.4\\
 & \lapa{} round 2 vs.\ HWM-style & $+25.9$ [+20.9, +30.8] & $<10^{-4}$ & $<0.001$ & +30.0 & +26.0 & +21.6\\
 & round 2 vs.\ $2\times$ round-0 data & $+3.9$ [-0.5, +8.3] & 0.093 & 1.000 & +9.6 & +3.6 & -1.6\\
 & miss penalty $\kappa$ vs.\ HWM-style & $-9.1$ [-12.5, -5.7] & $<10^{-4}$ & $<0.001$ & -7.2 & -9.2 & -10.8\\
 & relabelled $f_H$ vs.\ HWM-style & $-1.2$ [-4.7, +2.3] & 0.548 & 1.000 & +0.4 & -6.0 & +2.0\\
\midrule
Cube (150) & $\Phi$ (agent) vs.\ HWM-style & $+0.5$ [-1.9, +2.9] & 0.743 & 1.000 & +1.2 & +1.2 & -0.8\\
 & $\Phi$ (agent) vs.\ $\Phi$ (demonstrator) & $-1.3$ [-4.0, +1.2] & 0.365 & 1.000 & -1.2 & -2.4 & -0.4\\
 & low level (agent) vs.\ HWM-style & $+4.7$ [+1.2, +8.1] & 0.010 & 1.000 & +4.8 & +7.2 & +2.0\\
 & both levels vs.\ HWM-style & $+3.3$ [-0.1, +6.8] & 0.073 & 1.000 & +6.8 & +4.8 & -1.6\\
 & \lapa{} round 2 vs.\ HWM-style & $+6.5$ [+3.1, +10.0] & $<0.001$ & 0.034 & +5.6 & +10.0 & +4.0\\
 & round 2 vs.\ $2\times$ round-0 data & $+1.6$ [-1.5, +4.7] & 0.353 & 1.000 & +0.4 & +3.6 & +0.8\\
 & miss penalty $\kappa$ vs.\ HWM-style & $-1.2$ [-4.3, +1.9] & 0.496 & 1.000 & -2.0 & +0.4 & -2.0\\
 & relabelled $f_H$ vs.\ HWM-style & $+0.8$ [-1.5, +3.2] & 0.584 & 1.000 & +0.4 & +0.8 & +1.2\\
\midrule
TwoRoom (100) & $\Phi$ (agent) vs.\ HWM-style & $+7.2$ [+3.6, +10.8] & $<0.001$ & 0.008 & +4.8 & +6.8 & +10.0\\
 & $\Phi$ (agent) vs.\ $\Phi$ (demonstrator) & $+13.1$ [+9.5, +16.7] & $<10^{-4}$ & $<0.001$ & +9.2 & +14.4 & +15.6\\
 & low level (agent) vs.\ HWM-style & $+5.7$ [+2.7, +8.9] & $<0.001$ & 0.034 & +2.0 & +8.8 & +6.4\\
 & both levels vs.\ HWM-style & $+13.1$ [+9.3, +16.9] & $<10^{-4}$ & $<0.001$ & +10.4 & +9.2 & +19.6\\
 & \lapa{} round 2 vs.\ HWM-style & $+16.0$ [+12.4, +19.7] & $<10^{-4}$ & $<0.001$ & +12.0 & +17.2 & +18.8\\
 & round 2 vs.\ $2\times$ round-0 data & $+4.8$ [+2.0, +7.6] & 0.001 & 0.054 & +2.8 & +7.2 & +4.4\\
 & miss penalty $\kappa$ vs.\ HWM-style & $-49.5$ [-54.4, -44.5] & $<10^{-4}$ & $<0.001$ & -51.6 & -52.0 & -44.8\\
 & relabelled $f_H$ vs.\ HWM-style & $+7.2$ [+3.7, +10.7] & $<10^{-4}$ & 0.004 & +5.2 & +5.2 & +11.2\\
\midrule
Scene (150) & $\Phi$ (agent) vs.\ HWM-style & $+3.1$ [-0.4, +6.5] & 0.096 & 1.000 & +4.0 & +2.4 & +2.8\\
 & $\Phi$ (agent) vs.\ $\Phi$ (demonstrator) & $+4.0$ [+0.3, +7.7] & 0.043 & 1.000 & +3.6 & +6.8 & +1.6\\
 & low level (agent) vs.\ HWM-style & $+10.3$ [+6.3, +14.3] & $<10^{-4}$ & $<0.001$ & +10.4 & +10.8 & +9.6\\
 & both levels vs.\ HWM-style & $+9.7$ [+5.5, +14.1] & $<10^{-4}$ & 0.002 & +11.6 & +8.0 & +9.6\\
 & \lapa{} round 2 vs.\ HWM-style & $+7.3$ [+3.3, +11.2] & $<0.001$ & 0.022 & +10.0 & +6.0 & +6.0\\
 & round 2 vs.\ $2\times$ round-0 data & $-3.6$ [-7.1, -0.1] & 0.053 & 1.000 & -0.8 & -4.4 & -5.6\\
 & miss penalty $\kappa$ vs.\ HWM-style & $-6.8$ [-10.4, -3.2] & $<0.001$ & 0.023 & -4.8 & -8.4 & -7.2\\
 & relabelled $f_H$ vs.\ HWM-style & $-0.3$ [-3.6, +3.1] & 0.938 & 1.000 & +1.6 & -2.8 & +0.4\\
\midrule
PointMaze (150) & $\Phi$ (agent) vs.\ HWM-style & $+37.3$ [+32.7, +42.0] & $<10^{-4}$ & $<0.001$ & +38.0 & +36.4 & +37.6\\
 & $\Phi$ (agent) vs.\ $\Phi$ (demonstrator) & $+36.8$ [+32.1, +41.6] & $<10^{-4}$ & $<0.001$ & +38.0 & +34.8 & +37.6\\
 & low level (agent) vs.\ HWM-style & $+0.0$ [-2.3, +2.4] & 1.000 & 1.000 & -1.2 & +0.4 & +0.8\\
 & both levels vs.\ HWM-style & $+31.1$ [+26.7, +35.6] & $<10^{-4}$ & $<0.001$ & +30.8 & +32.8 & +29.6\\
 & \lapa{} round 2 vs.\ HWM-style & $+52.0$ [+47.1, +56.9] & $<10^{-4}$ & $<0.001$ & +48.4 & +53.6 & +54.0\\
 & round 2 vs.\ $2\times$ round-0 data & $+5.1$ [+1.6, +8.5] & 0.006 & 0.205 & +0.8 & +6.8 & +7.6\\
 & miss penalty $\kappa$ vs.\ HWM-style & $+1.2$ [-0.4, +2.9] & 0.225 & 1.000 & +2.4 & +1.6 & -0.4\\
 & relabelled $f_H$ vs.\ HWM-style & $+2.0$ [+0.3, +3.9] & 0.039 & 1.000 & +2.0 & +1.2 & +2.8\\
\bottomrule
\end{tabular}
}
\end{table}

\subsection{Ablations, data efficiency and the controller study}
\label{app:ablations}
\label{sec:exp-controller}
\paragraph{What does $\Phi$ model?} $\Phi$ is learned from the agent's executions, so it models the closed loop of the world and the agent's controller. To probe how specific it is to the controller, we repeated round~0 on Push-T with a weak low-level CEM (50 samples, 10 iterations, 5 elites; 18$\times$ fewer model rollouts). The weak controller misses more of its subgoals through its own planning: competence failures are 66--69\% of its failed segments, against 37--38\% for the full controller, and attribution routes its practice to the high level only. Planning through $\Phi$ helps it as much as the full controller ($+7.9$ and $+12.9$ points at $G{=}100$ and 150, against $+8.3$ and $+12.5$; Table~\ref{tab:ablation}, bottom). $\Phi$ also transfers across controllers: $\Phi$ learned with the full controller improves the weak one by a similar amount ($+5.6$ and $+15.3$), and $\Phi$ learned with the weak controller improves the full one as much as its own $\Phi$ ($+9.3$ and $+12.9$; difference $-1.1$ and $-0.4$, n.s.). The correction is thus mostly about the agent \emph{class}, an MPC planner on an imperfect model, rather than one sampling budget; what matters is that it is learned from the agent's executions and not from the demonstrator's. In practice, a cheap controller can collect the practice.

\begin{table}[h]
\centering
\caption{Push-T. Top: $\Phi$ design choices and practice budget (each row trained on the round-0 practice of the same three high-level seeds). Bottom: the same hierarchy with a weak (50 samples, 10 iterations, 5 elites) or the full low-level CEM, and $\Phi$ learned with either controller. Markers compare with the first row of each block.}
\label{tab:ablation}
\small
\begin{tabular}{@{}lccc@{}}
\toprule
Push-T, goal offset $G$ & 50 & 100 & 150\\
\midrule
HWM-style hierarchy & 69.2 & 37.2 & 24.1\\
\quad + $\Phi$ (5 members, hindsight pairs, residual; 600 episodes) & 70.0 & 45.5$^{+}$ & 36.7$^{+}$\\
\quad + $\Phi$, one member & -- & 41.9 & 32.8\\
\quad + $\Phi$, no hindsight pairs & -- & 40.9$^{-}$ & 35.2\\
\quad + $\Phi$, direct (non-residual) prediction & -- & 30.8$^{-}$ & 23.1$^{-}$\\
\quad + $\Phi$, 300 practice episodes & -- & 46.1 & 34.8\\
\quad + $\Phi$, 150 practice episodes & -- & 42.7 & 32.1\\
\midrule
Weak controller (CEM 50/10/5): hierarchy & 59.6 & 33.6 & 19.3\\
\quad + $\Phi$ learned with the weak controller & 58.5 & 41.5$^{+}$ & 32.3$^{+}$\\
\quad + $\Phi$ learned with the full controller & 58.7 & 39.2$^{+}$ & 34.7$^{+}$\\
Full controller (CEM 300/30/30): hierarchy & 69.2 & 37.2 & 24.1\\
\quad + $\Phi$ learned with the full controller & 70.0 & 45.5$^{+}$ & 36.7$^{+}$\\
\quad + $\Phi$ learned with the weak controller & 67.2 & 46.5$^{+}$ & 37.1$^{+}$\\
Flat CEM, weak controller & 37.6 & 11.6 & 8.4\\
Flat CEM, full controller & 43.2 & 15.2 & 9.6\\
\bottomrule
\end{tabular}
\end{table}

\subsection{Planner signatures in every domain}
\label{app:mech}
Table~\ref{tab:mech} extends Fig.~\ref{fig:mechanism} to every domain: for each planner at the longest goal offset, the median squared latent step $\lVert\zsub-z_t\rVert^2$ of the subgoals it commands, the mean reduction of the squared latent distance to the goal per executed segment, and the median miss $m$, pooled over high-level seeds and evaluation seeds. On Push-T the ordering is the one of Proposition~\ref{prop:undershoot}. On TwoRoom, $\Phi$ and the relabelled high level both command slightly farther subgoals than HWM and both help; the miss penalty halves the subgoal step and collapses. On Cube, where the HWM-style subgoals are far off for an agent whose low-level model is wrong (median miss 279), $\Phi$, $\kappa$ and relabelling all shorten the subgoals, and none of them changes success: the bottleneck is the low level, as attribution reports.

\begin{table}[h]
\centering
\caption{Planner signatures at the longest goal offset (squared latent distances; segments of all high-level and evaluation seeds pooled; planners with fewer than 500 logged segments omitted).}
\label{tab:mech}
\small
\begin{tabular}{@{}llrrrr@{}}
\toprule
Domain ($G$) & planner & subgoal step & progress & miss & success\\
\midrule
Push-T (150) & HWM-style hierarchy & 97 & 15.3 & 72 & 24.1\\
 & \quad + $\Phi$, agent data & 143 & 20.2 & 63 & 36.7\\
 & \quad + $\Phi$, demonstrator data & 93 & 14.2 & 71 & 21.2\\
 & \quad + miss penalty $\kappa$ & 74 & 11.4 & 63 & 15.1\\
 & \quad + relabelled $f_H$ & 93 & 14.2 & 72 & 22.9\\
 & \quad \lapa{}, round 2 & 152 & 26.9 & 53 & 50.0\\
\midrule
Cube (150) & HWM-style hierarchy & 297 & 6.7 & 279 & 18.9\\
 & \quad + $\Phi$, agent data & 192 & 7.9 & 171 & 19.5\\
 & \quad + miss penalty $\kappa$ & 204 & 7.5 & 188 & 17.7\\
 & \quad + relabelled $f_H$ & 201 & 8.5 & 174 & 19.7\\
 & \quad + low-level adaptation & 303 & 10.6 & 257 & 23.6\\
\midrule
TwoRoom (100) & HWM-style hierarchy & 305 & 12.1 & 77 & 73.2\\
 & \quad + $\Phi$, agent data & 329 & 12.3 & 89 & 80.4\\
 & \quad + $\Phi$, demonstrator data & 289 & 11.1 & 82 & 67.3\\
 & \quad + miss penalty $\kappa$ & 153 & 7.7 & 131 & 23.7\\
 & \quad + relabelled $f_H$ & 335 & 13.0 & 83 & 80.4\\
 & \quad + both levels & 330 & 13.8 & 68 & 86.3\\
\midrule
Scene (150) & HWM-style hierarchy & 136 & 7.6 & 106 & 27.7\\
 & \quad + $\Phi$, agent data & 140 & 7.9 & 91 & 30.8\\
 & \quad + $\Phi$, demonstrator data & 136 & 7.5 & 105 & 26.8\\
 & \quad + miss penalty $\kappa$ & 139 & 7.5 & 110 & 20.9\\
 & \quad + relabelled $f_H$ & 129 & 8.3 & 93 & 27.5\\
 & \quad + low-level adaptation & 137 & 10.0 & 98 & 38.0\\
 & \quad + both levels & 145 & 9.7 & 87 & 37.5\\
 & \quad \lapa{}, round 2 & 134 & 10.4 & 96 & 35.1\\
\midrule
PointMaze (150) & HWM-style hierarchy & 342 & 3.0 & 304 & 9.2\\
 & \quad + $\Phi$, agent data & 351 & 6.6 & 203 & 46.5\\
 & \quad + $\Phi$, demonstrator data & 341 & 3.1 & 303 & 9.7\\
 & \quad + miss penalty $\kappa$ & 237 & 4.3 & 156 & 10.4\\
 & \quad + relabelled $f_H$ & 343 & 2.9 & 299 & 11.2\\
 & \quad + low-level adaptation & 326 & 3.8 & 290 & 9.2\\
 & \quad + both levels & 341 & 6.2 & 176 & 40.3\\
 & \quad \lapa{}, round 2 & 357 & 9.6 & 182 & 61.2\\
\bottomrule
\end{tabular}
\end{table}

\subsection{Failure attribution per domain and round}
\label{app:attr}
Table~\ref{tab:attr} lists, for every domain, practice round and high-level seed, the share of competence failures among the failed subgoal segments of that round's practice ($\tau=75$), the mean share of dynamics failures, and the update \lapa{} selects with $\rho_H=5\%$ and $\rho_L=50\%$. Round $k$ is the practice collected with the planner after $k$ updates. At round 0 the decisions are identical for $\tau\in\{50,75,100\}$ in all development domains (competence shares over the three thresholds and seeds: Push-T 27--46\%, Cube 0.6--1.0\%, TwoRoom 10--13\%). On Cube the share grows over the first rounds as low-level adaptation removes dynamics failures, from 0.6--1.0\% in round 0 to 4.6--7.6\% in round 2; it crosses $\rho_H$ for two of the three seeds in round 2 and for the third in round 3, so \lapa{} also refits $\Phi$ for them. On Scene it stays below $\rho_H$ in rounds 0 and 1 (1.8--4.1\%), and both updates target the low level only. On PointMaze it is far above $\rho_H$ in both rounds (74.7--77.8\% and 50.8--51.7\%) while dynamics failures stay below $\rho_L$, and both updates target the high level only.

\begin{table}[h]
\centering
\caption{Competence failures as a share of failed subgoal segments, per practice round and high-level seed.}
\label{tab:attr}
\small
\begin{tabular}{@{}llccccc@{}}
\toprule
Domain & round & seed 0 & seed 1 & seed 2 & dynamics (mean) & update\\
\midrule
Push-T & 0 & 37.7\% & 36.6\% & 37.2\% & 62.8\% & both\\
 & 1 & 38.7\% & 40.9\% & 37.8\% & 60.9\% & both\\
 & 2 & 44.4\% & 45.6\% & 42.1\% & 56.0\% & both\\
 & 3 & 45.4\% & 41.1\% & 44.8\% & 56.2\% & both\\
\midrule
Cube & 0 & 0.6\% & 0.8\% & 1.0\% & 99.2\% & low\\
 & 1 & 1.9\% & 2.0\% & 3.5\% & 97.5\% & low\\
 & 2 & 4.6\% & 7.5\% & 7.6\% & 93.4\% & both/low\\
 & 3 & 9.0\% & 4.7\% & 2.9\% & 94.5\% & both/low\\
\midrule
TwoRoom & 0 & 10.2\% & 11.6\% & 11.4\% & 88.9\% & both\\
 & 1 & 10.2\% & 16.3\% & 8.2\% & 88.4\% & both\\
 & 2 & 6.7\% & 7.4\% & 5.8\% & 93.4\% & both\\
\midrule
Scene & 0 & 2.1\% & 1.8\% & 1.9\% & 98.1\% & low\\
 & 1 & 4.1\% & 2.5\% & 3.2\% & 96.7\% & low\\
\midrule
PointMaze & 0 & 74.7\% & 76.5\% & 77.8\% & 23.7\% & high\\
 & 1 & 51.7\% & 51.4\% & 50.8\% & 48.7\% & high\\
\bottomrule
\end{tabular}
\end{table}

\subsection{Low-level DAgger matrices}
\label{app:dagger}
Table~\ref{tab:dagger} reports, for every domain, the median 25-step latent error of the offline low-level model $M_0$, of $M_1$ adapted on round-0 practice and of $M_2$ adapted on rounds 0--1, on held-out demonstrator segments and on held-out segments of the planners $\pi_0$ (offline hierarchy), $\pi_1$ (after \lapa{}'s first update, which plans with $M_1$) and $\pi_2$ (after the second update, which plans with $M_2$). In every domain, each model is accurate on the segments it was trained on and on demonstrator segments, but the planner that uses it drives the system into states where it is less accurate (bold): the diagonal of the matrix is worse than the entry to its left. Refitting on the new planner's data reduces this error, which is why \lapa{} re-collects practice with the current planner.

\begin{table}[h]
\centering
\caption{Median 25-step latent error of the low-level models on demonstrator segments and on held-out segments of the planners of \lapa{}, mean over high-level seeds. Bold: each model on the segments of the planner that uses it.}
\label{tab:dagger}
\small
\begin{tabular}{@{}llcccc@{}}
\toprule
Domain & model & demonstrator & $\pi_0$ & $\pi_1$ & $\pi_2$\\
\midrule
Push-T & $M_0$ (offline) & 5.8 & \textbf{27} & 24 & 23\\
 & $M_1$ (+ round 0) & 3.3 & 13 & \textbf{19} & 18\\
 & $M_2$ (+ rounds 0--1) & 3.3 & 13 & 16 & \textbf{17}\\
\midrule
Cube & $M_0$ (offline) & 3.4 & \textbf{257} & 225 & 209\\
 & $M_1$ (+ round 0) & 2.9 & 26 & \textbf{199} & 168\\
 & $M_2$ (+ rounds 0--1) & 3.5 & 25 & 93 & \textbf{180}\\
\midrule
TwoRoom & $M_0$ (offline) & 18 & \textbf{98} & 141 & 153\\
 & $M_1$ (+ round 0) & 3.8 & 32 & \textbf{70} & 76\\
 & $M_2$ (+ rounds 0--1) & 4.7 & 30 & 50 & \textbf{60}\\
\midrule
Scene & $M_0$ (offline) & 1.3 & \textbf{103} & 60 & 62\\
 & $M_1$ (+ round 0) & 2.1 & 15 & \textbf{78} & 57\\
 & $M_2$ (+ rounds 0--1) & 2.4 & 12 & 27 & \textbf{69}\\
\bottomrule
\end{tabular}
\end{table}

\paragraph{Re-collection on the held-out domains.} On the development domains, as much data re-collected by the round-1 planner beats refitting on twice the round-0 data (Sec.~\ref{sec:exp-route}). On Scene the two do equally well: pooled over goal offsets, round 2 is $0.3$ points ahead of the control ([$-1.7$, 2.3], $p=0.79$), ahead at $G{=}50$ ($+5.3$, $p=0.01$) and behind at $G{=}100$ and 150 ($-2.4$ and $-3.6$; $p=0.27$ and $0.053$; Table~\ref{tab:full-scene}). Table~\ref{tab:dagger-ctrl} adds the control's model $M_{\mathrm{cx}}$ and planner $\pi_{\mathrm{cx}}$ to the Scene matrix. On Scene, every planner drives the system into states where its own model is the least accurate of the four (each bold entry is the largest in its column): the planner exploits the errors of the model it optimises. Re-collection removes the errors that the previous planner exploited (on $\pi_1$'s segments, $M_2$ has error 27, against 57 for $M_{\mathrm{cx}}$ and 78 for $M_1$), but the new planner finds new ones of about the same size, 69 for $\pi_2$ with $M_2$, as does the control's planner with its own model (75). Neither refit makes the model more robust to its own planner, and the success difference between them is small. On PointMaze, where both rounds refit only $\Phi$, re-collected data beats the control by 5.1 points pooled over goal offsets ([3.3, 6.9], $p<10^{-4}$), by 8.9 at $G{=}100$ and by 5.1 at $G{=}150$ (Table~\ref{tab:full-pointmaze}). Re-collection thus pays off in four of the five domains; we do not claim it for Scene.

\begin{table}[h]
\centering
\caption{Scene: the matrix of Table~\ref{tab:dagger} with the re-collection control, the round-1 low level refit on twice the round-0 data ($M_{\mathrm{cx}}$) and its planner $\pi_{\mathrm{cx}}$. Bold: each model on the segments of the planner that uses it.}
\label{tab:dagger-ctrl}
\small
\setlength{\tabcolsep}{4pt}
\begin{tabular}{@{}llccccc@{}}
\toprule
Domain & model & demonstrator & $\pi_0$ & $\pi_1$ & $\pi_2$ & $\pi_{\mathrm{cx}}$\\
\midrule
Scene & $M_0$ (offline) & 1.3 & \textbf{103} & 60 & 62 & 57\\
 & $M_1$ (round 0) & 2.1 & 15 & \textbf{78} & 57 & 67\\
 & $M_2$ (rounds 0--1) & 2.4 & 12 & 27 & \textbf{69} & 29\\
 & $M_{\mathrm{cx}}$ ($2\times$ round 0) & 2.2 & 11 & 57 & 51 & \textbf{75}\\
\bottomrule
\end{tabular}
\end{table}
\section{The Released HWM Implementation}
\label{app:maze}

We also measured the competence gap and the attribution in an implementation we did not write, the released HWM code and checkpoints~\citep{zhang2026hwm} on Diverse Maze (PLDM world model; 25 maps, medium and hard tasks, 40 trials each).

\paragraph{Reproduction.} The released code reproduces HWM's advantage over flat planning: HWM reaches 90\% on medium and 90\% on hard tasks, flat PLDM 57.5\% and 52.5\% (the paper reports 95\%/83\% for HWM and 84\%/44\% for flat PLDM).

\paragraph{Gap.} We loaded HWM's position prober for the level-1 latent (prober error 0.05 cells) and decoded every macro-step's subgoal, the low level's predicted terminal latent and the latent actually reached. After one macro-step the agent lands 0.52 cells (RMS) from its subgoal, against 0.35 cells for the high level's prediction on held-out demonstrator transitions: a factor of 2--3 in squared error, close to TwoRoom ($2.3\times$) and far below Cube, Scene and PointMaze.

\paragraph{Attribution.} Among failed macro-steps, competence failures make up 82--95\% (medium) and 77--95\% (hard) for thresholds of 0.5--1 cell: the low level's model is accurate (median model error 0.05 cells$^2$), but its own plan already stops short of the subgoal. In the released implementation, attribution would therefore route practice data to the high level, the opposite of Cube and the same direction as Push-T.
\FloatBarrier
\section{H-JEPA: Setup and Full Results}
\label{app:hjepa}

This section details the experiments with the second family of hierarchies (Sec.~\ref{sec:experiments}). Every model and planner is the released one; we add only the three components of Sec.~\ref{sec:method}, with the settings fixed on the development domains of the LeWM family.

\paragraph{Model, planners and checkpoints.} H-JEPA~\citep{zhang2026hjepa} learns one latent space per level end-to-end. On FourRoom (a point agent in four rooms connected by doors, some of which are closed; images as input) we use the three released two-level checkpoints (seeds 42, 43 and 44), each with its released planners and evaluation configuration, unchanged: both levels plan with gradient-based solvers; level 2 has a 4-dimensional latent macro-action and one level-2 step covers two level-1 action blocks of five steps, so the planner replans every 10 environment steps, which is exactly one level-2 step. A \emph{segment} is therefore one replanning interval, and the subgoal of a segment is level 2's first predicted latent. The seed-42 checkpoint solves 86\% of the 50 official evaluation tasks in our runs of the released code, and 86\% of our 100 new tasks of the same distribution (Table~\ref{tab:hjepa-full}). The flat baseline is the released single-level LeWM of the same seed under the released configuration.

\paragraph{Tasks.} We drew new tasks with the released generator and its deterministic expert, one active distractor and the official data configuration, so that no task was seen when the checkpoints were selected. Evaluation: 100 tasks whose goal is two rooms away (75 expert steps; the official distribution) with the official budget of 210 steps; the same tasks with a budget of 120 steps; 100 tasks whose goal is three rooms away with a door closed (85 expert steps, budget 240); and 100 two-room tasks with 90 expert steps (budget 250). Budgets are $2.8\times$ the expert length, as in the official configuration. Practice tasks come from the same generator with other seeds (two-room tasks of 75 steps and three-room tasks of 100 steps, 100 each per round). All three checkpoints are evaluated on the same tasks, and every method uses the same task files; as in the rest of the paper, a task's outcome is averaged over checkpoints and paired differences are tested over tasks (App.~\ref{app:stats}).

\paragraph{Components.} $\Phi$ maps the level-2 latent at the start of a segment and the commanded level-2 subgoal to the level-2 latent reached 10 steps later. It uses the architecture and training of the paper's $\Phi$ (residual correction initialised at zero, ensemble of five bootstrap members, 6k AdamW steps, batch 512, hindsight pairs) and plugs into the level-2 rollout exactly as in Eq.~\eqref{eq:closedloop}: the commanded subgoal stays level 2's raw prediction, and the cost is evaluated on predicted landings. For attribution, the level-1 plan's predicted terminal observation is encoded to level 2, so that the planned miss $p$, the model error $e$ and the miss $m$ of Eq.~\eqref{eq:bound} live in the latent in which subgoals are commanded. H-JEPA's level-2 latent has its own scale, so we transfer $\tau$ by the rule that gave $\tau=75$ in our hierarchy, a quarter of the median commanded subgoal step of round-0 practice, which gives $\tau=4.3$, $7.3$ and $7.8$ for the three checkpoints; $\tau$ is then fixed. Low-level adaptation fine-tunes level 1's predictor and action embedder (encoders frozen) on executed segments mixed 50/50 with demonstrator windows, with the planner's own objective (level-1 latent error after rolling out the executed action blocks), as in App.~\ref{app:impl}. Each practice round has 200 episodes; $\rho_H=5\%$ and $\rho_L=50\%$ are unchanged. The demonstrator-data controls train $\Phi$ on 100k demonstrator transitions (target: level 2's prediction for the demonstrator's own macro-action) and adapt level 1 on demonstrator windows only. The data-collection control refits the round-1 models on twice as much round-0 practice (400 episodes), so that round 2 and the control see as much data.

\begin{table}[h]
\centering
\caption{\textbf{Attribution and routing on the released H-JEPA.} Failed segments of each practice round (200 episodes, about 4{,}100 segments per round and checkpoint) split into competence and dynamics failures. Round 0 selects both levels for every checkpoint; round 1 selects only the high level, so round 2 refits $\Phi$ on all practice and keeps the round-1 low level.}
\label{tab:hjepa-route}
\footnotesize
\begin{tabular}{lcccccc}
\toprule
& \multicolumn{3}{c}{Round 0} & \multicolumn{3}{c}{Round 1} \\
\cmidrule(lr){2-4}\cmidrule(lr){5-7}
Checkpoint & reached & competence & dynamics & reached & competence & dynamics \\
\midrule
seed 42 & 24.1\% & 46.6\% & 53.4\% & 50.8\% & 68.3\% & 31.7\% \\
seed 43 & 64.2\% & 20.3\% & 79.7\% & 86.0\% & 53.7\% & 46.3\% \\
seed 44 & 66.3\% & 19.6\% & 80.4\% & 88.8\% & 50.2\% & 49.8\% \\
\midrule
updated & \multicolumn{3}{c}{high and low level} & \multicolumn{3}{c}{high level only} \\
\bottomrule
\end{tabular}
\end{table}

\paragraph{The gap and what $\Phi$ learns.} Table~\ref{tab:hjepa-mech} measures, on the official planner's held-out evaluation segments, how far three assumptions about the landing are from the actual landing. The official planner assumes that the agent reaches its subgoal; its error is $3.1$--$3.7\times$ the high level's error on 10{,}000 held-out demonstrator transitions (2.10--2.18). $\Phi$ trained on the agent's round-0 practice (other tasks) removes 41--47\% of this error on two-room tasks and 66--72\% on three-room tasks; $\Phi$ trained on 100k demonstrator transitions removes 12--20\% and 29--30\%. On the same two-room segments, level 1's 10-step error on the agent's executed actions is $4.2\times$ its error on held-out demonstrator actions (7.4 vs.\ 1.7, mean over checkpoints, level-1 latent; Table~\ref{tab:gap}); adapting level 1 on demonstrator data leaves 6.4, adapting it on agent data 3.6. In the level-2 latent, adapting the low level on agent data halves the model error on these segments (median 3.0--3.3 to 1.5--1.6), and round 2 raises the share of segments that reach their subgoal from 41\%, 68\% and 74\% to 59\%, 84\% and 87\%.

\begin{table}[h]
\centering
\caption{\textbf{Landing error on the official planner's own segments} (mean squared level-2 error; 1{,}660--2{,}150 segments per cell). Demonstrator column: the high level's error on 10{,}000 held-out demonstrator transitions (its prediction for the demonstrator's own macro-action against the latent reached).}
\label{tab:hjepa-mech}
\footnotesize
\begin{tabular}{llccccc}
\toprule
Tasks & Checkpoint & demonstrator & subgoal (official) & $\Phi$, demonstrator data & $\Phi$, agent practice & no motion \\
\midrule
2 rooms & seed 42 & 2.13 & 6.92 & 5.58 & 3.68 & 42.4 \\
        & seed 43 & 2.18 & 7.00 & 5.73 & 3.86 & 45.7 \\
        & seed 44 & 2.10 & 6.53 & 5.73 & 3.85 & 44.9 \\
\midrule
3 rooms & seed 42 & 2.13 & 7.85 & 5.61 & 2.23 & 18.6 \\
        & seed 43 & 2.18 & 7.66 & 5.41 & 2.15 & 29.2 \\
        & seed 44 & 2.10 & 7.35 & 5.16 & 2.50 & 28.9 \\
\bottomrule
\end{tabular}
\end{table}

\paragraph{Success.} Table~\ref{tab:hjepa-full} gives every checkpoint. Round 2 improves on the official planner for every checkpoint on two-room tasks ($+3$, $+10$, $+5$ points) and three-room tasks ($+39$, $+17$, $+5$), and on both it beats the data-collection control ($+4.7$ [0.7, 8.7], $p=0.038$; $+15.0$ [9.0, 21.0], $p<10^{-4}$) and on three-room tasks it also beats round 1 ($+11.3$ [5.7, 17.0], $p<0.001$). On three-room tasks, $\Phi$ alone helps only the seed-42 checkpoint, whose round-0 failures were 47\% competence failures; for the other two (20\%), most failures were the low level's, and the high-level gain appears only after the low level has been adapted and the round-1 practice re-attributed (Table~\ref{tab:hjepa-route}). With a budget of 120 steps (one level-2 planning horizon), every update from agent practice helps on every checkpoint ($\Phi$ $+10.3$, low level $+8.7$, both $+11.0$; all $p<0.003$), while $\Phi$ trained on demonstrator data lowers success by 7.0 points ($p=0.035$); round 2 reaches 83.7\% ($+14.0$ [8.0, 20.0], $p<10^{-4}$), but here it does not significantly beat the data-collection control ($+3.7$, $p=0.14$). On two-room tasks with 90 expert steps, $\Phi$ adds $+6.0$ [1.7, 10.3] points ($p=0.012$). Planning with level 1 alone solves 35.0\% of the official tasks (12.0\% with a budget of 120), so the hierarchy itself matters here as well.

\begin{table}[h]
\centering
\caption{\textbf{Success (\%) per checkpoint on the released H-JEPA} (100 tasks per set; budget after the comma). $\Delta$: paired difference to the official planner, averaged over checkpoints per task, bootstrap 95\% CI and sign-flip permutation test over tasks. $^\dagger$90 expert steps.}
\label{tab:hjepa-full}
\scriptsize
\setlength{\tabcolsep}{3pt}
\resizebox{\textwidth}{!}{\begin{tabular}{llccccc}
\toprule
Tasks & Planner & seed 42 & seed 43 & seed 44 & mean & $\Delta$ vs.\ official [95\% CI] \\
\midrule
2 rooms, 210 & Flat planner (level 1 only) & 33 & 47 & 25 & 35.0 & $-47.0$ [$-55.0$, $-38.7$], $p{<}10^{-4}$ \\
 & Official H-JEPA & 86 & 76 & 84 & 82.0 &  \\
 & + $\Phi$ on demonstrator data & 89 & 77 & 85 & 83.7 & $+1.7$ [$-2.0$, $+5.7$], $p{=}0.500$ \\
 & + level 1 on demonstrator data & 83 & 76 & 87 & 82.0 & $-0.0$ [$-2.3$, $+2.3$], $p{=}1.000$ \\
 & + $\Phi$ (agent practice) & 87 & 83 & 89 & 86.3 & $+4.3$ [$+0.7$, $+8.0$], $p{=}0.028$ \\
 & + level 1 (agent practice) & 87 & 79 & 88 & 84.7 & $+2.7$ [$-0.3$, $+5.7$], $p{=}0.136$ \\
 & \lapa{}, round 1 (both levels) & 88 & 78 & 88 & 84.7 & $+2.7$ [$-1.0$, $+6.3$], $p{=}0.203$ \\
 & control: $2\times$ round-0 data & 80 & 81 & 89 & 83.3 & $+1.3$ [$-3.0$, $+5.7$], $p{=}0.648$ \\
 & \lapa{}, round 2 & 89 & 86 & 89 & 88.0 & $+6.0$ [$+2.0$, $+10.0$], $p{=}0.008$ \\
\midrule
2 rooms, 120 & Flat planner (level 1 only) & 15 & 11 & 10 & 12.0 & $-57.7$ [$-64.0$, $-51.3$], $p{<}10^{-4}$ \\
 & Official H-JEPA & 68 & 69 & 72 & 69.7 &  \\
 & + $\Phi$ on demonstrator data & 66 & 57 & 65 & 62.7 & $-7.0$ [$-13.0$, $-1.0$], $p{=}0.034$ \\
 & + $\Phi$ (agent practice) & 84 & 76 & 80 & 80.0 & $+10.3$ [$+4.3$, $+16.3$], $p{=}0.002$ \\
 & + level 1 (agent practice) & 82 & 73 & 80 & 78.3 & $+8.7$ [$+4.0$, $+13.7$], $p{=}0.001$ \\
 & \lapa{}, round 1 (both levels) & 81 & 75 & 86 & 80.7 & $+11.0$ [$+4.7$, $+17.3$], $p{=}0.002$ \\
 & control: $2\times$ round-0 data & 80 & 76 & 84 & 80.0 & $+10.3$ [$+4.7$, $+16.3$], $p{=}0.001$ \\
 & \lapa{}, round 2 & 84 & 82 & 85 & 83.7 & $+14.0$ [$+8.0$, $+20.0$], $p{<}10^{-4}$ \\
\midrule
3 rooms, 240 & Flat planner (level 1 only) & 0 & 0 & 0 & 0.0 & $-24.0$ [$-29.7$, $-18.7$], $p{<}10^{-4}$ \\
 & Official H-JEPA & 23 & 20 & 29 & 24.0 &  \\
 & + $\Phi$ on demonstrator data & 16 & 17 & 26 & 19.7 & $-4.3$ [$-10.0$, $+1.0$], $p{=}0.161$ \\
 & + $\Phi$ (agent practice) & 56 & 20 & 29 & 35.0 & $+11.0$ [$+5.7$, $+16.0$], $p{<}0.001$ \\
 & + level 1 (agent practice) & 21 & 17 & 28 & 22.0 & $-2.0$ [$-6.0$, $+2.0$], $p{=}0.426$ \\
 & \lapa{}, round 1 (both levels) & 51 & 21 & 27 & 33.0 & $+9.0$ [$+3.3$, $+14.3$], $p{=}0.003$ \\
 & control: $2\times$ round-0 data & 37 & 19 & 32 & 29.3 & $+5.3$ [$-1.0$, $+11.7$], $p{=}0.117$ \\
 & \lapa{}, round 2 & 62 & 37 & 34 & 44.3 & $+20.3$ [$+14.0$, $+27.0$], $p{<}10^{-4}$ \\
\midrule
2 rooms$^\dagger$, 250 & Official H-JEPA & 70 & 51 & 77 & 66.0 &  \\
 & + $\Phi$ (agent practice) & 77 & 55 & 84 & 72.0 & $+6.0$ [$+1.7$, $+10.3$], $p{=}0.012$ \\
\bottomrule
\end{tabular}
}
\end{table}

\FloatBarrier
\paragraph{Push-T.} We repeated the study with the three released two-level H-JEPA checkpoints for Push-T (seeds 42, 43 and 44), again with the released planners and evaluation configuration unchanged (budget 90 steps; a segment is one level-2 step of 10 environment steps). Our runner reproduces the released result (44\% of the 50 official tasks with the seed-42 checkpoint; released: 45.3\% over the three seeds). Evaluation uses 100 new tasks from the released generator with another seed, without the 11 that coincide with official tasks; a practice round has 400 episodes (about 2{,}750 segments per checkpoint), and $\tau$ follows the same rule as on FourRoom. Table~\ref{tab:hjepa-pusht} gives the round-0 attribution and the success of every update. Competence failures are rare for two checkpoints (3.4\% and 3.1\% of the failed segments), so \lapa{} updates only their low level; for the third (14.2\%) it updates both levels. The predictions hold checkpoint by checkpoint: $\Phi$ alone costs 9 points on each low-level-only checkpoint, whereas low-level adaptation gains 2 and 13 points there, and both levels together are the best update for the third checkpoint ($+14$).

\begin{table}[h]
\centering
\caption{\textbf{Released H-JEPA on Push-T} (100 new tasks, budget 90). Competence: share of competence failures among the failed segments of round-0 practice; routed: the levels that \lapa{} updates (H: $\Phi$, L: low level), i.e.\ the Round-1 planner. Flat: the released flat LeWM; demo: the same update from 100k demonstrator transitions. $\Delta$: paired difference to the official planner, averaged over checkpoints per task, bootstrap 95\% CI and sign-flip permutation test over tasks.}
\label{tab:hjepa-pusht}
\footnotesize
\resizebox{\textwidth}{!}{\begin{tabular}{lccccccccccc}
\toprule
Checkpoint & competence & routed & Flat & Offline & $\Phi$, demo & $\Phi$, agent & Low level, demo & Low level, agent & Both levels & Round 1 & Round 2\\
\midrule
seed 42 & 3.4\% & L & 40 & 49 & 48 & 40 & 47 & 51 & 43 & 51 & 42\\
seed 43 & 14.2\% & H+L & 43 & 41 & 43 & 42 & 45 & 52 & 55 & 55 & 48\\
seed 44 & 3.1\% & L & 38 & 42 & 37 & 33 & 41 & 55 & 41 & 55 & 49\\
\midrule
mean & & & 40.3 & 44.0 & 42.7 & 38.3 & 44.3 & 52.7 & 46.3 & 53.7 & 46.3\\
$\Delta$ & & & $-3.7$ [$-11.7$, $+4.3$] & -- & $-1.3$ [$-8.3$, $+5.7$] & $-5.7$ [$-12.7$, $+1.3$] & $+0.3$ [$-6.0$, $+6.7$] & $+8.7$ [$+2.0$, $+15.3$] & $+2.3$ [$-4.3$, $+9.0$] & $+9.7$ [$+2.7$, $+16.7$] & $+2.3$ [$-5.0$, $+10.0$]\\
 & & & $p=0.420$ &  & $p=0.781$ & $p=0.139$ & $p=1.000$ & $p=0.018$ & $p=0.568$ & $p=0.011$ & $p=0.607$\\
\bottomrule
\end{tabular}
}
\end{table}

\FloatBarrier
\paragraph{AntMaze.} The same protocol on Visual AntMaze (an ant robot in the medium maze, observed through images) uses the three released two-level H-JEPA checkpoints (seeds 42, 43 and 44) with the released planners and evaluation configuration (budget 350 steps). Evaluation uses 100 new tasks from the released expert-grid generator with another seed (start and goal three cells apart); the offline planner solves 35.3\% of them (released: 39.3\% of the 50 official tasks). A practice round has 200 episodes, and $\tau$ follows the same rule. Competence failures are 0.6\%, 0.3\% and 1.3\% of the failed round-0 segments, so \lapa{} updates only the low level of every checkpoint, predicting that this helps and $\Phi$ does not. Both predictions hold (Table~\ref{tab:hjepa-ant}): the low-level update raises success to 43.0\% ($+7.7$ [2.0, 13.3], $p=0.012$), whereas $\Phi$ lowers it by 6.0 points ($p=0.056$) and both levels together by 7.7 ($p=0.014$). $\Phi$ trained on demonstrator data leaves success unchanged (36.7\%, $+1.3$, n.s.), so here $\Phi$ from practice is even worse than $\Phi$ from demonstrations ($-7.3$, $p=0.025$); with competence failures this rare, attribution does not select $\Phi$. Adapting the low level on demonstrator windows instead gives 31.3\% ($-4.0$, n.s.), so the low-level gain comes from the agent's data ($+11.7$ over demonstrator data, $p<0.001$); the flat LeWM solves 25.0\%. Round-1 practice again shows few competence failures (0.5--2.7\%), so round 2 refits only the low level, on all practice so far; it reaches 41.7\% ($+6.3$ [1.0, 11.7], $p=0.026$), no further gain over round 1.

\begin{table}[h]
\centering
\caption{\textbf{Released H-JEPA on AntMaze} (100 new tasks, budget 350). Columns as in Table~\ref{tab:hjepa-pusht}; for every checkpoint, round 1 is the low-level update.}
\label{tab:hjepa-ant}
\footnotesize
\resizebox{\textwidth}{!}{\begin{tabular}{lccccccccccc}
\toprule
Checkpoint & competence & routed & Flat & Offline & $\Phi$, demo & $\Phi$, agent & Low level, demo & Low level, agent & Both levels & Round 1 & Round 2\\
\midrule
seed 42 & 0.6\% & L & 25 & 35 & 39 & 31 & 31 & 41 & 26 & 41 & 42\\
seed 43 & 0.3\% & L & 21 & 35 & 41 & 34 & 36 & 52 & 31 & 52 & 47\\
seed 44 & 1.3\% & L & 29 & 36 & 30 & 23 & 27 & 36 & 26 & 36 & 36\\
\midrule
mean & & & 25.0 & 35.3 & 36.7 & 29.3 & 31.3 & 43.0 & 27.7 & 43.0 & 41.7\\
$\Delta$ & & & $-10.3$ [$-17.7$, $-3.0$] & -- & $+1.3$ [$-3.7$, $+6.3$] & $-6.0$ [$-12.0$, $-0.3$] & $-4.0$ [$-9.7$, $+1.7$] & $+7.7$ [$+2.0$, $+13.3$] & $-7.7$ [$-13.7$, $-2.0$] & $+7.7$ [$+2.0$, $+13.3$] & $+6.3$ [$+1.0$, $+11.7$]\\
 & & & $p=0.009$ &  & $p=0.704$ & $p=0.056$ & $p=0.203$ & $p=0.013$ & $p=0.014$ & $p=0.012$ & $p=0.026$\\
\bottomrule
\end{tabular}
}
\end{table}

\FloatBarrier
\paragraph{Cube.} With the released two-level H-JEPA checkpoints on Cube (100 new tasks from the released generator, budget 30 steps, 600 practice episodes per round), the offline planner solves 38.0\% (released: 47.3\% of the 50 official tasks). Round-0 and round-1 practice have no competence failures, so both rounds update only the low level (Table~\ref{tab:hjepa-cube}): round 1 gains 3.0 points (n.s.), and round 2, refit on all practice so far, 9.0 ([2.3, 15.3], $p=0.011$). The same updates from demonstrator data change little ($\Phi$ 35.7\%, low level 38.3\%; n.s.), and the flat LeWM solves 32.3\%.

\begin{table}[h]
\centering
\caption{\textbf{Released H-JEPA on Cube} (100 new tasks, budget 30). Columns as in Table~\ref{tab:hjepa-pusht}; for every checkpoint, both rounds update only the low level.}
\label{tab:hjepa-cube}
\footnotesize
\resizebox{\textwidth}{!}{\begin{tabular}{lccccccccccc}
\toprule
Checkpoint & competence & routed & Flat & Offline & $\Phi$, demo & $\Phi$, agent & Low level, demo & Low level, agent & Both levels & Round 1 & Round 2\\
\midrule
seed 42 & 0.0\% & L & 28 & 39 & 35 & 43 & 47 & 51 & 38 & 51 & 47\\
seed 43 & 0.0\% & L & 32 & 41 & 34 & 37 & 40 & 35 & 32 & 35 & 45\\
seed 44 & 0.0\% & L & 37 & 34 & 38 & 35 & 28 & 37 & 39 & 37 & 49\\
\midrule
mean & & & 32.3 & 38.0 & 35.7 & 38.3 & 38.3 & 41.0 & 36.3 & 41.0 & 47.0\\
$\Delta$ & & & $-5.7$ [$-12.7$, $+1.3$] & -- & $-2.3$ [$-8.7$, $+4.0$] & $+0.3$ [$-7.3$, $+8.0$] & $+0.3$ [$-5.7$, $+6.3$] & $+3.0$ [$-3.3$, $+9.3$] & $-1.7$ [$-9.7$, $+6.0$] & $+3.0$ [$-3.3$, $+9.3$] & $+9.0$ [$+2.3$, $+15.3$]\\
 & & & $p=0.142$ &  & $p=0.536$ & $p=1.000$ & $p=1.000$ & $p=0.415$ & $p=0.743$ & $p=0.412$ & $p=0.011$\\
\bottomrule
\end{tabular}
}
\end{table}

\FloatBarrier
\paragraph{HWM, two levels.} The released two-level HWM checkpoints (seeds 42, 43 and 44; identity encoders above level 1, i.e.\ one latent space for both levels, trained end-to-end in the same code base and planned with the released gradient-based planners) ran the same protocol on FourRoom, with the task files of the H-JEPA study, and on Cube (100 new tasks from the released generator, budget 30 steps, 600 practice episodes per round; the offline planner solves 46.3\%, released: 46.7\% of the 50 official tasks). On Cube, round-0 practice has no competence failures for any checkpoint, so only the low level is updated (Table~\ref{tab:hwm-cube}): success rises by 9.7 points ([2.7, 16.7], $p=0.010$), whereas $\Phi$ costs 10.0 points ($p=0.007$). The same updates from demonstrator data gain nothing (low level 45.7\%, $\Phi$ 48.0\%), so the low-level gain comes from the agent's data ($+10.3$, $p=0.011$), while $\Phi$ from practice is worse than $\Phi$ from demonstrations ($-11.7$, $p=0.003$). Round 2 (again only the low level) reaches 54.0\% ($+7.7$, n.s.), and the flat LeWM solves 32.3\%. On FourRoom with one planning horizon (budget 120), round 1 raises success from 57.7\% to 70.3\% ($+12.7$ [7.7, 17.7], $p<0.001$) and round 2 reaches 77.0\% ($+19.3$, $p<0.001$), $+7.3$ points above refitting on as much round-0 data ($p=0.012$); $\Phi$ from practice beats $\Phi$ from demonstrations by 21.0 points ($p<0.001$). On the three-room FourRoom tasks (Table~\ref{tab:hwm-x3}), the competence shares are 4.8\%, 8.2\% and 2.2\%, so round 1 updates both levels only for the second checkpoint and gains 4.0 points (n.s.); updating both levels for every checkpoint would have gained 8.0 ($p=0.006$), and the first checkpoint's share (4.8\%) is below $\rho_H=5\%$. Round-1 practice shifts the failures to the high level (competence shares 35.5--56.8\%), so round 2 adds $\Phi$ for every checkpoint and reaches 20.0\% ($+8.7$ [4.0, 13.3], $p<0.001$).

\begin{table}[h]
\centering
\caption{\textbf{Released HWM on Cube} (100 new tasks, budget 30). Columns as in Table~\ref{tab:hjepa-pusht}; for every checkpoint, round 1 is the low-level update.}
\label{tab:hwm-cube}
\footnotesize
\resizebox{\textwidth}{!}{\begin{tabular}{lccccccccccc}
\toprule
Checkpoint & competence & routed & Flat & Offline & $\Phi$, demo & $\Phi$, agent & Low level, demo & Low level, agent & Both levels & Round 1 & Round 2\\
\midrule
seed 42 & 0.0\% & L & 28 & 45 & 48 & 30 & 47 & 60 & 49 & 60 & 67\\
seed 43 & 0.0\% & L & 32 & 47 & 50 & 41 & 48 & 52 & 37 & 52 & 51\\
seed 44 & 0.0\% & L & 37 & 47 & 46 & 38 & 42 & 56 & 50 & 56 & 44\\
\midrule
mean & & & 32.3 & 46.3 & 48.0 & 36.3 & 45.7 & 56.0 & 45.3 & 56.0 & 54.0\\
$\Delta$ & & & $-14.0$ [$-22.0$, $-6.3$] & -- & $+1.7$ [$-4.7$, $+8.0$] & $-10.0$ [$-17.0$, $-3.0$] & $-0.7$ [$-7.0$, $+5.3$] & $+9.7$ [$+2.7$, $+16.7$] & $-1.0$ [$-8.3$, $+6.3$] & $+9.7$ [$+2.7$, $+16.7$] & $+7.7$ [$+0.0$, $+15.3$]\\
 & & & $p=0.001$ &  & $p=0.690$ & $p=0.007$ & $p=0.917$ & $p=0.010$ & $p=0.860$ & $p=0.010$ & $p=0.068$\\
\bottomrule
\end{tabular}
}
\end{table}

\begin{table}[h]
\centering
\caption{\textbf{Released HWM on the three-room FourRoom tasks} (100 tasks, budget 240). Columns as in Table~\ref{tab:hjepa-pusht}.}
\label{tab:hwm-x3}
\footnotesize
\resizebox{\textwidth}{!}{\begin{tabular}{lccccccccc}
\toprule
Checkpoint & competence & routed & Offline & $\Phi$, demo & $\Phi$, agent & Low level, agent & Both levels & Round 1 & Round 2\\
\midrule
seed 42 & 4.8\% & L & 10 & 12 & 12 & 9 & 15 & 9 & 12\\
seed 43 & 8.2\% & H+L & 15 & 16 & 26 & 20 & 31 & 31 & 28\\
seed 44 & 2.2\% & L & 9 & 16 & 13 & 6 & 12 & 6 & 20\\
\midrule
mean & & & 11.3 & 14.7 & 17.0 & 11.7 & 19.3 & 15.3 & 20.0\\
$\Delta$ & & & -- & $+3.3$ [$-0.7$, $+7.3$] & $+5.7$ [$+1.0$, $+10.7$] & $+0.3$ [$-3.0$, $+3.7$] & $+8.0$ [$+2.7$, $+13.3$] & $+4.0$ [$+0.0$, $+7.7$] & $+8.7$ [$+4.0$, $+13.3$]\\
 & & &  & $p=0.133$ & $p=0.036$ & $p=1.000$ & $p=0.006$ & $p=0.065$ & $p<0.001$\\
\bottomrule
\end{tabular}
}
\end{table}

\FloatBarrier
\paragraph{Three levels.} We also used the released three-level checkpoints for FourRoom (seeds 42, 43 and 44) of H-JEPA and of HWM, and those of H-JEPA for AntMaze, which in the same code base has identity encoders above level 1 (one latent space for all levels) and is also trained end-to-end. Their released planners plan top-down on all three levels and replan every 10 environment steps; one level-3 step covers two level-2 steps (20 environment steps). On the official tasks they already solve 96.0\% and 99.3\% (released results), so we evaluate them with one planning horizon (budget 120) and on the three-room tasks (budget 240), with the task files of the two-level study. Both interfaces are recorded: a top-level segment pairs the planner calls 20 steps apart, its subgoal is level 3's first predicted latent, and its planned landing is the level-2 plan projected to level 3. $\Phi$ at the top level maps the level-3 latent and subgoal to the level-3 latent reached 20 steps later (same architecture and training as $\Phi$), and $\tau$ follows the rule above at each interface ($16.3$--$21.8$ at the top, $7.6$--$9.2$ at the middle). Round 0 has 200 practice episodes per checkpoint. The recursive rule (Sec.~\ref{sec:method}) first classifies the failed top-level segments: competence failures above $\rho_H$ would select $\Phi$ at the top level, and dynamics failures above $\rho_L$ pass the practice to the two-level hierarchy below, which the level-2/level-1 interface attributes as in the two-level rule. Table~\ref{tab:hjepa-depth} gives every checkpoint. In round 0, top-level competence failures are 0--1.8\% of the failed segments, so round 1 leaves the top level; the middle interface selects the low level for every checkpoint and also $\Phi$ for three of them. As in the two-level study, round 1 shifts the failures upward: the middle interface's competence share rises to 6.6--40.8\%, so round 2 also refits the middle level's $\Phi$ for every checkpoint, and for one HWM checkpoint the top-level share reaches 7.2\%, so round 2 adds $\Phi$ at its top level. Round 2 reaches 92.7\% and 88.7\% (H-JEPA) and 91.7\% (HWM), but refitting the round-1 levels on as much round-0 data does as well (90.7\%, 86.7\% and 92.0\%; round 2 minus control $+2.0$, $+2.0$ and $-0.3$, n.s.), so at three levels re-collection adds nothing measurable. The third level changes what the offline planner can do: on three-room tasks the offline three-level H-JEPA solves 75.7\% (two levels: 24.0\%), whereas with one planning horizon it solves fewer tasks than with two levels (51.3\% vs.\ 69.7\%) until the routed update raises it to 87.0\%, above every two-level planner we evaluated. Adapting only the low level gives 89.7\%, 86.0\% and 93.3\% on the three task sets of Table~\ref{tab:hjepa-depth}, not significantly different from round 1 ($+2.7$, $+1.3$ and $+1.3$ points; $p\ge0.26$); for the checkpoints routed to the low level only, the two are the same configuration run twice, and their per-checkpoint differences (0--11 points) are the run-to-run variation of the gradient-based planners, which are not deterministic on GPU. $\Phi$ at the top level, which the rule does not select, stays below the low-level update on every set ($-15.7$, $-20.0$ and $-8.3$ points; $p<0.001$). On AntMaze (100 tasks, budget 350, 200 practice episodes per round), top-level competence failures are 0.8--1.6\% and middle-level ones 0.6--0.7\% of the failed segments, so round 1 updates only the low level: success rises from 67.3\% to 79.3\% ($+12.0$ [6.0, 18.0], $p<0.001$) and round 2 reaches 81.0\% ($+13.7$, $p<0.001$), whereas $\Phi$ at the top level costs 26.3 points ($p<0.001$).

\begin{table}[h]
\centering
\caption{\textbf{Released three-level checkpoints on FourRoom and AntMaze} (100 tasks per set). comp.: share of competence failures among the failed segments of round-0 practice at the top (level 3/2) and middle (level 2/1) interface; routed: the levels the recursive rule updates (M: $\Phi$ at the middle level, L: low level), i.e.\ the Round-1 planner. $\Delta$: paired difference to the official planner, averaged over checkpoints per task, bootstrap 95\% CI and sign-flip permutation test over tasks.}
\label{tab:hjepa-depth}
\footnotesize
\resizebox{\textwidth}{!}{\begin{tabular}{lccccccccc}
\toprule
Checkpoint & comp.\ (top) & comp.\ (middle) & routed & Offline & $\Phi$, top & $\Phi$, middle & Low level & Round 1 & Round 2\\
\midrule
\multicolumn{10}{l}{\emph{H-JEPA, FourRoom, 2 rooms, budget 120}}\\
seed 42 & 1.4\% & 0.6\% & L & 49 & 72 & 76 & 91 & 80 & 95\\
seed 43 & 0.3\% & 4.7\% & L & 47 & 82 & 75 & 90 & 90 & 92\\
seed 44 & 1.8\% & 5.3\% & M+L & 58 & 68 & 68 & 88 & 91 & 91\\
mean & & & & 51.3 & 74.0 & 73.0 & 89.7 & 87.0 & 92.7\\
$\Delta$ & & & &  & $+22.7$ [$+14.7$, $+30.3$] & $+21.7$ [$+15.0$, $+28.3$] & $+38.3$ [$+32.0$, $+45.0$] & $+35.7$ [$+29.0$, $+42.3$] & $+41.3$ [$+35.0$, $+47.7$]\\
 & & & &  & $p<0.001$ & $p<0.001$ & $p<0.001$ & $p<0.001$ & $p<0.001$\\
\midrule
\multicolumn{10}{l}{\emph{H-JEPA, FourRoom, 3 rooms, budget 240}}\\
seed 42 & 1.4\% & 0.6\% & L & 80 & 66 & 85 & 86 & 86 & 85\\
seed 43 & 0.3\% & 4.7\% & L & 73 & 73 & 88 & 85 & 86 & 93\\
seed 44 & 1.8\% & 5.3\% & M+L & 74 & 59 & 82 & 87 & 82 & 88\\
mean & & & & 75.7 & 66.0 & 85.0 & 86.0 & 84.7 & 88.7\\
$\Delta$ & & & &  & $-9.7$ [$-16.0$, $-3.3$] & $+9.3$ [$+3.7$, $+15.0$] & $+10.3$ [$+6.0$, $+15.0$] & $+9.0$ [$+4.3$, $+14.0$] & $+13.0$ [$+8.0$, $+18.3$]\\
 & & & &  & $p=0.005$ & $p=0.002$ & $p<0.001$ & $p<0.001$ & $p<0.001$\\
\midrule
\multicolumn{10}{l}{\emph{H-JEPA, AntMaze, budget 350}}\\
seed 42 & 0.8\% & 0.8\% & L & 67 & 37 & 80 & 74 & 81 & 82\\
seed 43 & 1.0\% & 0.6\% & L & 69 & 42 & 75 & 67 & 76 & 85\\
seed 44 & 1.6\% & 0.7\% & L & 66 & 44 & 69 & 83 & 81 & 76\\
mean & & & & 67.3 & 41.0 & 74.7 & 74.7 & 79.3 & 81.0\\
$\Delta$ & & & &  & $-26.3$ [$-35.3$, $-17.3$] & $+7.3$ [$+0.0$, $+14.3$] & $+7.3$ [$+0.7$, $+14.0$] & $+12.0$ [$+6.0$, $+18.0$] & $+13.7$ [$+7.7$, $+19.7$]\\
 & & & &  & $p<0.001$ & $p=0.061$ & $p=0.043$ & $p<0.001$ & $p<0.001$\\
\midrule
\multicolumn{10}{l}{\emph{HWM, FourRoom, 2 rooms, budget 120}}\\
seed 42 & 1.8\% & 5.4\% & M+L & 65 & 84 & 81 & 92 & 92 & 89\\
seed 43 & 0.0\% & 11.7\% & M+L & 68 & 86 & 82 & 94 & 93 & 90\\
seed 44 & 0.0\% & 4.8\% & L & 74 & 85 & 86 & 94 & 91 & 96\\
mean & & & & 69.0 & 85.0 & 83.0 & 93.3 & 92.0 & 91.7\\
$\Delta$ & & & &  & $+16.0$ [$+9.7$, $+22.7$] & $+14.0$ [$+8.0$, $+20.0$] & $+24.3$ [$+19.0$, $+30.0$] & $+23.0$ [$+17.3$, $+29.0$] & $+22.7$ [$+17.7$, $+28.0$]\\
 & & & &  & $p<0.001$ & $p<0.001$ & $p<0.001$ & $p<0.001$ & $p<0.001$\\
\bottomrule
\end{tabular}
}
\end{table}

\FloatBarrier
\paragraph{Compute.} The study ran on five RTX 3090 GPUs: about 130 GPU-process hours for the evaluations and the round-1 practice with a batched runner (25 tasks per run), plus about 240 for the round-0 practice and the first evaluations with a per-task runner. Fitting $\Phi$ takes 2.5 minutes on one GPU.
\FloatBarrier
\section{An Independent Rebuild: Replication, Predicted Landings and Routing}
\label{app:rebuild}

We rebuilt the pipeline of the LeWM family on another server. The data and world models of Scene and PointMaze were regenerated with the recipe of App.~\ref{app:domains}; the development domains use the released world models and data. In all five domains we retrained the high level (seeds 0--2), collected all practice anew and reran two rounds of \lapa{}, with every setting and threshold unchanged. All numbers below come from the rebuild and are kept apart from those of the body. Success is pooled over the goal offsets (250 held-out tasks each); differences are paired over tasks, averaged over seeds per task, with bootstrap 95\% CIs and sign-flip permutation tests over tasks. The intervals thus reflect variation over tasks.

\subsection{\lapa{}'s gains replicate in all five domains}
\label{app:rebuild-lapa}
\textbf{Two rounds of \lapa{} raise success in every domain, by 14.9 points on average} ([13.9, 15.9], domains weighted equally), and the gains at the longest goal offset match those of Table~\ref{tab:main} (Table~\ref{tab:rebuild-lapa}): Push-T doubles again (25\%$\to$50\%) and PointMaze rises from 9\% to 59\%.

\begin{table}[h]
\centering
\caption{\textbf{Rebuild: two rounds of \lapa{}} (success in \%, three seeds). Left: longest goal offset, offline hierarchy $\to$ round 2, in the body (Table~\ref{tab:main}) and in the rebuild. Right: rebuild, pooled over goal offsets.}
\label{tab:rebuild-lapa}
\footnotesize
\setlength{\tabcolsep}{4pt}
\begin{tabular}{@{}lccccc@{}}
\toprule
 & \multicolumn{2}{c}{longest $G$} & \multicolumn{3}{c}{rebuild, all $G$}\\
\cmidrule(lr){2-3}\cmidrule(l){4-6}
 & body & rebuild & Offline & \lapa{} & Difference\\
\midrule
PointMaze & 9.2 $\to$ 61.2 & 8.8 $\to$ 58.9 & 14.5 & 54.6 & $+40.2$ [37.7, 42.6], $p<0.001$\\
Push-T & 24.1 $\to$ 50.0 & 24.7 $\to$ 50.4 & 53.5 & 65.9 & $+12.4$ [10.2, 14.7], $p<0.001$\\
TwoRoom & 73.2 $\to$ 89.2 & 74.5 $\to$ 89.7 & 78.6 & 86.8 & $+8.2$ [6.1, 10.3], $p<0.001$\\
Scene & 27.7 $\to$ 35.1 & 30.7 $\to$ 38.3 & 31.5 & 37.7 & $+6.2$ [4.0, 8.4], $p<0.001$\\
Cube & 18.9 $\to$ 25.5 & 17.3 $\to$ 26.0 & 33.8 & 41.3 & $+7.5$ [5.3, 9.6], $p<0.001$\\
\bottomrule
\end{tabular}
\end{table}

\subsection{Attribution and the gain of \texorpdfstring{$\Phi$}{Phi} replicate}
Attribution makes the same round-0 decision as in the body for every domain and seed, and \textbf{it selects $\Phi$ on exactly the three domains where $\Phi$ alone raises success} (Table~\ref{tab:rebuild}): PointMaze ($+24.9$), Push-T ($+3.7$) and TwoRoom ($+2.2$). On Scene and Cube, where about 1\% of the failures are competence failures, $\Phi$ alone leaves success unchanged.

\begin{table}[h]
\centering
\caption{\textbf{Rebuild: $\Phi$ helps where attribution selects it} (success in \%, pooled over goal offsets, three seeds). Competence: share of competence failures among the failed round-0 segments, range over seeds. Selected: whether the rule updates $\Phi$ ($\rho_H=5\%$).}
\label{tab:rebuild}
\footnotesize
\begin{tabular}{@{}lccccc@{}}
\toprule
 & Competence & Selected & Offline & $\Phi$ & Difference\\
\midrule
PointMaze & 80.2--84.7\% & yes & 14.5 & 39.4 & $+24.9$ [22.7, 27.1], $p<0.001$\\
Push-T & 36.8--40.0\% & yes & 53.5 & 57.1 & $+3.7$ [1.9, 5.4], $p<0.001$\\
TwoRoom & 9.5--13.3\% & yes & 78.6 & 80.8 & $+2.2$ [0.3, 4.0], $p=0.027$\\
Scene & 0.8--1.0\% & no & 31.5 & 31.5 & $-0.1$ [$-2.0$, 1.9], $p=0.98$\\
Cube & 0.8--1.0\% & no & 33.8 & 33.2 & $-0.6$ [$-1.7$, 0.5], $p=0.33$\\
\bottomrule
\end{tabular}
\end{table}

\subsection{What the low level's own predictions already reveal}
\label{app:predland}
Practice provides two things: the states and commands that the agent's planner actually visits and issues, and the real landings. To separate them, we train $\Phi_{\mathrm{pred}}$ exactly like $\Phi$, on the same practice segments and with the same ensemble, steps, hindsight pairs and planning budgets, but regress the low level's predicted landing $\zterm$ instead of $\zreal$. Both are scored against real landings on held-out practice segments.

\textbf{On PointMaze and Push-T, practice states and commands already carry most of the gain, and real landings make the landing model more accurate in all five domains} (Table~\ref{tab:predland}). The share of the error reduction that predicted landings recover follows the competence share: 89\% on PointMaze, 73\% on Push-T, 48\% on TwoRoom, and 11\% and 5\% on Cube and Scene, where the low level's model error dominates. This is the split between $p$ and $e$ that attribution reads out: what the low level itself predicts recovers most of the error where competence failures are common, and execution is needed for the rest. The analysis is exploratory, and since attribution and $\Phi_{\mathrm{pred}}$ both use $\zterm$, it checks the mechanism rather than providing independent evidence for it. In success, both models raise PointMaze by more than 23 points over the offline hierarchy; real landings add $3.5$ points on TwoRoom ($p=0.001$), and on the other four domains the two do not differ significantly.

\begin{table}[h]
\centering
\caption{\textbf{Real against predicted landings as labels.} Landing error: mean squared error against real landings on held-out practice segments ($f_H$: the HWM assumption). Recovered: share of the error reduction of $\Phi$ that $\Phi_{\mathrm{pred}}$ achieves. Success in \%, pooled over goal offsets.}
\label{tab:predland}
\footnotesize
\setlength{\tabcolsep}{4pt}
\begin{tabular}{@{}lccccccc@{}}
\toprule
 & \multicolumn{3}{c}{landing error} & & \multicolumn{3}{c}{success}\\
\cmidrule(lr){2-4}\cmidrule(l){6-8}
 & $f_H$ & $\Phi_{\mathrm{pred}}$ & $\Phi$ & recovered & $\Phi_{\mathrm{pred}}$ & $\Phi$ & $\Phi-\Phi_{\mathrm{pred}}$\\
\midrule
PointMaze & 292.2 & 126.8 & \textbf{105.5} & 89\% & 37.7 & 39.4 & $+1.7$ [$-0.2$, 3.6], $p=0.091$\\
Push-T & 80.2 & 62.1 & \textbf{55.5} & 73\% & 56.6 & 57.1 & $+0.5$ [$-1.2$, 2.3], $p=0.57$\\
TwoRoom & 152.1 & 132.9 & \textbf{111.8} & 48\% & 77.3 & 80.8 & $+3.5$ [1.5, 5.6], $p=0.001$\\
Cube & 248.3 & 232.5 & \textbf{108.2} & 11\% & 34.0 & 33.2 & $-0.8$ [$-1.9$, 0.3], $p=0.19$\\
Scene & 89.7 & 87.4 & \textbf{47.1} & 5\% & 31.9 & 31.5 & $-0.4$ [$-2.3$, 1.5], $p=0.71$\\
\bottomrule
\end{tabular}
\end{table}

\subsection{What routing practice to the high level adds}
\label{app:policies}
Adapting the low-level dynamics model on the agent's own data is the standard way to use practice. To measure what routing adds to it, we run \lapa{} and low-level adaptation alone on the same two-round practice budget, with the same practice seeds and evaluation tasks; where they make the same decisions they share the same runs.

\textbf{\lapa{} gains 9.8 points over adapting only the low level, averaged over the five domains} ([9.0, 10.5], $p<0.001$), and by the largest margin where competence failures dominate: $+40.0$ on PointMaze, $+5.7$ on Push-T and $+3.1$ on TwoRoom (Table~\ref{tab:policies}). On Scene and Cube, where about 1\% of the failures are competence failures, \lapa{} selects the low level and the two coincide. Routing by dominance ($p>e$) rather than by the planner's verdict ($p>\tau$) changes one decision, round~1 on Cube, and gains 3.8 points there ([2.4, 5.2], $p<0.001$), in line with App.~\ref{app:attrsem}.

\begin{table}[h]
\centering
\caption{\textbf{Routing against low-level adaptation alone, two rounds} (rebuild; success in \%, pooled over goal offsets, three seeds). Difference: \lapa{} minus low level only, paired over tasks.}
\label{tab:policies}
\footnotesize
\setlength{\tabcolsep}{5pt}
\begin{tabular}{@{}lcccc@{}}
\toprule
 & Offline & Low level only & \lapa{} & Difference\\
\midrule
PointMaze & 14.5 & 14.7 & \textbf{54.6} & $+40.0$ [37.6, 42.3], $p<0.001$\\
Push-T & 53.5 & 60.2 & \textbf{65.9} & $+5.7$ [3.7, 7.8], $p<0.001$\\
TwoRoom & 78.6 & 83.7 & \textbf{86.8} & $+3.1$ [1.2, 4.9], $p=0.001$\\
Scene & 31.5 & 37.7 & 37.7 & same update\\
Cube & 33.8 & 41.3 & 41.3 & same update\\
\bottomrule
\end{tabular}
\end{table}
\section{Compute}
\label{app:compute}

All experiments except the H-JEPA study (App.~\ref{app:hjepa}; five RTX 3090 GPUs) and the rebuild of App.~\ref{app:rebuild} (eight NVIDIA H100 GPUs) ran on one server with eight NVIDIA A100 80GB GPUs shared through CUDA MPS (typically 6--12 planner processes per GPU) and 128 CPU cores. Training the high level takes 3--10 minutes per seed, $\Phi$ about 2 minutes, low-level adaptation about 5 minutes, and a LeWM world model for a held-out domain 2--4 hours on one GPU. Practice and evaluation dominate. The jobs logged by our scheduler (practice, training of the high level, $\Phi$ and the low-level adaptations, evaluation and post-hoc analyses; not the LeWM training runs above or early exploratory runs) took about 4{,}050 GPU-process hours, i.e.\ wall-clock hours of processes sharing a GPU: about 2{,}580 for the three development domains, 660 for Scene, 670 for PointMaze (including 4 for the first rendering, App.~\ref{app:domains}) and 150 for LIBERO-Goal.

\paragraph{Planning cost of $\Phi$.} $\Phi$ is evaluated inside the high-level CEM for every sample and macro-step (1000 samples $\times$ 6 macro-steps $\times$ 20 iterations per replanning step). Under our shared-GPU conditions, one replanning step (high-level CEM, low-level CEM and 25 environment steps) of the HWM-style hierarchy takes 5.2\,s on Push-T, and planning through the five-member $\Phi$ ensemble 7.3\,s, i.e.\ about 40\% more; a single-member $\Phi$ (App.~\ref{app:ablations}) or fewer high-level samples would remove most of this overhead. Wall-clock numbers are indicative only, because the GPUs were shared by many processes.


\begin{thebibliography}{59}
\providecommand{\natexlab}[1]{#1}
\providecommand{\url}[1]{\texttt{#1}}
\expandafter\ifx\csname urlstyle\endcsname\relax
  \providecommand{\doi}[1]{doi: #1}\else
  \providecommand{\doi}{doi: \begingroup \urlstyle{rm}\Url}\fi

\bibitem[Ahmad et~al.(2026)Ahmad, Jin, Fu, Yin, and Huang]{ahmad2026surveyor}
Hasaan Ahmad, Gaojie Jin, Zeyu Fu, Lu~Yin, and Tianjin Huang.
\newblock {SURVEYOR}: Certified speculative plan consumption for latent
  world-model planning.
\newblock In \emph{NeurIPS Workshop on World Models in Physical AI}, 2026.

\bibitem[Assran et~al.(2025)Assran, Bardes, Fan, Garrido, Howes,
  et~al.]{assran2025vjepa2}
Mido Assran, Adrien Bardes, David Fan, Quentin Garrido, Russell Howes, et~al.
\newblock {V-JEPA} 2: Self-supervised video models enable understanding,
  prediction and planning.
\newblock \emph{arXiv preprint arXiv:2506.09985}, 2025.

\bibitem[Balestriero and LeCun(2025)]{balestriero2025lejepa}
Randall Balestriero and Yann LeCun.
\newblock {LeJEPA}: Provable and scalable self-supervised learning without the
  heuristics.
\newblock \emph{arXiv preprint arXiv:2511.08544}, 2025.

\bibitem[Balestriero and LeCun(2026)]{balestriero2026platonic}
Randall Balestriero and Yann LeCun.
\newblock Proving and improving the platonic representation hypothesis with
  {JEPAs}.
\newblock \emph{arXiv preprint arXiv:2610.39302}, 2026.

\bibitem[Black et~al.(2024)Black, Nakamoto, Atreya, Walke, Finn, Kumar, and
  Levine]{black2024susie}
Kevin Black, Mitsuhiko Nakamoto, Pranav Atreya, Homer Walke, Chelsea Finn,
  Aviral Kumar, and Sergey Levine.
\newblock Zero-shot robotic manipulation with pretrained image-editing
  diffusion models.
\newblock In \emph{International Conference on Learning Representations
  (ICLR)}, 2024.

\bibitem[Chen et~al.(2025)Chen, Shukor, Moutakanni, Chung, Yu, Kasarla, Bang,
  Bolourchi, LeCun, and Fung]{chen2025vljepa}
Delong Chen, Mustafa Shukor, Theo Moutakanni, Willy Chung, Jade Yu, Tejaswi
  Kasarla, Yejin Bang, Allen Bolourchi, Yann LeCun, and Pascale Fung.
\newblock {VL-JEPA}: Joint embedding predictive architecture for
  vision-language.
\newblock \emph{arXiv preprint arXiv:2512.10942}, 2025.

\bibitem[Chi et~al.(2023)Chi, Feng, Du, Xu, Cousineau, Burchfiel, and
  Song]{chi2023diffusion}
Cheng Chi, Siyuan Feng, Yilun Du, Zhenjia Xu, Eric Cousineau, Benjamin
  Burchfiel, and Shuran Song.
\newblock Diffusion policy: Visuomotor policy learning via action diffusion.
\newblock In \emph{Robotics: Science and Systems (RSS)}, 2023.

\bibitem[Chua et~al.(2018)Chua, Calandra, McAllister, and Levine]{chua2018pets}
Kurtland Chua, Roberto Calandra, Rowan McAllister, and Sergey Levine.
\newblock Deep reinforcement learning in a handful of trials using
  probabilistic dynamics models.
\newblock In \emph{Advances in Neural Information Processing Systems
  (NeurIPS)}, 2018.

\bibitem[Cui et~al.(2026)Cui, Wang, Xu, Liu, Yu, Zhang, Gao, Yang,
  et~al.]{cui2026jepaanything}
Taoyong Cui, Zhongyao Wang, Xinyue Xu, Weiyang Liu, Zhaochen Yu, Yuying Zhang,
  Qiang Gao, Mengyue Yang, et~al.
\newblock {JEPA-Anything}: Learning predictive models across different worlds.
\newblock \emph{arXiv preprint arXiv:2609.20800}, 2026.

\bibitem[Du et~al.(2023)Du, Yang, Dai, Dai, Nachum, Tenenbaum, Schuurmans, and
  Abbeel]{du2023unipi}
Yilun Du, Mengjiao Yang, Bo~Dai, Hanjun Dai, Ofir Nachum, Josh Tenenbaum, Dale
  Schuurmans, and Pieter Abbeel.
\newblock Learning universal policies via text-guided video generation.
\newblock In \emph{Advances in Neural Information Processing Systems
  (NeurIPS)}, 2023.

\bibitem[Eysenbach et~al.(2019)Eysenbach, Salakhutdinov, and
  Levine]{eysenbach2019sorb}
Benjamin Eysenbach, Ruslan Salakhutdinov, and Sergey Levine.
\newblock Search on the replay buffer: Bridging planning and reinforcement
  learning.
\newblock In \emph{Advances in Neural Information Processing Systems
  (NeurIPS)}, 2019.

\bibitem[Fei et~al.(2025)Fei, Wang, Shi, Dai, Cai, Qian, Ji, He, Zhang, Fei,
  Fu, Gong, and Qiu]{fei2025liberoplus}
Senyu Fei, Siyin Wang, Junhao Shi, Zihao Dai, Jikun Cai, Pengfang Qian, Li~Ji,
  Xinzhe He, Shiduo Zhang, Zhaoye Fei, Jinlan Fu, Jingjing Gong, and Xipeng
  Qiu.
\newblock {LIBERO-Plus}: In-depth robustness analysis of vision-language-action
  models.
\newblock \emph{arXiv preprint arXiv:2510.13626}, 2025.

\bibitem[Feng et~al.(2026)Feng, Liao, Ng, and Liang]{feng2026tsjepa}
Yutong Feng, Bowen Liao, See~Kiong Ng, and Yuxuan Liang.
\newblock Does joint-embedding predictive architecture pretraining help time
  series forecasting?
\newblock \emph{arXiv preprint arXiv:2609.31680}, 2026.

\bibitem[Giakoumoglou et~al.(2026)Giakoumoglou, Giakoumoglou, and
  Stathaki]{giakoumoglou2026sjepa}
Nikos Giakoumoglou, Paschalis Giakoumoglou, and Tania Stathaki.
\newblock A stochastic latent variable generalization of joint-embedding
  predictive architectures.
\newblock \emph{arXiv preprint arXiv:2611.09302}, 2026.

\bibitem[G{\"o}gl and Yau(2026)]{gogl2026varjepa}
Moritz G{\"o}gl and Christopher Yau.
\newblock Var-{JEPA}: A variational formulation of the joint-embedding
  predictive architecture - bridging predictive and generative self-supervised
  learning.
\newblock \emph{arXiv preprint arXiv:2603.20111}, 2026.

\bibitem[Hafner et~al.(2022)Hafner, Lee, Fischer, and
  Abbeel]{hafner2022director}
Danijar Hafner, Kuang-Huei Lee, Ian Fischer, and Pieter Abbeel.
\newblock Deep hierarchical planning from pixels.
\newblock In \emph{Advances in Neural Information Processing Systems
  (NeurIPS)}, 2022.

\bibitem[Hafner et~al.(2023)Hafner, Pasukonis, Ba, and
  Lillicrap]{hafner2023dreamerv3}
Danijar Hafner, Jurgis Pasukonis, Jimmy Ba, and Timothy Lillicrap.
\newblock Mastering diverse domains through world models.
\newblock \emph{arXiv preprint arXiv:2301.04104}, 2023.

\bibitem[Hansen et~al.(2022)Hansen, Wang, and Su]{hansen2022tdmpc}
Nicklas Hansen, Xiaolong Wang, and Hao Su.
\newblock Temporal difference learning for model predictive control.
\newblock In \emph{International Conference on Machine Learning (ICML)}, 2022.

\bibitem[Huang et~al.(2026)Huang, LeCun, and Balestriero]{huang2026stp}
Hai Huang, Yann LeCun, and Randall Balestriero.
\newblock Semantic tube prediction: Beating {LLM} data efficiency with {JEPA}.
\newblock \emph{arXiv preprint arXiv:2602.22617}, 2026.

\bibitem[Huang(2026)]{huang2026vjepa}
Yongchao Huang.
\newblock {VJEPA}: Variational joint embedding predictive architectures as
  probabilistic world models.
\newblock \emph{arXiv preprint arXiv:2601.14354}, 2026.

\bibitem[Janner et~al.(2019)Janner, Fu, Zhang, and Levine]{janner2019mbpo}
Michael Janner, Justin Fu, Marvin Zhang, and Sergey Levine.
\newblock When to trust your model: Model-based policy optimization.
\newblock In \emph{Advances in Neural Information Processing Systems
  (NeurIPS)}, 2019.

\bibitem[Klindt et~al.(2026)Klindt, LeCun, and Balestriero]{klindt2026lejepawm}
David Klindt, Yann LeCun, and Randall Balestriero.
\newblock When does {LeJEPA} learn a world model?
\newblock \emph{arXiv preprint arXiv:2605.26379}, 2026.

\bibitem[Kuhn et~al.(2026)Kuhn, Maes, Serra, Le~Lidec, LeCun, Balestriero, and
  Buettner]{kuhn2026levjepa}
Lukas Kuhn, Lucas Maes, Giuseppe Serra, Quentin Le~Lidec, Yann LeCun, Randall
  Balestriero, and Florian Buettner.
\newblock {LeVJEPA}: Efficient \& scalable video pretraining without the
  heuristics.
\newblock \emph{arXiv preprint arXiv:2608.27395}, 2026.

\bibitem[Lambert et~al.(2020)Lambert, Amos, Yadan, and
  Calandra]{lambert2020objective}
Nathan Lambert, Brandon Amos, Omry Yadan, and Roberto Calandra.
\newblock Objective mismatch in model-based reinforcement learning.
\newblock In \emph{Learning for Dynamics and Control (L4DC)}, 2020.

\bibitem[LeCun(2022)]{lecun2022path}
Yann LeCun.
\newblock A path towards autonomous machine intelligence.
\newblock OpenReview preprint, 2022.

\bibitem[Levy et~al.(2019)Levy, Konidaris, Platt, and Saenko]{levy2019hac}
Andrew Levy, George Konidaris, Robert Platt, and Kate Saenko.
\newblock Learning multi-level hierarchies with hindsight.
\newblock In \emph{International Conference on Learning Representations
  (ICLR)}, 2019.

\bibitem[Levy et~al.(2026)Levy, Westenbroek, Huang, Palafox, Yin, Omidshafiei,
  Kim, Gupta, and Fridovich-Keil]{levy2026simdist}
Jacob Levy, Tyler Westenbroek, Kevin Huang, Fernando Palafox, Patrick Yin,
  Shayegan Omidshafiei, Dong-Ki Kim, Abhishek Gupta, and David Fridovich-Keil.
\newblock Simulation distillation: Pretraining world models in simulation for
  rapid real-world adaptation.
\newblock In \emph{Robotics: Science and Systems (RSS)}, 2026.

\bibitem[Li et~al.(2026)Li, Zhou, Wang, Wang, Zhao, Lou, and
  Li]{li2026warpjepa}
Junjie Li, Zhaojiacheng Zhou, Kaixiang Wang, Zihan Wang, QingSong Zhao, Jiong
  Lou, and Jie Li.
\newblock {WARP-JEPA}: World-model-in-the-loop amortized rollout planning for
  frozen hierarchical joint-embedding predictive architectures.
\newblock \emph{arXiv preprint arXiv:2611.10806}, 2026.

\bibitem[Liu et~al.(2023)Liu, Zhu, Gao, Feng, Liu, Zhu, and
  Stone]{liu2023libero}
Bo~Liu, Yifeng Zhu, Chongkai Gao, Yihao Feng, Qiang Liu, Yuke Zhu, and Peter
  Stone.
\newblock {LIBERO}: Benchmarking knowledge transfer for lifelong robot
  learning.
\newblock In \emph{Advances in Neural Information Processing Systems (NeurIPS),
  Datasets and Benchmarks Track}, 2023.

\bibitem[Maes et~al.(2026)Maes, Le~Lidec, Scieur, LeCun, and
  Balestriero]{maes2026lewm}
Lucas Maes, Quentin Le~Lidec, Damien Scieur, Yann LeCun, and Randall
  Balestriero.
\newblock {LeWorldModel}: Stable end-to-end joint-embedding predictive
  architecture from pixels.
\newblock \emph{arXiv preprint arXiv:2603.19312}, 2026.

\bibitem[Nachum et~al.(2018)Nachum, Gu, Lee, and Levine]{nachum2018hiro}
Ofir Nachum, Shixiang Gu, Honglak Lee, and Sergey Levine.
\newblock Data-efficient hierarchical reinforcement learning.
\newblock In \emph{Advances in Neural Information Processing Systems
  (NeurIPS)}, 2018.

\bibitem[Nam et~al.(2026)Nam, Le~Lidec, Maes, LeCun, and
  Balestriero]{nam2026cjepa}
Heejeong Nam, Quentin Le~Lidec, Lucas Maes, Yann LeCun, and Randall
  Balestriero.
\newblock Causal-{JEPA}: Learning world models through object-level latent
  masking.
\newblock \emph{arXiv preprint arXiv:2602.11389}, 2026.

\bibitem[Nasiriany et~al.(2019)Nasiriany, Pong, Lin, and
  Levine]{nasiriany2019leap}
Soroush Nasiriany, Vitchyr Pong, Steven Lin, and Sergey Levine.
\newblock Planning with goal-conditioned policies.
\newblock In \emph{Advances in Neural Information Processing Systems
  (NeurIPS)}, 2019.

\bibitem[Park et~al.(2023)Park, Ghosh, Eysenbach, and Levine]{park2023hiql}
Seohong Park, Dibya Ghosh, Benjamin Eysenbach, and Sergey Levine.
\newblock {HIQL}: Offline goal-conditioned {RL} with latent states as actions.
\newblock In \emph{Advances in Neural Information Processing Systems
  (NeurIPS)}, 2023.

\bibitem[Park et~al.(2025)Park, Frans, Eysenbach, and Levine]{park2025ogbench}
Seohong Park, Kevin Frans, Benjamin Eysenbach, and Sergey Levine.
\newblock {OGBench}: Benchmarking offline goal-conditioned {RL}.
\newblock In \emph{International Conference on Learning Representations
  (ICLR)}, 2025.

\bibitem[Precup(2000)]{precup2000temporal}
Doina Precup.
\newblock \emph{Temporal Abstraction in Reinforcement Learning}.
\newblock PhD thesis, University of Massachusetts Amherst, 2000.

\bibitem[Psenka et~al.(2026)Psenka, Rabbat, Krishnapriyan, LeCun, and
  Bar]{psenka2026parallel}
Michael Psenka, Michael Rabbat, Aditi Krishnapriyan, Yann LeCun, and Amir Bar.
\newblock Parallel stochastic gradient-based planning for world models.
\newblock \emph{arXiv preprint arXiv:2602.00475}, 2026.

\bibitem[Ross and Bagnell(2012)]{ross2012agnostic}
St{\'e}phane Ross and J.~Andrew Bagnell.
\newblock Agnostic system identification for model-based reinforcement
  learning.
\newblock In \emph{International Conference on Machine Learning (ICML)}, 2012.

\bibitem[Ross et~al.(2011)Ross, Gordon, and Bagnell]{ross2011dagger}
St{\'e}phane Ross, Geoffrey~J. Gordon, and J.~Andrew Bagnell.
\newblock A reduction of imitation learning and structured prediction to
  no-regret online learning.
\newblock In \emph{International Conference on Artificial Intelligence and
  Statistics (AISTATS)}, 2011.

\bibitem[Sobal et~al.(2025)Sobal, Zhang, Cho, Balestriero, Rudner, and
  LeCun]{sobal2025pldm}
Vlad Sobal, Wancong Zhang, Kyunghyun Cho, Randall Balestriero, Tim G.~J.
  Rudner, and Yann LeCun.
\newblock Learning from reward-free offline data: A case for planning with
  latent dynamics models.
\newblock \emph{arXiv preprint arXiv:2502.14819}, 2025.

\bibitem[Sutton et~al.(1999)Sutton, Precup, and Singh]{sutton1999options}
Richard~S. Sutton, Doina Precup, and Satinder Singh.
\newblock Between {MDPs} and semi-{MDPs}: A framework for temporal abstraction
  in reinforcement learning.
\newblock \emph{Artificial Intelligence}, 112\penalty0 (1--2):\penalty0
  181--211, 1999.

\bibitem[Talvitie(2017)]{talvitie2017selfcorrecting}
Erik Talvitie.
\newblock Self-correcting models for model-based reinforcement learning.
\newblock In \emph{AAAI Conference on Artificial Intelligence}, 2017.

\bibitem[Terver et~al.(2026)Terver, Balestriero, Dervishi, Fan, Garrido,
  Nagarajan, Sinha, Zhang, et~al.]{terver2026ebjepa}
Basile Terver, Randall Balestriero, Megi Dervishi, David Fan, Quentin Garrido,
  Tushar Nagarajan, Koustuv Sinha, Wancong Zhang, et~al.
\newblock A lightweight library for energy-based joint-embedding predictive
  architectures.
\newblock \emph{arXiv preprint arXiv:2602.03604}, 2026.

\bibitem[Toso et~al.(2026)Toso, LeCun, Anderson, and Bounou]{toso2026unstable}
Leonardo~F. Toso, Yann LeCun, James Anderson, and Oumayma Bounou.
\newblock Preserving unstable modes through inverse dynamics in {JEPA} world
  models.
\newblock \emph{arXiv preprint arXiv:2610.07540}, 2026.

\bibitem[Tsybakov(2009)]{tsybakov2009}
Alexandre~B. Tsybakov.
\newblock \emph{Introduction to Nonparametric Estimation}.
\newblock Springer, 2009.

\bibitem[Vezhnevets et~al.(2017)Vezhnevets, Osindero, Schaul, Heess, Jaderberg,
  Silver, and Kavukcuoglu]{vezhnevets2017feudal}
Alexander~Sasha Vezhnevets, Simon Osindero, Tom Schaul, Nicolas Heess, Max
  Jaderberg, David Silver, and Koray Kavukcuoglu.
\newblock {FeUdal} networks for hierarchical reinforcement learning.
\newblock In \emph{International Conference on Machine Learning (ICML)}, 2017.

\bibitem[Wang et~al.(2026{\natexlab{a}})Wang, Bounou, LeCun, and
  Ren]{wang2026adajepa}
Ying Wang, Oumayma Bounou, Yann LeCun, and Mengye Ren.
\newblock {AdaJEPA}: An adaptive latent world model.
\newblock \emph{arXiv preprint arXiv:2606.32026}, 2026{\natexlab{a}}.

\bibitem[Wang et~al.(2026{\natexlab{b}})Wang, Bounou, Zhou, Balestriero,
  Rudner, LeCun, and Ren]{wang2026straightening}
Ying Wang, Oumayma Bounou, Gaoyue Zhou, Randall Balestriero, Tim G.~J. Rudner,
  Yann LeCun, and Mengye Ren.
\newblock Temporal straightening for latent planning.
\newblock \emph{arXiv preprint arXiv:2603.12231}, 2026{\natexlab{b}}.

\bibitem[Wang et~al.(2026{\natexlab{c}})Wang, Fang, and
  LeCun]{wang2026musicjepa}
Ziyu Wang, Kun Fang, and Yann LeCun.
\newblock Music-{JEPA}: Learning a world model of sound from action.
\newblock \emph{arXiv preprint arXiv:2607.22000}, 2026{\natexlab{c}}.

\bibitem[Yalovetzky et~al.(2026)Yalovetzky, Balestriero, and
  LeCun]{yalovetzky2026lehami}
Romina Yalovetzky, Randall Balestriero, and Yann LeCun.
\newblock {LeHami}: Symplectic latent dynamics toward long-horizon rollouts in
  world models.
\newblock \emph{arXiv preprint arXiv:2610.15267}, 2026.

\bibitem[Zhang et~al.(2020)Zhang, Guo, Tan, Hu, and Chen]{zhang2020hrac}
Tianren Zhang, Shangqi Guo, Tian Tan, Xiaolin Hu, and Feng Chen.
\newblock Generating adjacency-constrained subgoals in hierarchical
  reinforcement learning.
\newblock In \emph{Advances in Neural Information Processing Systems
  (NeurIPS)}, 2020.

\bibitem[Zhang et~al.(2026{\natexlab{a}})Zhang, Terver, Rabbat, LeCun, and
  Balestriero]{zhang2026hjepa}
Wancong Zhang, Basile Terver, Michael Rabbat, Yann LeCun, and Randall
  Balestriero.
\newblock {H-JEPA}: End-to-end learning of hierarchical world models for visual
  planning.
\newblock \emph{arXiv preprint arXiv:2610.06805}, 2026{\natexlab{a}}.

\bibitem[Zhang et~al.(2026{\natexlab{b}})Zhang, Terver, Zholus, Chitnis,
  Sutaria, Assran, Balestriero, Bar, LeCun, and Ballas]{zhang2026hwm}
Wancong Zhang, Basile Terver, Artem Zholus, Soham Chitnis, Harsh Sutaria, Mido
  Assran, Randall Balestriero, Amir Bar, Yann LeCun, and Nicolas Ballas.
\newblock Hierarchical planning with latent world models.
\newblock In \emph{Conference on Robot Learning (CoRL)}, 2026{\natexlab{b}}.
\newblock arXiv:2604.03208.

\bibitem[Zhao et~al.(2026)Zhao, Nie, Lin, Luo, Gu, Fan, and
  Zeng]{zhao2026subjepa}
Kai Zhao, Dongliang Nie, Yuchen Lin, Zhehan Luo, Yixiao Gu, Deng-Ping Fan, and
  Dan Zeng.
\newblock Sub-{JEPA}: Subspace gaussian regularization for stable end-to-end
  world models.
\newblock \emph{arXiv preprint arXiv:2605.09241}, 2026.

\bibitem[Zholus et~al.(2026)Zholus, Beltran-Velez, Yuan, Chandar, Nagarajan,
  Severo, Sinha, Drozdzal, et~al.]{zholus2026robojepa}
Artem Zholus, Nicolas Beltran-Velez, Jianhao Yuan, Sarath Chandar, Tushar
  Nagarajan, Daniel Severo, Koustuv Sinha, Michal Drozdzal, et~al.
\newblock {RoboJEPA}: Scaling robotic latent world models.
\newblock \emph{arXiv preprint arXiv:2610.10515}, 2026.

\bibitem[Zhou et~al.(2025{\natexlab{a}})Zhou, Pan, LeCun, and
  Pinto]{zhou2025dinowm}
Gaoyue Zhou, Hengkai Pan, Yann LeCun, and Lerrel Pinto.
\newblock {DINO-WM}: World models on pre-trained visual features enable
  zero-shot planning.
\newblock In \emph{International Conference on Machine Learning (ICML)},
  2025{\natexlab{a}}.

\bibitem[Zhou et~al.(2025{\natexlab{b}})Zhou, Xu, Tie, Chen, Zhang, Chu, Zhou,
  and Sun]{zhou2025liberopro}
Xueyang Zhou, Yangming Xu, Guiyao Tie, Yongchao Chen, Guowen Zhang, Duanfeng
  Chu, Pan Zhou, and Lichao Sun.
\newblock {LIBERO-PRO}: Towards robust and fair evaluation of
  vision-language-action models beyond memorization.
\newblock \emph{arXiv preprint arXiv:2510.03827}, 2025{\natexlab{b}}.

\bibitem[Zhu et~al.(2026)Zhu, Zhang, LeCun, and Choromanska]{zhu2026ade2ejepa}
Haoran Zhu, Wancong Zhang, Yann LeCun, and Anna Choromanska.
\newblock {AD-E2E-JEPA}: A joint-embedding predictive architecture for
  end-to-end autonomous driving.
\newblock \emph{arXiv preprint arXiv:2609.34085}, 2026.

\bibitem[Zoabi et~al.(2026)Zoabi, Ali, and Wolf]{zoabi2026hamiltonian}
Tamim Zoabi, Ameen Ali, and Lior Wolf.
\newblock Hamiltonian {JEPA}: Action-conditioned world models with an inherited
  control state.
\newblock \emph{arXiv preprint arXiv:2609.33497}, 2026.

\end{thebibliography}
\end{document}